%% file: main.tex
\documentclass{article} 
\usepackage{iclr2027_conference,times}

\input{math_commands.tex}

\usepackage{hyperref}
\usepackage{url}

\usepackage[utf8]{inputenc} 
\usepackage[T1]{fontenc}    
\usepackage{hyperref}       
\usepackage{url}            
\usepackage{booktabs}       
\usepackage{amsfonts}       
\usepackage{nicefrac}       
\usepackage{microtype}      
\usepackage{xcolor}         
\usepackage{amsmath}
\usepackage{amsmath,amssymb,amsfonts,bm}
\usepackage{algorithm}
\usepackage{algpseudocode}
\usepackage{graphicx}  
\usepackage[table]{xcolor}
\usepackage{multirow}
\usepackage{caption}
\usepackage{tabularx}
\usepackage{booktabs}
\usepackage{multirow}
\usepackage{makecell}
\usepackage{threeparttable}
\usepackage{siunitx}
\usepackage{xspace}
\usepackage{amsmath,amssymb,amsthm}
\usepackage{algorithm}
\usepackage{algpseudocode}
\usepackage{titletoc}

\hypersetup{colorlinks=true,linkcolor=black,citecolor=blue!45!black,urlcolor=blue!45!black}

\newtheorem{proposition}{Proposition}[section]
\newtheorem{theorem}[proposition]{Theorem}

\iclrfinalcopy

\title{FOCO: Test-Time Refinement for PDE Surrogates via Flow Corrector}

\author{
Yaozhong Shi \quad Zichang (Amanda) Wang \quad Siavash Rahimi \\
\textbf{Zachary E. Ross \quad Yisong Yue} \\[4pt]
California Institute of Technology \\
\texttt{\{yshi5,zwang8,srahimis,zross,yyue\}@caltech.edu}
}

\newcommand{\alg}{\textsc{\small{FOCO}}\xspace}

\newcommand{\best}[1]
{\mathbf{#1}}
\newcommand{\sbest}[1]{\textcolor{brown}{\mathbf{#1}}}
\begin{document}

\maketitle
\pagestyle{plain}
\begin{abstract}
\input{Sections/0-Abstract}

\end{abstract}
\input{Sections/1-Introduction}
\input{Sections/2-Related_work}

\input{Sections/3-Methods}

\input{Sections/4-Experiments}

\input{Sections/5-Conclusion}







\bibliography{Flow_Corrector.bib}
\bibliographystyle{iclr2027_conference}

\clearpage
\newpage
\appendix
\startcontents[appendix]

\section*{Appendix Contents}
\printcontents[appendix]{}{1}{
    \setcounter{tocdepth}{2}
}

\input{Sections/Appendix}

\end{document}

%% file: math_commands.tex
\usepackage{amsmath,amsfonts,bm}

\def\eqref#1{equation~\ref{#1}}

\def\1{\bm{1}}

\DeclareMathAlphabet{\mathsfit}{\encodingdefault}{\sfdefault}{m}{sl}
\SetMathAlphabet{\mathsfit}{bold}{\encodingdefault}{\sfdefault}{bx}{n}



%% file: Sections/0-Abstract.tex
Neural PDE surrogates have emerged as powerful tools for accelerating scientific and engineering simulations, but are typically deployed as single-pass predictors with limited ability to refine their initial predictions. Inspired by flow-based learning and on-policy training, we introduce \emph{Flow Corrector} (FOCO), a computationally-efficient general framework that improves frozen PDE surrogates through iterative test-time refinement. FOCO learns a shared corrector from self-generated on-policy states in solution space and stochastic detached rollouts, avoiding backpropagation through long correction trajectories while substantially reducing training computation and activation-memory requirements. Across global weather super-resolution and next-state prediction for 2D and 3D spatiotemporal PDE systems, FOCO consistently improves frozen surrogates and outperforms matched baselines, reducing normalized MSE by \(78.6\%\) on 3D magnetohydrodynamic turbulence and by \(84.8\%\) over a 20-step rollout on the Wave Layer benchmark. The learned corrector further transfers zero-shot across neural-operator architectures without retraining.


%% file: Sections/1-Introduction.tex
\section{Introduction}

Neural PDE surrogates accelerate scientific and engineering simulations
by learning solution operators across physical parameters, initial
conditions, and forcing terms~\citep{li_fourier_2021,kovachki_neural_2023}.
However, their usual single-pass deployment provides no built-in mechanism
for improving a prediction with additional computation. This limitation
is particularly consequential for challenging physical systems where
prediction errors can compound during autoregressive simulation.

Classical numerical methods offer a natural perspective:
\emph{relaxed Picard iteration} repeatedly updates an approximation through
a fixed-point map, enabling spending compute for iterative
improvement~\citep{kelley_iterative_1995,combettes_compositions_2015}. A related principle underlies diffusion and flow-based generative models,
where successive updates progressively refine a sample~\citep{ma_inference-time_2025,
snell_scaling_2024, helbling_flow_2026}. Recent PDE refiners and recurrent 
simulators have explored similar ideas~\citep{lippe_pde-refiner_2023,abdul_majid_test-time_2026,
liu_iterative_2026},. A key challenge, however, is to efficiently learn
a corrector that remains reliable on states generated by its own updates without 
expensive differentiation through long trajectories.

We introduce Flow Corrector (FOCO), a post-hoc framework for test-time refinement of frozen PDE 
surrogates through learned relaxed Picard iteration in solution space. Starting from a frozen 
surrogate prediction, a shared endpoint
map repeatedly corrects the current estimate, with relaxation controlling
the update strength and iteration count controlling inference computation.
Our key idea is to \emph{learn from self-generated refinement states
without differentiating through their construction}. \alg samples partial
corrections and detached successors, supervises all outputs toward the
same target, and accumulates gradients through staged backward passes.
Training requires only three corrector evaluations per example and
retains one corrector activation graph at a time, while the learned map
supports substantially deeper inference without retraining. Empirically, \alg outperforms a recent state-of-the-art post-hoc iterative-refinement
method~\citep{liu_iterative_2026}, especially on challenging 3D PDE dynamics, while substantially
reducing training time and memory.

Our main contributions are:
\begin{itemize}

    \item \textbf{On-policy refinement-state training.}
    We introduce self-generated on-policy refinement-state training with detached successor
    supervision, enabling variable-depth inference while requiring only three
    corrector evaluations and no recurrent backpropagation through the
    refinement trajectory. 

    \item \textbf{Fixed-point interpretation and guarantees.}
    We formulate \alg as a learned relaxed Picard iteration, relate the
    training objective to target fixed-point consistency, and derive
    finite-budget error and cross-surrogate stability bounds under local
    contraction.

    \item \textbf{Substantial training-efficiency gains.}
    In capacity- and batch-matched comparisons with the strong recurrent baseline across three physical
    systems, \alg achieves $2.00$--$2.14\times$ faster training epochs while
    reducing peak allocated GPU memory by $66.2$--$76.4\%$.

    \item \textbf{Strong and transferable predictive performance.}
    Across five benchmarks, \alg consistently improves frozen surrogates and
    outperforms matched baselines, including substantial gains on 3D MHD
    and long autoregressive Wave Layer rollouts. The same trained corrector
    supports refinement budgets up to $32$ steps and transfers zero-shot across different PDE surrogate architectures within the same physical task. 

\end{itemize}

%% file: Sections/2-Related_work.tex

\begin{figure*}[ht]
    \centering
    \includegraphics[width=0.9\textwidth]
    {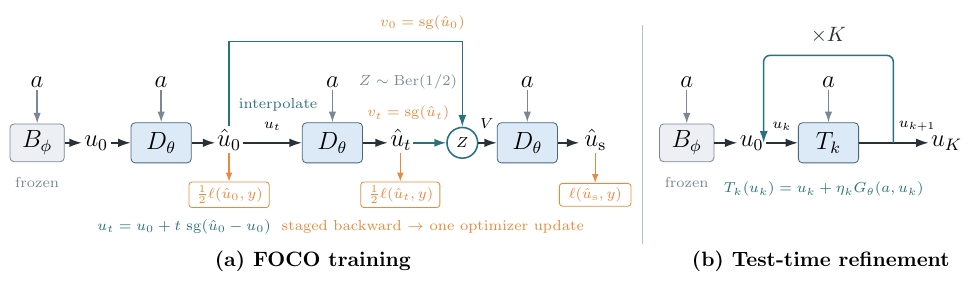}
    \vspace{-0.1in}
    \caption{\textbf{FOCO training and test-time refinement.}
    The frozen surrogate gives $u_0=B_\phi(a)$ for PDE input $a$.
    The shared map $D_\theta(a,u)=u+G_\theta(a,u)$ adds a predicted residual to $u$.
    (a) With $a$ fixed, the three calls to $D_\theta$ map $u_0$, the
    interpolated state $u_t$, and the sampled detached successor $V$ to
    $\hat u_0,\hat u_t,\hat u_{\mathrm{s}}$, respectively. All three
    predict the reference solution $y$. The operator $\operatorname{sg}$
    stops gradients. Staged backpropagation keeps each differentiable path one
    corrector evaluation deep. (b) At test time, $T_k$ denotes one relaxed
    update with $a$ fixed. After $K$ updates the prediction is $u_K$.}
    \label{fig:foco_training_inference}
\end{figure*}

\begin{figure*}[ht]
    \centering
    \includegraphics[width=0.85\textwidth]{%
    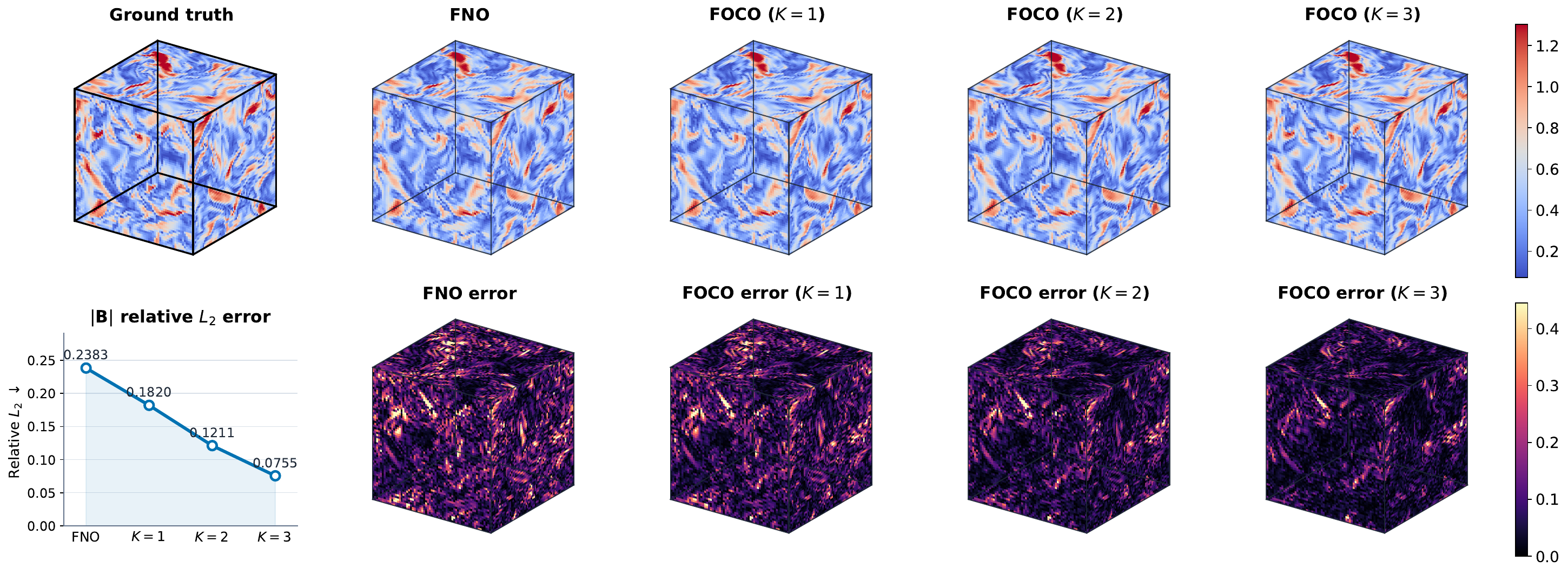}
    \caption{MHD refinement of the magnetic-field magnitude $|\mathbf{B}|$ on the test snapshot with the largest refinement step $K=3$ gain. Top: ground truth, FNO, and FOCO predictions at $K=1,2,3$ . Bottom: physical relative $L_2$ error and matched absolute-error fields; color limits are shared across methods.}
    \label{fig:mhd64_qualitative}
\end{figure*}

\section{Related Work}
\label{sec:related_work}

\textbf{Neural Operators for PDE Surrogates.}
Neural operators learn mappings between function spaces and provide efficient
approximations to PDE solution operators~\citep{kovachki_neural_2023}.
Architectures such as FNO and Transolver~\citep{li_fourier_2021,wu_transolver_2024} predict
physical fields across varying parameters, initial and boundary conditions. These models are typically deployed as fixed, single-pass predictors, without a built-in mechanism to improve an individual prediction through additional inference computation.
\alg is complementary: it leaves the pretrained surrogate frozen and augments
it with a reusable solution-space corrector.

\textbf{Flow Matching and Endpoint Prediction.}
Generative flows typically transform noise into data samples.
Flow matching learns an instantaneous velocity field~\citep{lipman_flow_2022},
while MeanFlow learns the average velocity over a finite
interval~\citep{geng_mean_2025}. Consistency models map points along a
probability flow trajectory to a common endpoint~\citep{song_consistency_2023}.
Inspired by these approaches, we train \alg to predict the full
displacement to a common reference solution. Starting from a frozen
PDE surrogate's prediction, the corrector generates intermediate fields
through partial and full updates. Training on these fields exposes it
to errors left by its own corrections (Appendix~\ref{app:position_flow}).

\textbf{Iterative Refinement for PDE Surrogates.}
PDE-Refiner trains a single network to produce an initial forecast and
refine it through denoising~\citep{lippe_pde-refiner_2023}. RecurrSim
repeatedly updates a latent state inside the
simulator~\citep{abdul_majid_test-time_2026}.
Both integrate refinement into simulator training, limiting their use
with existing frozen surrogates. IRNO~\citep{liu_iterative_2026} and \alg
enable post-hoc refinement by training a separate corrector on the
surrogate's output. IRNO backpropagates through a sequence of updates.
\alg detaches intermediate predictions and supervises three corrector
evaluations separately, avoiding recurrent backpropagation
(Appendix~\ref{app:positioning}).

%% file: Sections/3-Methods.tex
\section{Methods}
\label{sec:foco_method}

Let $\mathcal A$ and $\mathcal U$ denote Banach spaces of PDE inputs
and solution fields. Each training pair $(a,y)\in\mathcal A\times\mathcal U$
consists of a conditioning input $a$ and its reference solution $y$.
For example, on TR-2D, $a$ contains four observed states (16 channels)
and $y$ is the next state (four channels). At inference only $a$ is given.
The frozen surrogate $B_\phi:\mathcal A\to\mathcal U$ supplies the
initial estimate $u_0=B_\phi(a)$. For any estimate $u\in\mathcal U$,
the trainable network $G_\theta:\mathcal A\times\mathcal U\to\mathcal U$
predicts a residual correction. We write $D_\theta$ for the resulting
endpoint map and $\ell$ for the loss (see Appendix~\ref{app:foco_notation}).
\begin{equation}
    D_\theta(a,u)=u+G_\theta(a,u),
    \qquad
    \ell(u,y)=\|u-y\|_{\mathcal U}^2 .
    \label{eq:foco_endpoint}
\end{equation}
At inference, we hold $a$ fixed. The learned fixed-point map $D_\theta(a,\cdot)$
gives the relaxed Picard update $T_k$ in Figure~\ref{fig:foco_training_inference}(b),
\begin{equation}
    u_{k+1}
    =T_k(u_k)=(1-\eta_k)u_k+\eta_k D_\theta(a,u_k)
    =u_k+\eta_k G_\theta(a,u_k),
    \qquad k=0,\ldots,K-1,
    \label{eq:foco_iteration}
\end{equation}
where $\eta_k\in[0,1]$ is the step size and $u_K$ is the returned solution
estimate. Thus $B_\phi$ provides the initialization, while $K$ controls the
test-time computation budget. The central challenge is to train
$D_\theta$ to remain accurate on states generated by its own iterations
without differentiating through a long refinement trajectory.

\subsection{On-Policy Refinement-State Training}
\label{sec:foco_training}

In Figure~\ref{fig:foco_training_inference}(a), a hat denotes a corrected
estimate in $\mathcal U$ and its subscript identifies the input state.
Starting from $u_0$, we first compute $\hat u_0=D_\theta(a,u_0)$.
For an interpolation fraction $t\in[0,1]$, the detached partial
refinement state and the second prediction are
\begin{equation}
    u_t = u_0+t\,\operatorname{sg}(\hat u_0-u_0),
    \qquad
    \hat u_t=D_\theta(a,u_t),
    \qquad t\sim p(t).
    \label{eq:foco_partial}
\end{equation}
The stop-gradient operator $\operatorname{sg}$ preserves the forward
value and blocks derivatives. Thus $u_t=(1-t)u_0+t\hat u_0$ in the
forward pass. $u_t$ follows the correction
direction predicted by the current model and retains its
characteristic errors. We use a logit-normal $p(t)$ by default; $t$ is
used only to construct states and is not provided to the corrector. Ablation study over $t\sim\operatorname{Unif}[0,1]$ is provided in Appendix~\ref{app:ablation}. To expose the model to its own successor states, we detach
$v_0=\operatorname{sg}(\hat u_0)$ and $v_t=\operatorname{sg}(\hat u_t)$,
sample $Z\sim\operatorname{Bernoulli}(1/2)$ independently of $t$, and set
$V=(1-Z)v_0+Zv_t$. The third prediction is
$\hat u_{\mathrm{s}}=D_\theta(a,V)$, where $\mathrm{s}$ denotes the successor.
The complete objective is simply
\begin{equation}
    \mathcal L_{\alg}
    =
    \underbrace{\frac12\ell(\hat u_0,y)
    +\frac12\ell(\hat u_t,y)}_{\mathcal L_{\mathrm{end}}}
    +
    \underbrace{\vphantom{\frac12}\ell(\hat u_{\mathrm{s}},y)}_{\mathcal L_{\mathrm{roll}}}.
\label{eq:foco_loss}
\end{equation}
All branches regress to the same endpoint $y$; no explicit fixed-point,
spectral, contraction, or PDE-residual loss is required.

\textbf{Staged optimization.}
The generated states are detached and treated as new training inputs.
We backpropagate each of the three losses sequentially, release its graph,
accumulate gradients, and update $\theta$ once. Training therefore uses
three logical corrector evaluations, while every differentiable path
contains only one corrector application. This avoids recurrent
backpropagation and keeps live corrector-activation storage independent
of the deployment refinement depth.

\subsection{Test-Time Refinement}
\label{sec:foco_inference}

At test time, we freeze $B_\phi$ and $G_\theta$, initialize $u_0=B_\phi(a)$,
and apply Eq.~(\ref{eq:foco_iteration}) $K$ times to return $u_K$
(Algorithm~\ref{alg:foco}). For temporal PDEs, $k$ counts updates to the
same prediction at a fixed forecast horizon $h$. We use two schedules
for the update weight $\eta_k$.
\begin{equation}
\eta_k^{\mathrm{ind}}=
\begin{cases}
1, & k=0,1,\\
q^{k-1}, & k\ge2,
\end{cases}
\quad\text{or}\quad
\eta_k^{\mathrm{aware}}(K)=\frac{1}{K-k}.
\label{eq:foco_schedules}
\end{equation}
The \emph{budget-independent} schedule lets us stop or continue the same
trajectory at any step. The first full update gives $u_1=\hat u_0$.
We use $q=0.5$ by default.

The \emph{budget-aware} schedule divides the current predicted correction
by the number of remaining steps, including the current one. To derive
this rule, consider the dynamics in auxiliary refinement time $\tau$,
\[
    \frac{dv}{d\tau}=D_\theta(a,v)-v=G_\theta(a,v),
    \qquad v(0)=u_0.
\]
An explicit Euler step of size $\eta_k$ recovers Eq.~(\ref{eq:foco_iteration}).
To map $0\le\tau<\infty$ to $0\le s<1$, set $\tau=-\log(1-s)$ and
$w(s)=v(-\log(1-s))$. The chain rule gives
\[
    \frac{dw}{ds}=\frac{dv}{d\tau}\frac{d\tau}{ds}
    =\frac{G_\theta(a,w)}{1-s}.
\]
Taking uniform Euler steps of size $1/K$ at $s_k=k/K$ yields
\[
    u_{k+1}=u_k+\frac{1/K}{1-k/K}G_\theta(a,u_k)
    =u_k+\frac{1}{K-k}G_\theta(a,u_k),\qquad k=0,\ldots,K-1.
\]
Appendix~\ref{app:foco_inference} discusses the final updates, and
Appendix~\ref{app:positioning} relates these dynamics to neural
ODEs~\citep{chen_neural_2018} and flow-based models~\citep{lipman_flow_2022,liu_flow_2023}.

\subsection{Theoretical Analysis}
\label{sec:foco_theory}

For fixed $a$, Eq.~\ref{eq:foco_iteration} is a learned relaxed Picard iteration for
the self-map $D_a:\mathcal U\to\mathcal U$, $D_a(u)=D_\theta(a,u)$
~\citep{kelley_iterative_1995,combettes_compositions_2015}.
We summarize its main properties below; all proofs and the Euler
interpretation are given in Appendix~\ref{app:foco_theory}.

\textbf{Implicit fixed-point consistency.}
For fixed $(a,y,\theta)$, write $\|\cdot\|=\|\cdot\|_{\mathcal U}$ and let
$\mathcal E_a=\mathbb E_t\mathcal L_{\mathrm{end}}$,
$\mathcal S_a=\mathbb E_{t,Z}\mathcal L_{\mathrm{roll}}$, and
$\mathcal R_a=\mathcal E_a+\mathcal S_a$.

\begin{proposition}[Loss-controlled consistency]
\label{prop:foco_consistency}
If $D_a$ is $L$-Lipschitz near $y$ and the supervised successor states, then
\[
    \delta_a:=\|D_a(y)-y\|
    \le L\sqrt{\mathcal E_a}+\sqrt{\mathcal S_a}
    \le \sqrt{(1+L^2)\mathcal R_a}.
\]
\end{proposition}

Thus, endpoint and successor supervision control the target fixed-point
residual without an explicit fixed-point loss; this implies approximate
stationarity, not contractivity.

\paragraph{Stochastic supervision and training complexity.}
Let $A$ denote one corrector's live activation storage, $P$ parameter and
optimizer storage, $S$ auxiliary state storage, and $K_{\mathrm{tr}}$
the number of recurrent updates unrolled during baseline training.

\begin{proposition}[Staged training complexity]
\label{prop:foco_training}
Conditioned on detached successor states, stochastic successor sampling is
unbiased for the corresponding two-branch semi-gradient. FOCO uses three
logical corrector evaluations with peak live storage
$\mathcal O(A+P+S)$, versus $K_{\mathrm{tr}}+1$ evaluations and
$\mathcal O(K_{\mathrm{tr}}A+P+S)$ for ordinary stored-graph recurrent
unrolling with a fixed-point evaluation.
\end{proposition}

For matched $K_{\mathrm{tr}}=6$ IRNO training, this reduces the corrector
count from seven to three while keeping live activation storage independent
of refinement depth; IRNO additionally supervises the recurrent trajectory
with progressive spectral losses which requires extra computation.

\textbf{Conditional refinement and transfer.}
\begin{theorem}[Finite-budget refinement]
\label{thm:foco_refinement}
Suppose $D_a:\Omega\to\Omega$ is $\rho$-contractive on a closed convex
$\Omega\subseteq\mathcal U$, with $0<\rho<1$, and $u_0,y\in\Omega$.
Define
\[
    Q_K=\prod_{k=0}^{K-1}\!\left[1-\eta_k(1-\rho)\right].
\]
Then
\[
    \|u_K-y\|
    \le
    Q_K\|u_0-y\|
    +(1-Q_K)\frac{\delta_a}{1-\rho}.
    \label{eq:foco_error_bound}
\]
Moreover, for two surrogate initializations $u_0,\tilde u_0\in\Omega$,
\[
    \|u_K-\tilde u_K\|
    \le Q_K\|u_0-\tilde u_0\|.
\]
For full updates, $Q_K=\rho^K$; for
$\eta_k=1/(K-k)$, $Q_K=\mathcal O(K^{-(1-\rho)})$.
\end{theorem}

The bound separates initialization error from learned fixed-point bias and
controls sensitivity to the base surrogate. Contractivity is a sufficient
condition, not a property guaranteed by training; convergence to a biased
fixed point need not monotonically improve target accuracy.
Appendix~\ref{app:foco_theory_scope} further connects successor supervision
to average error reduction and clarifies the roles of state coverage,
relaxation, and late-stage over-correction.

%% file: Sections/4-Experiments.tex
\section{Experiments}
\label{sec:experiments}

\subsection{Experimental Setup}
\label{sec:experimental_setup}

\textbf{Benchmarks.}
We evaluate \alg on five benchmarks spanning spatial super-resolution and
two- and three-dimensional PDE dynamics: ERA5 $16\times$ global weather
super-resolution from SuperBench~\citep{ren_superbench_2023,chen_data-efficient_2024,hassan_bubbleml_2023},
Turbulent Radiative Layer (TR-2D), Active Matter, and three-dimensional
magnetohydrodynamics (MHD) from The Well~\citep{ohana_well_2025}, and
Wave Layer from Poseidon dataset~\citep{herde_poseidon_2024,mousavi_rigno_2025,wen_geometry_2026}.
On benchmarks shared with IRNO, we use the same data splits and
normalization~\citep{liu_iterative_2026,ohana_well_2025}.
TR-2D, Active Matter, and MHD use four consecutive states to predict the
next state, while Wave Layer uses the current wave field and static
wave-speed coefficient. Dataset details are provided in
Appendix~\ref{app:dataset_details}.

\textbf{PDE Surrogate and Baselines.}
The main experiments use independently trained FNO, TFNO, and Transolver
surrogates~\citep{li_fourier_2021,kossaifi_multi-grid_2023,wu_transolver_2024},
which remain frozen during corrector training and evaluation.
We reproduce IRNO~\citep{liu_iterative_2026} using the same frozen checkpoints and the same corrector
architecture as \alg, providing a controlled comparison under a common
training and evaluation pipeline. Accordingly, all reported Base, IRNO,
and \alg results are obtained from our checkpoints; only the
ResUNet-HFS~\citep{khodakarami_mitigating_2025} and
HiNOTE~\citep{luo_hierarchical_2024} results in
Table~\ref{tab:ERA5_main} are quoted from~\citet{liu_iterative_2026}.
Following IRNO, we use a lightweight U-Net corrector, but adopt a modernized
design with residual and attention blocks. Exact architectures and training
configurations are provided in Appendix~\ref{app:base_operators}.

\textbf{Metrics and Refinement Protocol.}
We report SuperBench RFNE and ACC for ERA5. On the dynamical
benchmarks, we report normalized mean squared error
(NMSE) and variance-scaled root mean squared error (VRMSE).
For all methods, we follow The Well~\citep{ohana_well_2025} by computing
VRMSE separately for each sample and field before averaging.
Appendix~\ref{app:evaluation} (Table~\ref{tab:vrmse_protocol_comparison})
shows how the joint-channel formula in IRNO's appendix~\citep{liu_iterative_2026}
affects the measured improvement on Active Matter.
Unless stated otherwise, \alg uses the budget-independent schedule
with one full update at $K=1$ and two full updates at $K=2$.
The discretization study in
Section~\ref{sec:test_time_scaling} uses the budget-aware schedule
(Section~\ref{sec:foco_inference}), which at $K=2$ takes a half step
followed by a full step.

\subsection{Main Results}
\label{sec:main_results}

\begin{figure*}[t]
    \centering
    \includegraphics[width=0.85\textwidth]
    {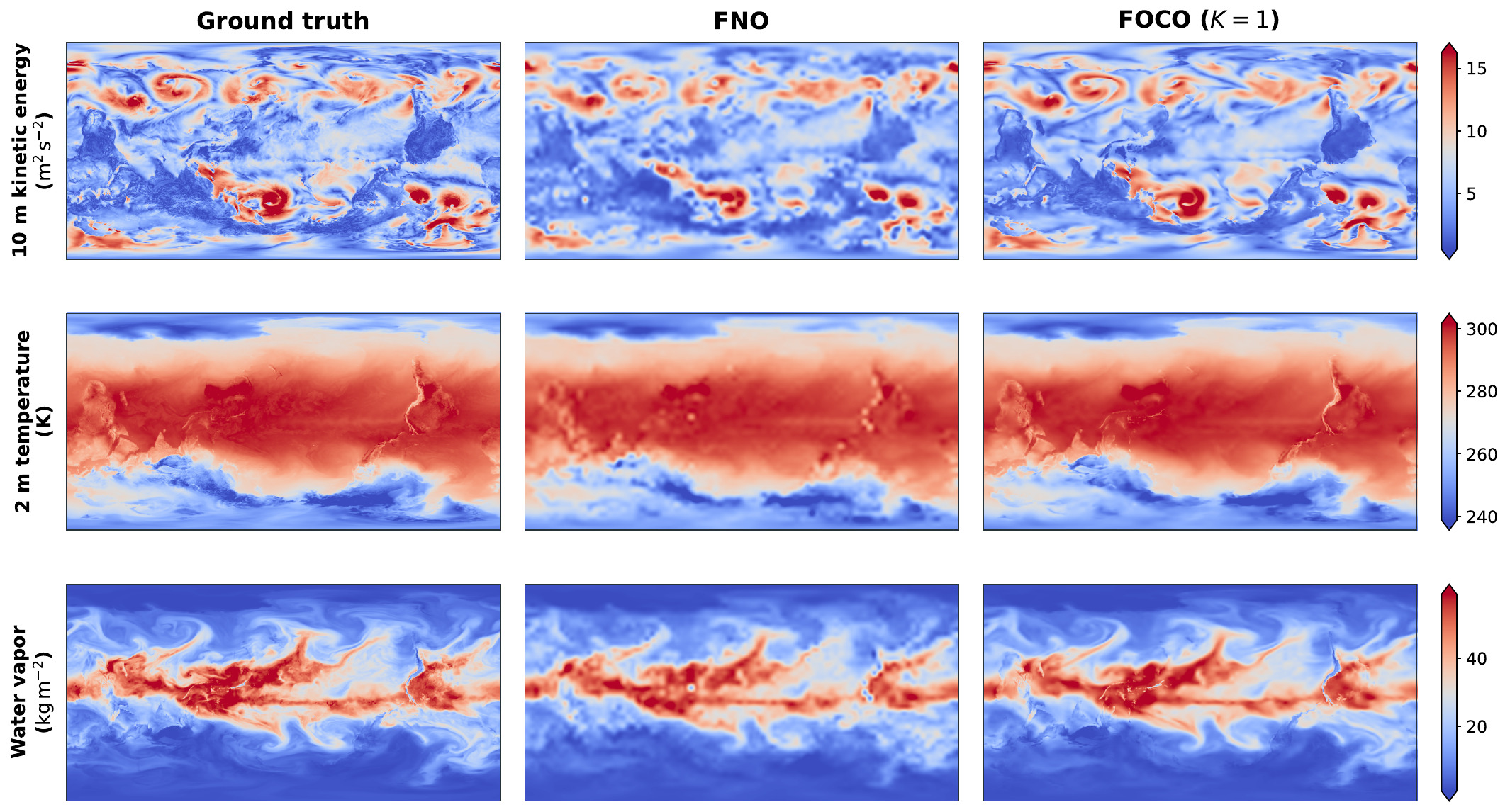}
    \caption{ERA5 $16\times$ super-resolution. Each row shows the ground truth,
    the frozen FNO prediction, and the result of one \alg{} update ($K=1$)
    on a shared color scale.}
    \label{fig:era5_qualitative}
\end{figure*}

\begin{figure*}[t]
    \centering
    \includegraphics[trim=0 0 0 2cm, clip, width=0.98\textwidth]
    {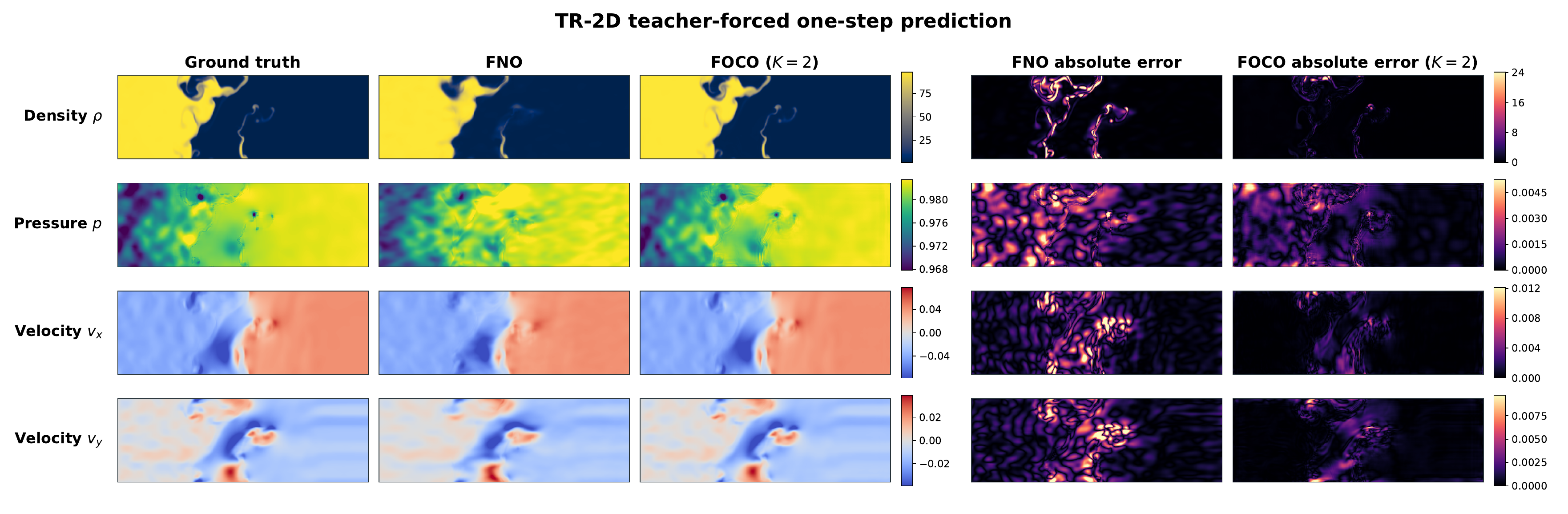}
    \caption{Teacher-forced one-step prediction on TR-2D. Two \alg{} refinement steps ($K=2$) improve the frozen FNO prediction and reduce the absolute error across all physical variables.}
    \label{fig:tr2d_teacher_forced}
\end{figure*}

Across all five benchmarks, \alg consistently improves frozen PDE surrogates
with only one or two correction steps. On ERA5 $16\times$ super-resolution,
a single \alg update already surpasses the reproduced IRNO after six
refinement steps, while recovering substantially sharper small-scale
structure in all three weather variables
(Figure~\ref{fig:era5_qualitative}). On the dynamical benchmarks,
\alg outperforms IRNO on all eight dataset--metric comparisons at $K=1$
and on seven of eight at $K=2$, with the remaining comparison essentially
tied. Figure~\ref{fig:tr2d_teacher_forced} provides a field-level view on TR-2D,
where two refinement steps substantially reduce localized errors across
density, pressure, and both velocity components. The advantage is particularly pronounced on the challenging 3D MHD
system, where two corrections reduce the base-model NMSE by $78.6\%$.
Figure~\ref{fig:mhd64_qualitative} shows that refinement recovers magnetic
structures that are largely absent from the single-pass prediction.

These results highlight an important distinction from recurrent refinement:
\alg does not need a long supervised training trajectory to obtain strong
multi-step corrections. Its three depth-one training evaluations are sufficient
to produce a reusable correction map that is already highly effective in the
first few inference steps. We therefore emphasize $K=1$ and $K=2$ in the
main comparison; longer-budget behavior is studied in
Section~\ref{sec:test_time_scaling} and Appendix~\ref{app:additional_results}.

\begin{figure*}[t]
    \centering
    \includegraphics[width=0.9\textwidth]{
        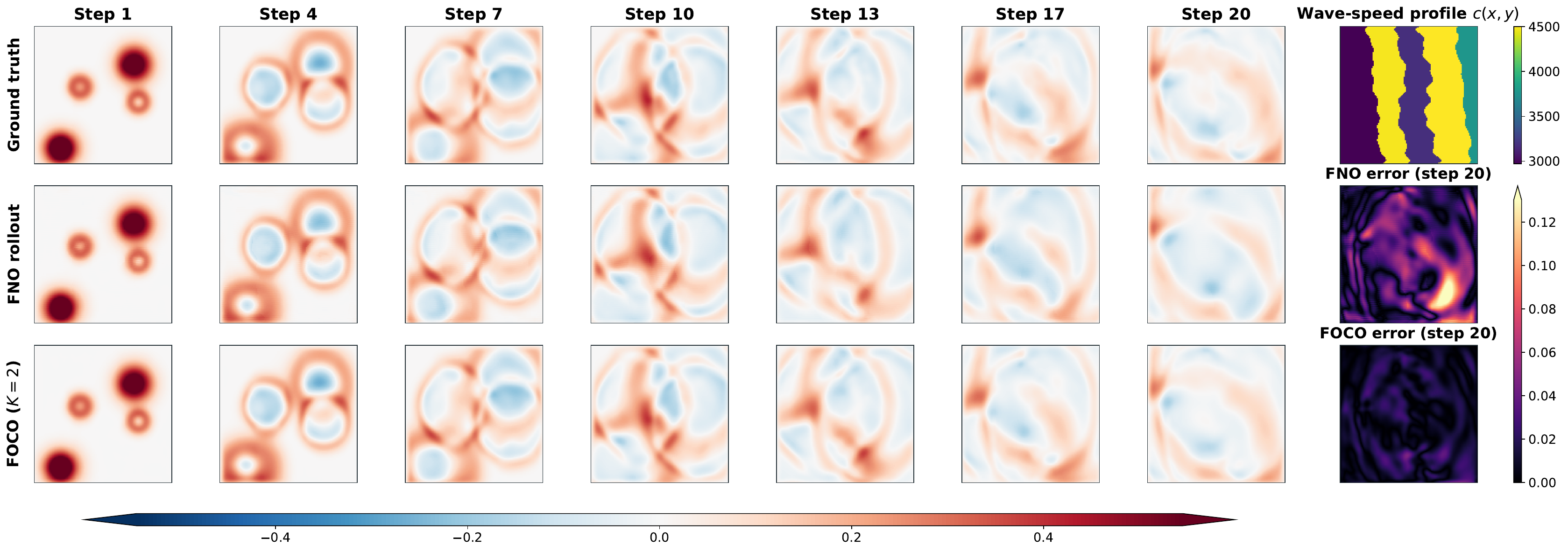
    }
    \caption{
        Autoregressive rollout on Wave Layer.
        Ground-truth, FNO, and FOCO predictions are shown at forecast
        steps $1$, $4$, $7$, $10$, and $20$.
        FOCO applies two refinement updates ($K=2$) after every surrogate
        prediction and feeds the corrected state into the next temporal
        transition. The final column shows the wave-speed profile
        $c(x,y)$ and the absolute errors at step $20$.
    }
    \label{fig:wave_layer_rollout}
\end{figure*}

\begin{figure*}[h]
    \centering
    \includegraphics[width=0.85\textwidth]{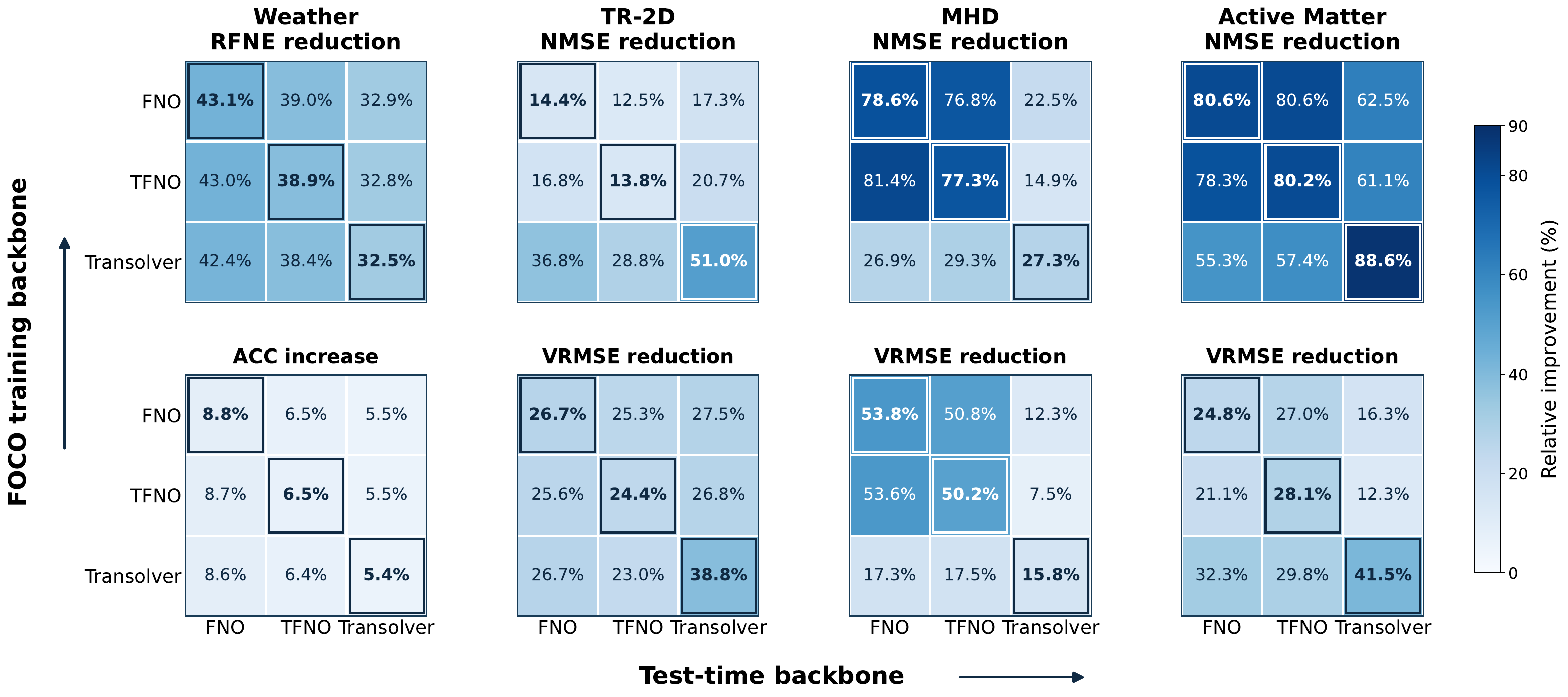}
    \caption{
        Zero-shot cross-operator transfer of FOCO across four physical systems.
        Rows indicate the frozen surrogate used to train FOCO, while columns
        indicate the surrogate corrected at test time.
        Bold outlined diagonal entries use matched training and test-time
        surrogates; off-diagonal entries evaluate transfer without retraining.
        Values report relative improvement over the corresponding uncorrected
        test-time surrogate, with higher values indicating better performance.
    }
    \label{fig:foco_cross_operator_transfer}
\end{figure*}

\subsection{Autoregressive Rollout}
\label{sec:long_rollout}

A one-step corrector is useful for dynamical systems only if its outputs remain
reliable when fed back into future predictions. We therefore place \alg inside
the autoregressive loop: after every frozen-surrogate prediction, two correction
steps are applied before the corrected state is returned to the history.

The benefit persists throughout the rollout on all four dynamical systems,
showing that \alg suppresses rather than merely postpones error accumulation.
The effect is especially strong for MHD and Wave Layer. On the full $20$-step
Wave Layer rollout, \alg reduces terminal NMSE by $84.8\%$ relative
to the uncorrected FNO (Table~\ref{tab:long_rollout_nmse}).
Figure~\ref{fig:wave_layer_rollout} shows that the corrected rollout preserves
the propagating wave structure long after the uncorrected surrogate begins to
lose fidelity. Thus, \alg improves the evolving trajectory itself rather than
only post-processing its terminal state.
Additional result and comparison with IRNO are reported in Appendix~\ref{app:autoreg}.

\subsection{Computational Efficiency}
\label{sec:computational_efficiency}

The predictive gains of \alg do not come from a more expensive training
procedure. We compare against a capacity- and batch-matched IRNO reproduction
using the same frozen FNO, corrector architecture, data, precision, and
activation checkpointing. Across TR-2D, Active Matter, and MHD, \alg trains
$2.00$--$2.14\times$ faster per epoch while reducing peak allocated GPU
memory by $66.2$--$76.4\%$.

The improvement follows directly from the training graph. \alg uses three
corrector evaluations whose differentiable depth is one, whereas the matched
IRNO objective uses six recurrent refinement steps plus a fixed-point
evaluation, with a maximum differentiable depth of six and additional
spectral-loss computation. Consequently, \alg uses $57.1\%$ fewer logical
corrector evaluations and eliminates recurrent backpropagation through the
refinement trajectory. This reduction becomes particularly important for
high-dimensional 3D PDEs, where storing recurrent solution-field activations
is expensive. Full profiling details are given in
Appendix~\ref{app:training_efficiency}.

\begin{table*}[t]
    \centering
    \caption{
        Capacity- and batch-matched training efficiency.  Batch denotes the
        per-GPU batch size.  Epoch time includes data loading and optimization;
        peak memory is measured with
        \texttt{torch.cuda.max\_memory\_allocated}.  Values are medians over
        three complete epochs after warm-up.  Lower time and memory are better;
        the better raw measurements are shown in bold.
    }
    \label{tab:training_efficiency_main}
    \small
    \setlength{\tabcolsep}{6pt}
    \renewcommand{\arraystretch}{1.08}
    \begin{tabular}{@{}lcrrrrrr@{}}
        \toprule
        Dataset
        & Batch
        & \multicolumn{3}{c}{Peak allocated memory (GiB)}
        & \multicolumn{3}{c}{Time per epoch (s)} \\
        \cmidrule(lr){3-5}
        \cmidrule(lr){6-8}
        & & IRNO & \alg{} & Reduction
        & IRNO & \alg{} & Speedup \\
        \midrule
        TR-2D
        & 32
        & 20.99 & \textbf{6.48} & 69.15\%
        & 323.52 & \textbf{161.91} & $2.00\times$ \\
        Active Matter
        & 32
        & 30.93 & \textbf{7.31} & 76.36\%
        & 868.89 & \textbf{412.66} & $2.11\times$ \\
        MHD
        & 1
        & 2.98 & \textbf{1.01} & 66.15\%
        & 2024.64 & \textbf{943.96} & $2.14\times$ \\
        \bottomrule
    \end{tabular}
\end{table*}

\begin{table*}[h]
\centering
\caption{ERA5 16$\times$ super-resolution results based on the FNO surrogate.
$K$ denotes the number of refinement steps. Improvements are measured relative
to the base model (FNO). Best values are shown in bold.}
\label{tab:ERA5_main}

\scriptsize
\setlength{\tabcolsep}{2.5pt}
\renewcommand{\arraystretch}{1.08}

\resizebox{\textwidth}{!}{%
\begin{tabular}{@{}lccccccc@{}}
\toprule
Metric $\backslash$ Method
& ResUNet-HFS
& HiNOTE
& Base Model
& IRNO ($K=1$)
& IRNO ($K=2$)
& IRNO ($K=6$)
& FOCO (Ours, $K=1$) \\
\midrule

ACC $\uparrow$
& 0.8915
& 0.9055
& 0.8539
& 0.9113
& 0.9171
& 0.9205
& \textbf{0.9282} \\

Relative gain (\%)
& --
& --
& --
& 6.72\%
& 7.39\%
& 7.79\%
& \textbf{8.69\%} \\
\midrule

RFNE $\downarrow$
& 0.2253
& 0.2222
& 0.2584
& 0.1850
& 0.1718
& 0.1626
& \textbf{0.1476} \\

Relative gain (\%)
& --
& --
& --
& 28.38\%
& 33.50\%
& 37.05\%
& \textbf{42.88\%} \\

\bottomrule
\end{tabular}%
}
\end{table*}

\begin{table}[!t]
\centering
\caption{Comparison of IRNO and FOCO across physical systems.
Both NMSE and VRMSE are lower-is-better metrics. Relative gains at
$K=2$ are computed with respect to the corresponding FNO base-model error.
The best one-step results are marked with $\sbest{brown}$ color, and the best
2-step results are shown in $\best{bold}$.}
\label{tab:reg_result_nonGP}

\scriptsize
\setlength{\tabcolsep}{2.2pt}
\renewcommand{\arraystretch}{1.08}

\resizebox{\columnwidth}{!}{%
\begin{tabular}{@{}llccccccc@{}}
\toprule
\multirow{2}{*}{Dataset}
& \multirow{2}{*}{Metric}
& \multirow{2}{*}{Base Model}
& \multicolumn{2}{c}{Refinement ($K=1$)}
& \multicolumn{2}{c}{Refinement ($K=2$)}
& \multicolumn{2}{c}{Relative gain at $K=2$ (\%)} \\
\cmidrule(lr){4-5}
\cmidrule(lr){6-7}
\cmidrule(lr){8-9}
&
&
& IRNO
& FOCO
& IRNO
& FOCO
& IRNO
& FOCO \\
\midrule

\multirow{2}{*}{TR-2D}
& NMSE
& 0.07623
& 0.06711
& $\sbest{0.06592}$
& 0.06627
& \textbf{0.06524}
& 13.07\%
& \textbf{14.41\%} \\
& VRMSE
& 0.2989
& 0.2305
& $\sbest{0.2231}$
& 0.2246
& \textbf{0.2191}
& 24.87\%
& \textbf{26.69\%} \\
\midrule

\multirow{2}{*}{Active Matter}
& NMSE
& 0.008459
& 0.002554
& $\sbest{0.002045}$
& 0.001908
& \textbf{0.001643}
& 77.44\%
& \textbf{80.57\%} \\
& VRMSE
& 0.1990
& 0.1549
& $\sbest{0.1515}$
& \textbf{0.1495}
& 0.1497
& \textbf{24.85\%}
& 24.76\% \\
\midrule

\multirow{2}{*}{MHD}
& NMSE
& 0.08645
& 0.03913
& $\sbest{0.02256}$
& 0.03159
& \textbf{0.01851}
& 63.46\%
& \textbf{78.59\%} \\
& VRMSE
& 0.2951
& 0.2172
& $\sbest{0.1499}$
& 0.1892
& \textbf{0.1363}
& 35.90\%
& \textbf{53.81\%} \\
\midrule

\multirow{2}{*}{Wave Layer}
& NMSE
& 0.004849
& 0.0005656
& $\sbest{0.0004845}$
& 0.0003726
& \textbf{0.0003650}
& 92.32\%
& \textbf{92.47\%} \\
& VRMSE
& 0.07530
& 0.02261
& $\sbest{0.02103}$
& 0.01877
& \textbf{0.01869}
& 75.08\%
& \textbf{75.17\%} \\

\bottomrule
\end{tabular}%
}
\end{table}

\begin{table}[!t]
\centering
\caption{
Autoregressive long-rollout performance of FOCO across physical systems.
At every temporal transition, FOCO applies two correction steps to the
prediction of the frozen surrogate. We report the terminal normalized MSE
(NMSE) at rollout horizon $h$. Relative gain is calculated with respect to
the corresponding uncorrected base rollout. Lower NMSE is better.
}
\label{tab:long_rollout_nmse}

\scriptsize
\setlength{\tabcolsep}{4.0pt}
\renewcommand{\arraystretch}{1.08}

\resizebox{\textwidth}{!}{%
\begin{tabular}{@{}llcccccccc@{}}
\toprule
\multirow{2}{*}{Dataset}
& \multirow{2}{*}{Method}
& \multicolumn{8}{c}{Rollout horizon} \\
\cmidrule(lr){3-10}
&
& $h=1$
& $h=2$
& $h=3$
& $h=4$
& $h=5$
& $h=6$
& $h=7$
& $h=20$ \\
\midrule

\multirow{3}{*}{TR-2D}
& Base
& 0.07623
& 0.1147
& 0.1507
& 0.1866
& 0.2224
& 0.2540
& 0.2851
& -- \\
& FOCO
& 0.06525
& 0.09769
& 0.1265
& 0.1549
& 0.1827
& 0.2109
& 0.2361
& -- \\
& Gain (\%)
& 14.41\%
& 14.86\%
& 16.01\%
& 17.00\%
& 17.85\%
& 16.96\%
& 17.18\%
& -- \\
\midrule

\multirow{3}{*}{Active Matter}
& Base
& 0.008459
& 0.02296
& 0.04633
& 0.08213
& 0.1335
& 0.2026
& 0.2888
& -- \\
& FOCO
& 0.001643
& 0.006242
& 0.01611
& 0.03369
& 0.06117
& 0.1006
& 0.1535
& -- \\
& Gain (\%)
& 80.57\%
& 72.81\%
& 65.23\%
& 58.98\%
& 54.19\%
& 50.36\%
& 46.85\%
& -- \\
\midrule

\multirow{3}{*}{MHD}
& Base
& 0.08646
& 0.2101
& 0.3706
& 0.6345
& 1.095
& 1.847
& 2.946
& -- \\
& FOCO
& 0.01851
& 0.05856
& 0.1252
& 0.2260
& 0.3622
& 0.5323
& 0.7360
& -- \\
& Gain (\%)
& 78.59\%
& 72.13\%
& 66.21\%
& 64.38\%
& 66.93\%
& 71.18\%
& 75.02\%
& -- \\
\midrule

\multirow{3}{*}{Wave Layer}
& Base
& 0.004849
& 0.01056
& 0.01598
& 0.02135
& 0.02668
& 0.03200
& 0.03724
& 0.06777 \\
& FOCO
& 0.0003650
& 0.0009366
& 0.001574
& 0.002232
& 0.002891
& 0.003542
& 0.004162
& 0.01032 \\
& Gain (\%)
& 92.47\%
& 91.13\%
& 90.15\%
& 89.55\%
& 89.16\%
& 88.93\%
& 88.82\%
& 84.77\% \\

\bottomrule
\end{tabular}%
}
\end{table}

\subsection{Refinement Dynamics Across Discretizations}
\label{sec:test_time_scaling}

Under the budget-aware schedule (Section~\ref{sec:foco_inference}),
$K$ sets the Euler step size $1/K$ in refinement time.
As in ODE sampling for flow matching and diffusion
models~\citep{lipman_flow_2022,karras_elucidating_2022}, we vary the
discretization while keeping the learned field and initial predictions fixed.
A finer grid can reveal more of the path even when the final error changes little.
Consistency models predict a trajectory's
endpoint~\citep{song_consistency_2023}, while MeanFlow predicts its
average velocity over an interval~\citep{geng_mean_2025}. Similarly,
\alg predicts the full remaining correction in one evaluation.
If $D_\theta(a,u_k)=\hat u_0$ at every step, the uncapped rule gives
$u_k=(1-s_k)u_0+s_k\hat u_0$ with $s_k=k/K$, so every grid traces
the same line to the same endpoint.

Figure~\ref{fig:foco_test_time_scaling} in Appendix~\ref{app:spectral_test_time_scaling}
shows similar gains over the frozen FNO across $K\in\{1,2,4,8,16,32\}$.
Test NMSE decreases at every step of all 24 runs. For each system
and metric, $K=1$ captures over $90\%$ of the largest
error reduction among the six budgets, and every tested $K\ge2$ captures
over $95\%$. We therefore recommend \textbf{two refinement steps} in
practice. Under the budget-aware schedule, \alg takes a half step and then applies
the full correction predicted at the midpoint.

Larger budgets let us trace how \alg transforms an imperfect surrogate
prediction in solution space. At matched refinement times
$s\in\{1/4,1/2,3/4\}$, we compare each
error $E$ (NMSE or VRMSE) across successive grids. The relative gap
$|E_K(s)-E_{2K}(s)|/E_{2K}(s)$ shrinks with each doubling of $K$ in
all 24 comparisons (four systems, two metrics, three times). Its maximum
falls from $2.21\%$ for $(4,8)$ to $1.02\%$ for $(8,16)$ and $0.48\%$
for $(16,32)$. The increasingly close agreement between error curves
supports the view that \alg learns continuous refinement dynamics.
Under the contraction assumption in Section~\ref{sec:foco_theory},
these dynamics guide the prediction toward the fixed point of the
learned endpoint map. We next test whether the same correction field
transfers across surrogates.

\subsection{Zero-Shot Cross-Operator Transfer}
\label{sec:cross_operator_transfer}

For each task, we train a corrector on predictions from one frozen
surrogate (FNO, TFNO, or Transolver) and apply it to the other two
without fine-tuning. We keep the physical task, spatial discretization,
and normalization fixed. Figure~\ref{fig:foco_cross_operator_transfer}
reports two full updates on TR-2D, Active Matter, and MHD, and a full
update followed by a half step on ERA5. Appendix~\ref{app:cross_operator_transfer_complete}
provides detailed results, including the one-step ERA5 comparison.

The transferred corrector improves both metrics in all 24 cross-operator
pairings across the four tasks. For example, on MHD, the corrector trained
on FNO predictions reduces Transolver's NMSE by $22.48\%$.
Together with the trajectories in Section~\ref{sec:test_time_scaling},
these results suggest that \alg learns a refinement rule that extends
beyond the errors of any one surrogate and transfers across architectures
within the same physical task.

\subsection{Ablation Study}
\label{sec:ablation}

We further examine the main design choices of \alg.
Logit-Normal sampling provides the strongest overall two-step performance,
while self-generated states outperform oracle linear interpolation and remain
more stable under deeper refinement, supporting the importance of matching the
states encountered during iterative inference. Residual prediction is also
substantially more effective than asking the lightweight corrector to directly
reconstruct the full PDE solution. Appendix~\ref{app:ablation} gives the
complete ablations and relates the one-step residual baseline to those
studied in IRNO~\citep{liu_iterative_2026}.
For an ablation of the individual loss terms, see Appendix~\ref{app:refinement_supervision}.

%% file: Sections/5-Conclusion.tex
\section{Conclusion}

We introduced \emph{Flow Corrector} (FOCO), a post-hoc framework that turns
frozen PDE surrogates into iteratively refinable predictors with controllable
test-time computation. By learning from self-generated refinement states
without recurrent backpropagation, FOCO substantially reduces training cost
while supporting refinement budgets far beyond the training horizon. Across
five benchmarks, FOCO consistently improves frozen surrogates, remains
effective in long autoregressive rollouts, and transfers zero-shot across
different surrogate architectures within the same physical task. Two limitations remain. First, the current method uses prescribed refinement
schedules and budgets rather than adapting computation to individual
predictions. Second, our transfer study is restricted to compatible surrogate
architectures within the same physical task. Future work could explore
adaptive stopping and step-size selection, as well as transfer across
discretizations, geometries, and physical systems. More broadly, FOCO makes
inference-time computation a controllable resource for scientific surrogate
modeling. Code is available at https://github.com/yzshi5/FOCO

%% file: Sections/Appendix.tex
\section{Scope of the Comparison with Prior Work}
\label{app:positioning}

We measure the improvement a corrector provides over a fixed surrogate
prediction. Among the methods in Table~\ref{tab:foco_positioning}, IRNO
is the only baseline that lets us hold the initial field, corrector
architecture, and number of corrector calls fixed. We omit numerical
comparisons with PDE-Refiner and RecurrSim because their training
procedures change the predictor itself.

\begin{table}[htbp]
\centering
\caption{Experimental settings for post-hoc refinement. IRNO and \alg
start from the same frozen FNO output on each test input.}
\label{tab:foco_positioning}
\footnotesize
\setlength{\tabcolsep}{3pt}
\renewcommand{\arraystretch}{1.15}
\begin{tabular*}{\linewidth}{@{\extracolsep{\fill}}lclcl@{}}
\toprule
\multicolumn{5}{@{}l}{\textbf{(a) What each method trains and evaluates}} \\
\addlinespace[2pt]
\textbf{Method} & \textbf{Frozen base} & \textbf{Trainable network}
& \textbf{Gradient depth} & \textbf{Inference per prediction} \\
\midrule
PDE-Refiner & No & U-Net (157M) & 1 stage
& 1 forecast + 3 denoising calls \\
RecurrSim & No & RecurrViT (75M) & $\leq 4$ updates
& 2--32 latent updates \\
\cmidrule(lr){1-5}
IRNO & \textbf{Yes} & U-Net corrector & 6 updates
& 1 FNO call + $K$ corrections \\
\alg & \textbf{Yes} & U-Net corrector & 1 update
& 1 FNO call + $K$ corrections \\
\bottomrule
\end{tabular*}

\smallskip
\begin{tabular*}{\linewidth}{@{\extracolsep{\fill}}lcccccc@{}}
\multicolumn{7}{@{}l}{\textbf{(b) Shared IRNO and \alg settings} (width-32 U-Net, 100 epochs, AdamW, initial LR $5\times10^{-4}$)} \\
\addlinespace[2pt]
\textbf{Task} & \textbf{Training grid} & \textbf{Output grid}
& \textbf{Normalization} & \textbf{Parameters} & \textbf{Batch} & \textbf{Shared $K$} \\
\midrule
ERA5 $16\times$ & $128^2$ crops & $720\times1440$ & Channel RMS
& 1.699M & 64 & 1 \\
Active Matter & $256^2$ fields & $256\times256$ & GroupNorm
& 1.717M & 32 & 1, 2 \\
\bottomrule
\end{tabular*}

\smallskip
\begin{minipage}{\linewidth}
\footnotesize
Panel (a) counts full simulator parameters for PDE-Refiner on $64\times64$
Kolmogorov flow~\citep{lippe_pde-refiner_2023} and RecurrSim on Active
Matter~\citep[Table~2 and Fig.~21]{abdul_majid_test-time_2026}. Gradient
depth counts successive stages on the longest gradient path. Panel (b)
counts only corrector parameters. Shared $K$ lists the correction counts
reported for both methods in Tables~\ref{tab:ERA5_main} and~\ref{tab:reg_result_nonGP}.
\end{minipage}
\end{table}

\subsection{PDE-Refiner and the Cost of Denoising}
\label{app:position_pde_refiner}

PDE-Refiner uses a conditional diffusion model in its published
experiments~\citep[Sec.~3.1]{lippe_pde-refiner_2023}. A single network
learns to make the initial forecast and to denoise fields at successive
noise levels. Reproducing this setup would require training a new predictor.
Adding a separate denoiser to a frozen surrogate would change the method.

On $64\times64$ Kolmogorov flow, the three denoising calls extended the
accurate forecast horizon at $4.09\times$ the rollout time of a single-pass
U-Net. On one NVIDIA A100, generating 16 trajectories of 20 simulated
seconds each took $16.53$\,s for PDE-Refiner and $4.04$\,s for the
baseline trained with mean squared error~\citep[Sec.~4.3 and
Appendix~D.3]{lippe_pde-refiner_2023}.

These timings are specific to Kolmogorov flow. On our larger inference
grids, ERA5 requires three output channels at $720\times1440$ and Active
Matter requires eleven at $256\times256$. To avoid training and repeatedly
evaluating a generative solver, we run the frozen surrogate once per
prediction and use a deterministic corrector for subsequent updates.

\subsection{RecurrSim and Refinement Inside the Simulator}
\label{app:position_recurrsim}

RecurrSim jointly trains an encoder, a shared recurrent block, and a
decoder. The block repeatedly updates a latent state before the decoder
produces the physical fields~\citep[Sec.~3]{abdul_majid_test-time_2026}.
Once trained, the simulator supports different recurrent depths. To adapt
an existing feedforward surrogate, one must select internal layers to
repeat, condition them on the encoded input, and train the resulting
architecture. Users who have access only to the surrogate's inputs and
predicted fields cannot retrofit it in this way.

On Active Matter, \citet[Table~2]{abdul_majid_test-time_2026} compare
a 75M-parameter RecurrViT with a 130M-parameter vision transformer.
Their comparison measures the effect of changing the simulator.
Our comparison measures how much each corrector improves the same FNO
output.

Training also requires choosing a distribution over recurrent depths.
RecurrSim limits activation storage by backpropagating through at most the
last four updates in its main experiments. The forward pass still executes
every sampled update. The authors report that increasing the mean training
depth can reduce accuracy when only a few updates are used at inference
\citep[Appendices~D and~E]{abdul_majid_test-time_2026}.

\subsection{From Generative Flows to PDE Surrogate Refinement}
\label{app:position_flow}

Multistep denoising requires repeated network evaluations, as illustrated
by the rollout timings for PDE-Refiner on a $64\times64$ grid
(Appendix~\ref{app:position_pde_refiner}). To limit full-field evaluations
on ERA5, we refine the frozen surrogate's $720\times1440$ prediction
with one deterministic correction (Table~\ref{tab:ERA5_main}).

As in flow matching~\citep{lipman_flow_2022,liu_flow_2023}, we sample
intermediate states along a path. In \alg, the first correction defines
the segment from $u_0$ to $\hat u_0$, while the reference solution $y$
remains the target throughout. By Eq.~(\ref{eq:foco_partial}),
\begin{equation}
    y-u_t = (1-t)(y-u_0) + t(y-\hat u_0).
    \label{eq:position_foco_path}
\end{equation}
The second term captures the error left by the first update. When
$V=\operatorname{sg}(\hat u_0)$, the successor loss in Eq.~(\ref{eq:foco_loss})
directly supervises the next correction of that field.

\subsection{Neural ODEs and Lyapunov Training}

Neural ODEs integrate a learned vector field~\citep{chen_neural_2018}.
In \alg, the endpoint map defines the auxiliary ODE
$dv/d\tau=D_\theta(a,v)-v$ (Section~\ref{sec:foco_inference}).
LyaNet~\citep{rodriguez_lyanet_2022} trains on sampled states with a
Lyapunov decrease condition to promote stable dynamics. \alg uses only
endpoint error on sampled states. Our convergence result assumes that
the learned map is contractive on an invariant region
(Appendix~\ref{app:foco_theory_scope}).

\newpage

\section{Training and Inference Algorithm}
\label{app:foco_notation}

\begin{center}
\small
\begin{tabular}{@{}ll@{}}
\toprule
Symbol & Meaning\\
\midrule
$a\in\mathcal A,\ y\in\mathcal U$ & PDE input and reference solution for one training pair\\
$B_\phi:\mathcal A\to\mathcal U$ & Frozen surrogate giving the initial estimate $u_0=B_\phi(a)$\\
$G_\theta:\mathcal A\times\mathcal U\to\mathcal U$ & Trainable network predicting the residual correction\\
$D_\theta:\mathcal A\times\mathcal U\to\mathcal U$ & Shared endpoint map $D_\theta(a,u)=u+G_\theta(a,u)$\\
$t,\ u_t$ & Interpolation fraction and the resulting partial estimate\\
$\operatorname{sg}$ & Stop-gradient operator preserving the forward value\\
$v_0,\ v_t$ & Detached predictions $\operatorname{sg}(\hat u_0)$ and $\operatorname{sg}(\hat u_t)$\\
$Z,\ V$ & Binary selector and selected state $V=(1-Z)v_0+Zv_t$\\
$\hat u_0,\ \hat u_t,\ \hat u_{\mathrm{s}}$ & Predictions from $u_0$, $u_t$ and $V$, respectively, all in $\mathcal U$\\
$k,\ K,\ \eta_k$ & Completed updates, total updates and step size for update $k+1$\\
$T_k,\ u_K$ & Relaxed update at fixed $a$ and final prediction after $K$ calls\\
$n,\ h$ & Physical snapshot index and forecast horizon in physical steps\\
\bottomrule
\end{tabular}
\end{center}

\begin{algorithm}[h]
\caption{\alg training and test-time iterative refinement.}
\label{alg:foco}
\begin{algorithmic}[1]

\Require Frozen surrogate $B_\phi$, trainable corrector $G_\theta$,
loss $\ell$, distribution $p(t)$

\Statex
\Procedure{Train}{$\mathcal{B}=\{(a_i,y_i)\}_{i=1}^{m}$}

    \State $a\gets(a_1,\ldots,a_m)$,
           $y\gets(y_1,\ldots,y_m)$
    \State $u_0\gets\operatorname{sg}\!\left(B_\phi(a)\right)$
        \Comment{Frozen base prediction}
    \State Sample $t_i\sim p(t)$ and
           $Z_i\sim\operatorname{Bernoulli}(1/2)$ independently
    \State Zero accumulated parameter gradients

    \Statex
    \State $\hat u_0\gets D_\theta(a,u_0)$
        \Comment{Corrector evaluation 1}
    \State $\Delta_0\gets\operatorname{sg}(\hat u_0-u_0)$
    \State $v_0\gets\operatorname{sg}(\hat u_0)$
    \State Backpropagate $\frac{1}{2}\ell(\hat u_0,y)$; release graph

    \Statex
    \State $(u_t)_i\gets (u_0)_i+t_i(\Delta_0)_i$,
           \quad $i=1,\ldots,m$
    \State $\hat u_t\gets D_\theta(a,u_t)$
        \Comment{Corrector evaluation 2}
    \State $v_t\gets\operatorname{sg}(\hat u_t)$
    \State Backpropagate $\frac{1}{2}\ell(\hat u_t,y)$; release graph

    \Statex
    \For{$i=1,\ldots,m$}
        \State $V_i\gets
        \begin{cases}
            (v_0)_i, & Z_i=0,\\
            (v_t)_i, & Z_i=1
        \end{cases}$
    \EndFor
    \State $\hat u_{\mathrm{s}}\gets D_\theta(a,V)$
        \Comment{Corrector evaluation 3}
    \State Backpropagate $\ell(\hat u_{\mathrm{s}},y)$; release graph

    \State Update $\theta$ once using the accumulated gradients

\EndProcedure

\Statex
\Statex

\Procedure{Refine}{$a,K,\{\eta_k\}_{k=0}^{K-1}$}

    \State $u_0\gets B_\phi(a)$
        \Comment{Frozen surrogate evaluation}
    \For{$k=0,\ldots,K-1$}
        \State $u_{k+1}
        \gets T_k(u_k)=u_k+\eta_k G_\theta(a,u_k)$
    \EndFor
    \State \Return $u_K$

\EndProcedure

\end{algorithmic}
\end{algorithm}
\clearpage

\section{Proofs and Supplementary Analysis}
\label{app:foco_theory}

\subsection{Notation and Implicit Fixed-Point Consistency}
\label{app:foco_consistency}

Fix a conditioning--target pair $(a,y)$ and parameters $\theta$.
Write $D_a(u)=D_\theta(a,u)$ and
$\|\cdot\|=\|\cdot\|_{\mathcal U}$, where $\mathcal U$ is a real
Banach space. Expectations below are over the training-state draws,
conditional on $(a,y,\theta)$; all sampled quantities are assumed
measurable and the stated risks finite.
For the forward values of the training states, define
\begin{equation}
    u_0=B_\phi(a),\qquad
    \hat u_0=D_a(u_0),\qquad
    u_t=(1-t)u_0+t\hat u_0,\qquad
    \hat u_t=D_a(u_t).
\end{equation}
The stop-gradient operations do not change these forward values.
Let $V=v_0=\operatorname{sg}(\hat u_0)$ when $Z=0$ and
$V=v_t=\operatorname{sg}(\hat u_t)$ when $Z=1$, where
$Z\sim\operatorname{Bernoulli}(1/2)$ independently of $t$.
The expected endpoint and successor losses are
\begin{align}
    \mathcal E_a
    &=\frac12\|\hat u_0-y\|^2
      +\frac12\mathbb E_t\|\hat u_t-y\|^2,
    \label{eq:app_foco_endpoint_risk}\\
    \mathcal S_a
    &=\mathbb E_{t,Z}\|D_a(V)-y\|^2,\qquad
    \mathcal R_a=\mathcal E_a+\mathcal S_a.
    \label{eq:app_foco_successor_risk}
\end{align}
In particular, the successor distribution satisfies
\begin{equation}
    \mathbb E\|V-y\|^2=\mathcal E_a.
    \label{eq:app_foco_successor_identity}
\end{equation}

\begin{proof}[Proof of Proposition~\ref{prop:foco_consistency}]
For every sampled successor $v$, the assumed Lipschitz condition gives
\begin{align}
    \delta_a
    &=\|D_a(y)-y\|\\
    &\le\|D_a(y)-D_a(v)\|+\|D_a(v)-y\|\\
    &\le L\|y-v\|+\|D_a(v)-y\|.
\end{align}
Taking expectations and applying Cauchy--Schwarz yields
\begin{equation}
    \delta_a
    \le L\sqrt{\mathcal E_a}+\sqrt{\mathcal S_a}
    \le\sqrt{(1+L^2)(\mathcal E_a+\mathcal S_a)}
    =\sqrt{(1+L^2)\mathcal R_a}.
\end{equation}
\end{proof}

Endpoint supervision controls the accuracy of the successor inputs,
while successor supervision controls their corrected outputs.
If $\mathcal R_a=0$, then $D_a(u_0)=y$ and
$D_a(D_a(u_0))=y$, so $D_a(y)=y$ even without a Lipschitz assumption.
Neither conclusion alone establishes attraction to the fixed point.

\subsection{Proof of the Finite-Budget Refinement Bound}
\label{app:foco_refinement}

\begin{proof}[Proof of Theorem~\ref{thm:foco_refinement}]
Because $\Omega$ is a nonempty closed subset of a Banach space, it is
complete. The assumed contraction $D_a:\Omega\to\Omega$ therefore
has a unique fixed point $u_a^\star$ by Banach's fixed-point theorem.

With $I$ denoting the identity on $\mathcal U$, define for each step
\begin{equation}
    T_k=(1-\eta_k)I+\eta_kD_a,\qquad
    c_k=1-\eta_k(1-\rho),\qquad
    Q_k=\prod_{j=0}^{k-1}c_j,\quad Q_0=1.
\end{equation}
Convexity of $\Omega$ implies $T_k(\Omega)\subseteq\Omega$, and hence
all iterates remain in $\Omega$. Moreover, for $u,v\in\Omega$,
\begin{equation}
    \|T_k(u)-T_k(v)\|
    \le(1-\eta_k)\|u-v\|+\eta_k\|D_a(u)-D_a(v)\|
    \le c_k\|u-v\|.
    \label{eq:app_foco_relaxed_lipschitz}
\end{equation}
Since $T_k(u_a^\star)=u_a^\star$, iteration gives
\begin{equation}
    \|u_K-u_a^\star\|\le Q_K\|u_0-u_a^\star\|.
    \label{eq:app_foco_fixed_point_distance}
\end{equation}

To bound error relative to the target, let $e_k=\|u_k-y\|$ and
$b_a=\delta_a/(1-\rho)$. The triangle inequality gives
\begin{align}
    e_{k+1}
    &\le(1-\eta_k)e_k+\eta_k\|D_a(u_k)-y\|\\
    &\le(1-\eta_k)e_k+\eta_k(\rho e_k+\delta_a)\\
    &=c_ke_k+(1-c_k)b_a.
\end{align}
Induction therefore yields
\begin{equation}
    \|u_K-y\|
    \le Q_K\|u_0-y\|+(1-Q_K)\frac{\delta_a}{1-\rho}.
    \label{eq:app_foco_target_bound}
\end{equation}
At the fixed point,
\begin{equation}
    \|u_a^\star-y\|
    \le\|D_a(u_a^\star)-D_a(y)\|+\delta_a
    \le\rho\|u_a^\star-y\|+\delta_a,
\end{equation}
so $\|u_a^\star-y\|\le b_a$.

For full-strength refinement, $\eta_k=1$ and $Q_K=\rho^K$.
For the uncapped budget-aware schedule $\eta_k=1/(K-k)$,
reindexing with $j=K-k$ gives
\begin{equation}
    Q_K
    =\prod_{j=1}^{K}\left(1-\frac{1-\rho}{j}\right)
    =\frac{\Gamma(K+\rho)}{\Gamma(\rho)\Gamma(K+1)}.
    \label{eq:app_foco_harmonic_product}
\end{equation}
Using $1-z\le e^{-z}$ and
$\sum_{j=1}^{K}j^{-1}\ge\log(K+1)$,
\begin{equation}
    Q_K
    \le\exp\!\left(-(1-\rho)\sum_{j=1}^{K}\frac1j\right)
    \le(K+1)^{-(1-\rho)}.
    \label{eq:app_foco_harmonic_rate}
\end{equation}
Thus $Q_K=\mathcal O(K^{-(1-\rho)})$ and $Q_K\to0$ under either
schedule. Equation~\eqref{eq:app_foco_fixed_point_distance} proves
convergence to $u_a^\star$.
For the budget-aware schedule, this statement concerns the terminal
prediction of each run initialized at the same $u_0$; different budgets
need not share their intermediate iterates.
\end{proof}

\paragraph{Connection to the training objective.}
Under these assumptions, $u_t$ and both successors lie in $\Omega$.
Proposition~\ref{prop:foco_consistency} therefore applies with $L=\rho$,
and gives the combined bound
\begin{equation}
    \|u_K-y\|
    \le Q_K\|u_0-y\|
    +\frac{1-Q_K}{1-\rho}\sqrt{(1+\rho^2)\mathcal R_a}.
    \label{eq:app_foco_loss_refinement}
\end{equation}
This separates initialization error from a loss-controlled bias bound.
It remains conditional on contraction and does not imply monotonic
improvement in every physical evaluation metric.

\subsection{Proof of Cross-Surrogate Stability}
\label{app:foco_transfer}

\begin{proof}[Proof of the transfer bound in Theorem~\ref{thm:foco_refinement}]
Let $u_0=B_\phi(a)$ and
$\tilde u_0=\widetilde B_{\tilde\phi}(a)$ belong to the same invariant
set $\Omega$. Using the same corrector and schedule,
Equation~\eqref{eq:app_foco_relaxed_lipschitz} gives
\begin{equation}
    \|u_{k+1}-\tilde u_{k+1}\|
    \le c_k\|u_k-\tilde u_k\|.
\end{equation}
Multiplying the factors yields
\begin{equation}
    \|u_K-\tilde u_K\|
    \le Q_K\|B_\phi(a)-\widetilde B_{\tilde\phi}(a)\|.
\end{equation}
\end{proof}

The result concerns two initializations for the same conditioning and
learned corrector. It does not guarantee that arbitrary new surrogate
outputs lie in $\Omega$, or establish transfer across physical tasks.

\subsection{Connection to Relaxed Picard Iteration and Euler Sampling}
\label{app:foco_inference}

The update $u_{k+1}=(1-\eta_k)u_k+\eta_kD_a(u_k)$ is a relaxed
Picard iteration for the fixed-point equation $u=D_a(u)$.
For the continuous-time interpretation, assume $D_a$ is locally
Lipschitz on a neighborhood of the refinement states and consider
\begin{equation}
    \frac{dv}{d\tau}=D_a(v)-v,\qquad v(0)=u_0.
    \label{eq:app_foco_relaxation_ode}
\end{equation}
Explicit Euler with step size $\eta_k$ recovers the FOCO update.
Here $\tau$ is auxiliary refinement time, not physical PDE time.

To obtain the budget-aware schedule, set
$\tau=-\log(1-s)$ and $w(s)=v(-\log(1-s))$. Then
\begin{equation}
    \frac{dw}{ds}
    =\frac{D_a(w)-w}{1-s},\qquad 0\le s<1.
    \label{eq:app_foco_rescaled_ode}
\end{equation}
Euler discretization at $s_k=k/K$, with step $1/K$, gives
\begin{equation}
    u_{k+1}
    =u_k+\frac{1/K}{1-k/K}\bigl(D_a(u_k)-u_k\bigr)
    =u_k+\frac{1}{K-k}G_\theta(a,u_k).
\end{equation}
This derives the schedule $\eta_k=1/(K-k)$ from the endpoint map.
The vector field is singular at $s=1$, the final relaxation step is
always one, and $\sum_k\eta_k=\sum_{j=1}^{K}j^{-1}$ grows with $K$.
Accordingly, convergence is justified by the discrete contraction bound
above, not by a standard nonsingular, fixed-horizon Euler error estimate.

\paragraph{Capping the final updates.}
For $K\ge2$, replacing the final two step sizes by a fixed
$c\in(0,1/2]$ changes the product to
\begin{equation}
    Q_K^{\mathrm{cap}}
    =\frac{2[1-c(1-\rho)]^2}{\rho(1+\rho)}Q_K.
\end{equation}
Thus the capped schedule retains the same polynomial convergence order
under the contraction assumptions. This does not establish that capping
improves finite-budget prediction accuracy.

\subsection{Unbiased Stochastic Successor Supervision}
\label{app:foco_stochastic}

Fix reference parameters $\bar\theta$ and the detached states
$v_0,v_t$ generated at those parameters. Define
\begin{equation}
    f_0(\theta)=\ell(D_\theta(a,v_0),y),\qquad
    f_t(\theta)=\ell(D_\theta(a,v_t),y),
\end{equation}
where the state arguments are held fixed during differentiation.
Write $f_{\mathrm{s}}(\theta)=\ell(D_\theta(a,V),y)$ for the sampled
successor loss, with $V=(1-Z)v_0+Zv_t$.
Conditional on these states, $Z$ chooses each branch with probability
$1/2$, and hence
\begin{equation}
    \mathbb E_Z f_{\mathrm{s}}(\theta)
    =\frac12f_0(\theta)+\frac12f_t(\theta).
\end{equation}
Where the losses are differentiable in $\theta$, differentiating this
finite sum gives
\begin{equation}
    \mathbb E_Z\nabla_\theta f_{\mathrm{s}}(\theta)
    =\frac12\nabla_\theta f_0(\theta)
     +\frac12\nabla_\theta f_t(\theta).
\end{equation}
Thus successor sampling is unbiased for the detached objective and its
semi-gradient, not for the full gradient through state generation.
Writing the expected detached-state objective as
$J(\theta;\bar\theta)$, FOCO evaluates
$\partial_\theta J(\theta;\bar\theta)|_{\theta=\bar\theta}$
rather than $dJ(\theta;\theta)/d\theta$.

For $g_0=\nabla_\theta f_0$ and $g_t=\nabla_\theta f_t$,
the conditional sampling variance is
\begin{equation}
    \mathbb E_Z\left\|\nabla_\theta f_{\mathrm{s}}-\frac{g_0+g_t}{2}\right\|_2^2
    =\frac14\|g_0-g_t\|_2^2.
\end{equation}
The argument extends to minibatch averages with independent per-example
selectors and samplewise corrector evaluations. Batch-coupled operations
require separate analysis. Unbiasedness preserves the expected loss
weighting; it does not by itself imply better optimization or accuracy.

\subsection{Staged Optimization and Training-Memory Complexity}
\label{app:foco_memory}

For fixed minibatch size and resolution, let $A$ denote the live
activation storage of one corrector evaluation and backward pass,
including its saved inputs and outputs. Let $P$ denote resident model,
parameter-gradient, and optimizer storage, and let $S$ denote storage
for a constant number of additional field tensors. Let $C$ denote the
work of one corrector forward/backward evaluation.

FOCO first computes $\hat u_0$, retains its detached successor and correction,
and differentiates $\frac12\ell(\hat u_0,y)$. It releases that graph before
computing and differentiating $\frac12\ell(\hat u_t,y)$, retaining only the
required detached states. The third evaluation differentiates
$\ell(D_\theta(a,V),y)$. Parameters remain unchanged throughout these
passes, and one optimizer update follows gradient accumulation.
For the same random draws, the accumulated gradient therefore equals
the gradient of the sum of the three detached losses.

At most one corrector activation graph is live at a time, giving
\begin{equation}
    M_{\mathrm{FOCO}}=\mathcal O(A+P+S),\qquad
    N_{\mathrm{FOCO}}=3,
    \label{eq:app_foco_resources}
\end{equation}
with corrector work proportional to $3C$.
An ordinary stored-graph unroll of $K_{\mathrm{tr}}$ corrections,
together with one fixed-point evaluation, instead uses
\begin{equation}
    M_{\mathrm{unroll}}
    =\mathcal O(K_{\mathrm{tr}}A+P+S),\qquad
    N_{\mathrm{unroll}}=K_{\mathrm{tr}}+1.
\end{equation}
For $K_{\mathrm{tr}}=6$, FOCO reduces logical corrector evaluations
from seven to three, or $57.1\%$.

These estimates count logical corrector evaluations and exclude the frozen
surrogate as well as any recomputation introduced by activation checkpointing.
They therefore characterize algorithmic workload and live activation storage,
rather than exact wall-clock time or total GPU memory. In our matched IRNO
setting with $K_{\mathrm{tr}}=6$, IRNO recurrently unrolls and supervises the
six-step refinement trajectory and performs an additional fixed-point
evaluation, resulting in seven logical corrector evaluations, compared with
three for FOCO. IRNO further applies progressive spectral losses along the
trajectory, introducing additional loss computation beyond the recurrent
unroll. Checkpointing can reduce the activation-memory cost of such recurrent
training at the expense of recomputation, so our comparison is with standard
stored-graph unrolling rather than a lower bound for all recurrent
implementations. FOCO instead uses detached self-generated states and staged
backpropagation: each branch is differentiated and released before the next
corrector evaluation, while gradients are accumulated and the parameters are
updated only once.

\subsection{Additional State-Coverage Bound}
\label{app:foco_state_coverage}

For this distributional statement, assume $\mathcal U$ is separable.
Let $\lambda$ be the law of $u_t$ and $(D_a)_{\#}\lambda$ the law of
$D_a(u_t)$. The supervised-state distribution is
\begin{equation}
    \mu_a
    =\frac14\operatorname{Dirac}_{u_0}+\frac14\lambda
     +\frac14\operatorname{Dirac}_{\hat u_0}+\frac14(D_a)_{\#}\lambda,
\end{equation}
where $\operatorname{Dirac}_v$ denotes the point mass at $v$. By construction,
\begin{equation}
    \mathcal R_a
    =2\mathbb E_{U'\sim\mu_a}\|D_a(U')-y\|^2.
\end{equation}
Let $\nu_a$ be a deployment-state distribution for the same $(a,y)$.
Assume both laws have finite second moments and $D_a$ is $L$-Lipschitz
on a set containing their supports. Define
\begin{equation}
    W_2(\mu_a,\nu_a)
    =\inf_{\pi\in\Pi(\mu_a,\nu_a)}
      \left(\int\|v-u\|^2\,d\pi(v,u)\right)^{1/2},
\end{equation}
where $\Pi(\mu_a,\nu_a)$ is the set of couplings.
Then
\begin{equation}
    \left(\mathbb E_{U\sim\nu_a}\|D_a(U)-y\|^2\right)^{1/2}
    \le\sqrt{\mathcal R_a/2}+L W_2(\mu_a,\nu_a).
    \label{eq:app_foco_state_risk}
\end{equation}
Indeed, for any coupling $(U',U)$,
$\|D_a(U)-y\|\le\|D_a(U')-y\|+L\|U-U'\|$.
Taking scalar $L^2$ norms and the infimum over couplings proves the bound.
It separates supervised endpoint error from state-distribution mismatch,
without requiring $L<1$. It does not establish that on-policy sampling
always has smaller mismatch than oracle interpolation, or turn empirical
training loss into a population generalization guarantee.

\subsection{Scope of the Guarantees and Interpretation of Refinement}
\label{app:foco_theory_scope}

Our analysis distinguishes target consistency, convergence of the learned
iteration, and prediction accuracy. Proposition~\ref{prop:foco_consistency}
controls the target fixed-point defect through the training losses, whereas
Theorem~\ref{thm:foco_refinement} additionally assumes contractivity on an
invariant region. The former does not imply the latter: endpoint supervision
constrains predictions on sampled states, not the uniform Lipschitz constant
of the learned map. The convergence theorem therefore provides a conditional
characterization rather than a certificate that training produces contractive
dynamics. The stochastic-supervision and training-complexity results do not
require this assumption.

\paragraph{Successor supervision and average error reduction.}
Fix $(a,y,\theta)$ and let $V$ be the sampled successor, equal to $\hat u_0$
or $\hat u_t$ with probability $1/2$. By construction,
$\mathbb E\ell(V,y)=\mathcal E_a$ and
$\mathbb E\ell(D_a(V),y)=\mathcal S_a$. Hence,
\begin{equation}
    \mathbb E\!\left[\ell(D_a(V),y)-\ell(V,y)\right]
    =\mathcal S_a-\mathcal E_a.
    \label{eq:foco_successor_decrease}
\end{equation}
For the relaxed map $\mathcal T_\eta=(1-\eta)I+\eta D_a$, with $T_k=\mathcal T_{\eta_k}$ and $0<\eta\le1$,
convexity of the squared norm also gives
\begin{equation}
    \mathbb E\ell(\mathcal T_\eta(V),y)
    \le (1-\eta)\mathcal E_a+\eta\mathcal S_a.
    \label{eq:foco_relaxed_successor_risk}
\end{equation}
Thus, whenever $\mathcal S_a<\mathcal E_a$, another correction reduces
expected error on the supervised successor distribution without requiring
pairwise contractivity. This identifies the role of successor supervision:
it minimizes the error remaining after correcting the model's own outputs.
However, minimizing $\mathcal E_a+\mathcal S_a$ does not enforce this
inequality or guarantee improvement on every sample. Its relevance to later
deployment states depends on state coverage, whose effect is quantified in
Appendix~\ref{app:foco_state_coverage}.

\paragraph{Fixed-point convergence versus prediction accuracy.}
Even a contractive map can produce nonmonotone target error when its fixed
point differs from $y$. For example, consider
$D(u)=u/2+1$, $y=0$, and $u_0=-4$. Two full updates followed by a
half-strength update give
\[
    (u_1,u_2,u_3)=(-1,1/2,7/8).
\]
Although $D$ is globally $1/2$-contractive with fixed point $u^\star=2$,
the third update increases target error while moving closer to $u^\star$.
Consequently, late-stage accuracy degradation alone does not establish
expansivity or divergence. Our target-defect term accounts for the
possibility that convergence of the learned iteration and optimal
finite-budget prediction occur at different stages.

\paragraph{Relaxation and over-correction.}
For the grid-based MSE implementation, let $\langle\cdot,\cdot\rangle$
and $\|\cdot\|$ denote the corresponding normalized Euclidean inner product
and norm. Writing $r=y-u$ and $g=G_\theta(a,u)$ gives the exact identity
\begin{equation}
    \|u+\eta g-y\|^2-\|u-y\|^2
    =-2\eta\langle r,g\rangle+\eta^2\|g\|^2.
    \label{eq:foco_directional_error_change}
\end{equation}
For $g\ne0$ with $\langle r,g\rangle>0$, squared error decreases whenever
$0<\eta<2\langle r,g\rangle/\|g\|^2$, subject to $\eta\le1$.
A useful correction direction can therefore worsen accuracy if its magnitude
is excessive. Damping can mitigate this overshoot, but it cannot guarantee
descent for an arbitrary correction direction or enforce contractivity.
The target is used only in this analysis, not during inference.

These observations motivate finite-budget refinement with task-dependent
relaxation and stopping, rather than a claim of unlimited accuracy
improvement. Establishing conditions under which the training objective
itself produces attractive refinement dynamics remains a limitation of
the present analysis.


\section{Dataset and Base-Operator Specifications}
\label{app:dataset_base_operator}

This appendix provides detailed descriptions of the physical systems,
data splits, preprocessing procedures, prediction tasks, and pretrained
base operators used in our experiments. We consider five benchmarks:
Turbulent Radiative Layer-2D (TR-2D), Active Matter, ERA5 weather
super-resolution, Wave-Layer, and three-dimensional magnetohydrodynamic
turbulence (MHD-64). TR-2D, Active Matter, and MHD-64 are obtained from
The Well collection~\citep{ohana_well_2025}; ERA5 follows the
SuperBench scientific super-resolution protocol
\citep{ren_superbench_2023, hassan_bubbleml_2023}; and Wave-Layer follows the
dataset introduced by~\citet{herde_poseidon_2024,mousavi_rigno_2025}.

Table~\ref{tab:dataset_summary} summarizes the effective data used in
our experiments. For temporal benchmarks, every admissible sliding
window is used: four input states and one target state for TR-2D,
Active Matter, and MHD-64, and one input state and one target state for
Wave-Layer.

\begin{table*}[t]
    \centering
    \caption{
        Summary of the datasets used in our experiments.
        ``Fields'' denotes the number of scalar channels after vector
        and tensor fields are flattened. The split column reports
        train/validation/test trajectories, except for ERA5, where it
        reports individual daily fields.
    }
    \label{tab:dataset_summary}
    \resizebox{\textwidth}{!}{
    \begin{tabular}{lccccc}
        \toprule
        Dataset
        & Task
        & Spatial resolution
        & Fields
        & Train/validation/test
        & Train/validation/test windows \\
        \midrule
        ERA5
        & $16\times$ spatial super-resolution
        & $45{\times}90 \rightarrow 720{\times}1440$
        & 3
        & $1460/730/1095$
        & $1460/730/1095$ \\

        Wave-Layer
        & One-step temporal prediction
        & $128{\times}128$
        & $1+1$ coefficient
        & $9000/1000/512$
        & $180000/20000/10240$ \\

        TR-2D
        & Four-to-one temporal prediction
        & $128{\times}384$
        & 4
        & $72/9/9$
        & $6984/873/873$ \\

        Active Matter
        & Four-to-one temporal prediction
        & $256{\times}256$
        & 11
        & $175/24/26$
        & $13475/1848/2002$ \\

        MHD-64
        & Four-to-one temporal prediction
        & $64{\times}64{\times}64$
        & 7
        & $77/10/10$
        & $7392/960/960$ \\
        \bottomrule
    \end{tabular}
    }
\end{table*}

\subsection{Dataset Specifications}
\label{app:dataset_details}

In the physical descriptions below, $t$ denotes simulation time and
$x,y,z$ label spatial axes. We use $n$ to index saved snapshots $s_n$.
For each prediction task, $a$ denotes the conditioning field and $y$
the reference solution. The refinement index $k$ counts corrections
within that prediction.

\subsubsection{Turbulent Radiative Layer-2D}
\label{app:dataset_tr2d}

\paragraph{Physical system.}
The Turbulent Radiative Layer-2D dataset models the nonlinear mixing of
hot, dilute gas and cold, dense gas moving at different velocities.
The velocity discontinuity generates Kelvin--Helmholtz instability and
subsequent turbulent mixing, while radiative cooling removes energy
from the intermediate-temperature gas. A simplified representation
of the governing equations is
\begin{align}
    \frac{\partial \rho}{\partial t}
    + \nabla\cdot(\rho\mathbf{v}) &= 0, \\
    \frac{\partial(\rho\mathbf{v})}{\partial t}
    + \nabla\cdot(\rho\mathbf{v}\mathbf{v})
    &= -\nabla P, \\
    \frac{\partial E}{\partial t}
    + \nabla\cdot\big((E+P)\mathbf{v}\big)
    &= -\frac{E}{t_{\mathrm{cool}}},
\end{align}
where $\rho$, $\mathbf{v}$, $P$, and $E$ denote density, velocity,
pressure, and total energy, respectively.

\paragraph{Dataset details.}
The dataset contains 90 trajectories spanning nine cooling times,
\begin{equation}
    t_{\mathrm{cool}}
    \in
    \{0.03,0.06,0.10,0.18,0.32,0.56,1.00,1.78,3.16\},
\end{equation}
with ten random initializations per cooling time. Each trajectory
contains 101 snapshots on a $128\times384$ Cartesian grid. The domain
is $x\in[-0.5,0.5]$ and $y\in[-1,2]$, and consecutive saved states are
separated by approximately $\Delta t=1.597$ simulation units. The
$x$ direction is periodic, whereas the $y$ direction uses open
boundaries.

We use the official release split of 72 training, 9 validation, and
9 test trajectories. Each state is represented by four scalar
channels: density, pressure, and the two Cartesian velocity
components. All fields are standardized using the per-field
training-set statistics supplied by The Well.

\paragraph{Task.}
Given four consecutive normalized states,
\begin{equation}
    a =
    \left(s_{n-3},s_{n-2},s_{n-1},s_n\right),
    \qquad
    s_n=(\rho_n,P_n,v_{x,n},v_{y,n}),
\end{equation}
the base operator predicts $y=s_{n+1}$. Concatenating time and field
dimensions produces a 16-channel input and a 4-channel output. All
valid temporal windows are used, giving 6,984/873/873
training/validation/test pairs.

\subsubsection{Active Matter}
\label{app:dataset_active_matter}

\paragraph{Physical system.}
The Active Matter benchmark describes the continuum dynamics of
self-driven rod-like particles immersed in a Stokes fluid
\citep{ohana_well_2025}. The system exhibits nonlinear coupling between
particle concentration, fluid velocity, orientational order, and
strain rate, producing multiscale collective dynamics and transitions
between isotropic and nematic regimes.

\paragraph{Dataset details.}
The dataset varies the dipole strength
$\alpha\in\{-1,-2,-3,-4,-5\}$ and alignment strength
$\zeta\in\{1,3,5,7,9,11,13,15,17\}$, while fixing $\beta=0.8$.
Five random trajectories are generated for every parameter
combination, resulting in 225 trajectories. We use 175 trajectories
for training, 24 for validation, and 26 for testing.

Each trajectory contains 81 snapshots on a periodic
$256\times256$ grid over a square domain with
$L_x=L_y=10$. Snapshots cover $t\in[0,20]$ with spacing
$\Delta t=0.25$. Each state contains concentration, a two-component
velocity field, a $2\times2$ orientation tensor $\mathbf{D}$, and a
$2\times2$ strain-rate tensor $\mathbf{E}$. Flattening these quantities
produces 11 scalar channels:
\begin{equation}
    s_n =
    \left(
        \rho,
        v_x,v_y,
        D_{xx},D_{xy},D_{yx},D_{yy},
        E_{xx},E_{xy},E_{yx},E_{yy}
    \right)_n.
\end{equation}
Fields are standardized using training-set statistics through The
Well's Z-score normalization.

\paragraph{Task.}
The operator receives four consecutive states $a=(s_{n-3},s_{n-2},s_{n-1},s_n)$, concatenated into
44 input channels, and predicts the next 11-channel state $y=s_{n+1}$. Using all
admissible temporal windows gives 13,475 training, 1,848 validation,
and 2,002 test pairs.

\subsubsection{ERA5 Weather Super-Resolution}
\label{app:dataset_era5}

\paragraph{Data source and variables.}
We use the global ERA5 reanalysis benchmark distributed through the
SuperBench scientific super-resolution suite
\citep{ren_superbench_2023}. Each sample contains three
surface or vertically integrated atmospheric variables:
10-meter kinetic energy, 2-meter temperature, and total column water
vapor.

\paragraph{Dataset construction.}
The high-resolution fields are represented on a regular
$720\times1440$ latitude--longitude grid. Following the general
computer-vision setting of SuperBench, low-resolution inputs are
generated by bicubic downsampling without added noise. Downsampling by
a factor of 16 along each spatial dimension produces
$45\times90$ inputs. Thus, the prediction problem is
\begin{equation}
    \mathbb{R}^{3\times45\times90}
    \longrightarrow
    \mathbb{R}^{3\times720\times1440}.
\end{equation}

Training uses the years 2008, 2010, 2011, and 2013, giving 1,460 daily
samples. Validation consists of 2012 for temporal interpolation and
2007 for look-back extrapolation, giving 730 samples. Testing uses
2009 for interpolation and 2014--2015 for forward extrapolation,
giving 1,095 samples.

\paragraph{Preprocessing and task.}
Each atmospheric variable is standardized independently using the
mean and population standard deviation computed from the training
split:
\begin{equation}
    z_c = \frac{f_c-\mu_c}{\sigma_c}.
\end{equation}
Here $f_c$ and $z_c$ denote the raw and standardized fields in channel $c$.
The same statistics are applied to validation and test data.

During training, we sample eight aligned patches from every daily
field per epoch. Each low-resolution crop has size $8\times8$ and is
paired with the corresponding $128\times128$ high-resolution target (follow the setting of SuperBench~\citep{ren_superbench_2023}).
At evaluation time, the model processes complete
$45\times90$ inputs and produces complete $720\times1440$ predictions
without spatial tiling.

\subsubsection{Wave-Layer}
\label{app:dataset_wave_layer}

\paragraph{Physical system.}
Wave-Layer models acoustic-wave propagation through a spatially
heterogeneous layered medium~\citep{herde_poseidon_2024}. The scalar
wave field satisfies
\begin{equation}
    \frac{\partial^2 u}{\partial t^2}
    - c(x,y)^2\Delta u = 0,
    \qquad (x,y)\in(0,1)^2,
\end{equation}
with absorbing boundary conditions. Initial conditions are random
superpositions of Gaussian pulses. The propagation-speed field
$c(x,y)$ consists of three to six vertically arranged layers with
nonintersecting, spatially varying interfaces. The speed within each
layer is constant and sampled from
$\operatorname{Unif}[2000,5000]$.

\paragraph{Dataset details.}
The dataset contains 10,512 trajectories generated with a
finite-difference solver on a $128\times128$ grid. Each trajectory
contains 21 uniformly spaced states over $t\in[0,1]$, corresponding to
$\Delta t=0.05$. We reserve the first 10,000 trajectories as the
development set and the final 512 as the held-out test set. Within the
development set, the first 9,000 trajectories are used for training
and the final 1,000 for validation.

\paragraph{Normalization.}
The wave solution and wave-speed coefficient are scaled using scalar
population standard deviations estimated from the first $1{,}000$
training trajectories:
\begin{equation}
    \sigma_u = 0.1050187,
    \qquad
    \sigma_c = 649.2779.
\end{equation}
Here, $\sigma_u$ is computed jointly over the selected trajectories,
time frames, and spatial locations, whereas $\sigma_c$ is computed over
the selected trajectories and spatial locations. The model receives
$u/\sigma_u$ and $c/\sigma_c$; no mean subtraction is applied.

\paragraph{Task.}
Let $s_n$ be the wave field at snapshot $n$ and $\boldsymbol{x}$ a spatial point.
For each pair of adjacent snapshots, the model receives the two-channel
input
\begin{equation}
    a(\boldsymbol{x}) =
    \left[
        \frac{c(\boldsymbol{x})}{\sigma_c},
        \frac{s_n(\boldsymbol{x})}{\sigma_u}
    \right]
\end{equation}
and predicts $y(\boldsymbol{x})=s_{n+1}(\boldsymbol{x})/\sigma_u$. Each trajectory contains $21$
snapshots and therefore provides $20$ adjacent-frame prediction windows.
The dataset contains $180{,}000$ training, $20{,}000$ validation, and
$10{,}240$ test windows, corresponding to $9{,}000$, $1{,}000$, and
$512$ trajectories, respectively. For autoregressive evaluation, the
model begins from the single observed initial state and recursively
predicts all $20$ future states while retaining the time-independent
coefficient $c(\boldsymbol{x})$ at every transition.

\subsubsection{MHD-64}
\label{app:dataset_mhd64}

\paragraph{Physical system.}
MHD-64 contains simulations of isothermal, compressible
magnetohydrodynamic turbulence relevant to the interstellar medium,
galaxy formation, and solar-wind dynamics
\citep{burkhart_catalogue_2020, ohana_well_2025}. In idealized form, the dynamics
satisfy
\begin{align}
    \frac{\partial\rho}{\partial t}
    + \nabla\cdot(\rho\mathbf{v}) &= 0,\\
    \frac{\partial(\rho\mathbf{v})}{\partial t}
    + \nabla\cdot\left[
        \rho\mathbf{v}\mathbf{v}
        - \mathbf{B}\mathbf{B}
    \right] + \nabla p &= 0,\\
    \frac{\partial\mathbf{B}}{\partial t}
    - \nabla\times(\mathbf{v}\times\mathbf{B}) &= 0,
\end{align}
where $\rho$, $\mathbf{v}$, $\mathbf{B}$, and $p$ denote density,
velocity, magnetic field, and isothermal pressure.

\paragraph{Dataset details.}
The simulations vary the sonic Mach number
\begin{equation}
    \mathcal{M}_s\in\{0.5,0.7,1.5,2.0,7.0\}
\end{equation}
and the Alfv\'enic Mach number
$\mathcal{M}_A\in\{0.7,2.0\}$, giving ten physical regimes. The data
were originally generated at $256^3$ resolution and downsampled to
$64^3$ after ideal low-pass filtering. All three spatial directions
are periodic.

Each trajectory contains 100 snapshots from $t=0$ to $t=0.99$ with
$\Delta t=0.01$. The downloaded release used in our experiments
contains 77 training, 10 validation, and 10 test trajectories.
\footnote{
The public dataset description specifies 100 nominal trajectories.
The local release used for the reported experiments contains 97
materialized trajectories across the three splits.
}
Each state contains density, three magnetic-field components, and
three velocity components:
\begin{equation}
    s_n =
    \left(
        \rho,
        B_x,B_y,B_z,
        v_x,v_y,v_z
    \right)_n.
\end{equation}
All seven channels are standardized using training-set statistics
provided by The Well.

\paragraph{Task.}
Four consecutive states $a=(s_{n-3},s_{n-2},s_{n-1},s_n)$ are concatenated into 28 input channels and
the model predicts the next seven-channel state $y=s_{n+1}$. This construction
gives 7,392 training windows and 960 windows in each of the validation
and test splits. At rollout time, the first four ground-truth states
initialize the prediction and subsequent states are generated
autoregressively.

\subsection{Base Neural Operators}
\label{app:base_operators}

Neural operators learn maps between function spaces, enabling fast
prediction of PDE solutions as initial conditions or coefficients
vary~\citep{kovachki_neural_2023}. Their applications now extend to
generative modeling of random fields~\citep{shi_mesh-informed_2025,shi_stochastic_2025}
and posterior sampling for PDE inverse problems with sparse, noisy
observations~\citep{shi_flow_2026}.

We consider three pretrained surrogate families: Fourier Neural Operator
(FNO)~\citep{li_fourier_2021}, Tensorized Fourier Neural Operator
(TFNO)~\citep{kossaifi_multi-grid_2023}, and
Transolver~\citep{wu_transolver_2024}. Each surrogate is trained
independently and frozen during corrector training and evaluation. FNO
is the primary base surrogate on all five benchmarks. TFNO and
Transolver are additionally trained on ERA5, TR-2D, Active Matter, and
MHD for the cross-operator transfer experiments. Wave-Layer uses only
the regular-grid FNO.

All base surrogates expose the same solution-space interface within a
given benchmark. For TR-2D, Active Matter, and MHD, four consecutive
states are concatenated along the channel dimension:
\begin{equation}
    a=(s_{n-3},s_{n-2},s_{n-1},s_n),\qquad
    u_0=B_\phi(a),\qquad y=s_{n+1}.
    \label{eq:base_autoregressive}
\end{equation}
Physical time is implicit in the fixed temporal sampling interval and
is not supplied as an additional input. Wave-Layer uses the static
wave-speed field and current wave field to predict the next state.
For ERA5, all three architectures first bicubically upsample the
low-resolution input by \(16\times\) before predicting the
high-resolution target.

\subsubsection{Fourier Neural Operator}
\label{app:fno_architecture}

For a hidden field \(v_\ell\), one FNO block combines a pointwise linear
transformation with a truncated spectral convolution:
\begin{equation}
    v_{\ell+1}
    =
    \sigma\left[
        W_\ell v_\ell
        +
        \mathcal{F}^{-1}
        \left(
            R_\ell\,
            \mathcal{P}_{\mathcal K}
            \mathcal{F}(v_\ell)
        \right)
    \right],
    \label{eq:fno_block}
\end{equation}
where \(\mathcal F\) denotes the Fourier transform,
\(\mathcal P_{\mathcal K}\) retains the prescribed low-frequency modes,
\(W_\ell\) is a pointwise linear transformation, and
\begin{equation}
    R_\ell
    \in
    \mathbb C^{
        C_{\mathrm{out}}
        \times C_{\mathrm{in}}
        \times K_1\times\cdots\times K_d}
\end{equation}
contains the learned dense spectral weights. A lifting layer maps the
physical inputs to the hidden width, four spectral blocks process the
hidden field, and a projection head maps it to the target variables.

We instantiate the models using \texttt{neuralop.models.FNO}. The
spectral tensors are directly optimized without tensor factorization.
For ERA5, $a_{\mathrm{LR}}$ denotes the low-resolution input and
$a$ the conditioning field on the high-resolution grid. The mapping is
\begin{equation}
    a
    =
    \mathcal I_{\mathrm{bicubic}}(a_{\mathrm{LR}}),
    \qquad
    u_0
    =
    B_\phi^{\mathrm{FNO}}(a).
    \label{eq:weather_fno}
\end{equation}
The high-resolution field is predicted directly; no explicit residual
skip from \(a\) to the output is imposed.

\subsubsection{Tensorized Fourier Neural Operator}
\label{app:tfno_architecture}

TFNO retains the lifting, Fourier-block, and projection structure of
FNO but replaces each dense spectral tensor with a Tucker
parameterization. For a \(d\)-dimensional spectral kernel,
\begin{align}
    (R_\ell)_{o,i,k_1,\ldots,k_d}
    =
    \sum_{r_o,r_i,r_1,\ldots,r_d}
    &(\mathcal G_\ell)_{r_o,r_i,r_1,\ldots,r_d}
    (U^{\mathrm{out}}_\ell)_{o,r_o}
    (U^{\mathrm{in}}_\ell)_{i,r_i}
    \nonumber\\[-1mm]
    &\times
    \prod_{j=1}^{d}
    (U^{(j)}_\ell)_{k_j,r_j},
    \label{eq:tfno_tucker}
\end{align}
where \(\mathcal G_\ell\) is the Tucker core and the \(U_\ell\)'s are
factor matrices. The Fourier contraction is performed directly with
these factors without explicitly reconstructing the dense tensor.

We use \texttt{neuralop.models.TFNO} with Tucker factorization,
\texttt{rank=1.0}, \texttt{fixed\_rank\_modes=False}, and
\texttt{implementation=factorized}. Importantly,
\texttt{rank=1.0} denotes full multilinear rank in this interface; it
does not denote a rank-one tensor. Our TFNO models therefore provide
essentially no parameter compression. Their parameter counts are
slightly larger than the corresponding dense FNOs because the
full-rank Tucker core and factor matrices introduce additional
parameters. What's more, \texttt{rank=1.0} is also used in IRNO work~\citep{liu_iterative_2026}, and we follow the design.

Thus, FNO and TFNO share the same operator-level architecture, retained
Fourier modes, depth, and hidden width, but they are not identical
optimization parameterizations. FNO directly optimizes \(R_\ell\),
whereas TFNO optimizes the Tucker core and factor matrices in
Equation~\eqref{eq:tfno_tucker}. The Active Matter TFNO has an
effective projection width of \(192\), since its checkpoint uses
\texttt{projection\_channel\_ratio=2} with hidden width \(96\).

\begin{table*}[t]
    \centering
    \caption{
        Epoch-100 FNO and TFNO base-surrogate architectures.
        \(N_{\mathrm{elem}}\) follows PyTorch's \texttt{numel()}
        convention, under which one complex coefficient counts as one
        tensor element. \(N_{\mathbb R}\) counts real scalar degrees of
        freedom and therefore counts the real and imaginary parts
        separately. ``State'' is the raw tensor storage of the model
        state, excluding optimizer statistics and serialization
        overhead. TFNO uses full-rank Tucker factorization
        (\texttt{rank=1.0}).
    }
    \label{tab:base_operator_architecture}

    \scriptsize
    \setlength{\tabcolsep}{3.5pt}
    \renewcommand{\arraystretch}{1.08}

    \resizebox{\textwidth}{!}{%
    \begin{tabular}{@{}llcccccccc@{}}
        \toprule
        Dataset
        & Operator
        & Dimension
        & Input/output
        & Modes
        & Blocks
        & Hidden/projection
        & \(N_{\mathrm{elem}}\)
        & \(N_{\mathbb R}\)
        & State \\
        \midrule

        \multirow{2}{*}{ERA5}
        & FNO
        & 2D & \(3/3\) & \(12^2\) & 4 & \(64/128\)
        & 1.428M & 2.804M & 10.70 MiB \\
        & TFNO
        & 2D & \(3/3\) & \(12^2\) & 4 & \(64/128\)
        & 1.461M & 2.871M & 10.95 MiB \\
        \midrule

        Wave-Layer
        & FNO
        & 2D & \(2/1\) & \(12^2\) & 4 & \(64/128\)
        & 1.427M & 2.804M & 10.69 MiB \\
        \midrule

        \multirow{2}{*}{TR-2D}
        & FNO
        & 2D & \(16/4\) & \(16^2\) & 4 & \(128/128\)
        & 9.642M & 19.079M & 72.78 MiB \\
        & TFNO
        & 2D & \(16/4\) & \(16^2\) & 4 & \(128/128\)
        & 9.757M & 19.327M & 73.73 MiB \\
        \midrule

        \multirow{2}{*}{Active Matter}
        & FNO
        & 2D & \(44/11\) & \(16^2\) & 4 & \(96/128\)
        & 5.432M & 10.740M & 40.97 MiB \\
        & TFNO
        & 2D & \(44/11\) & \(16^2\) & 4 & \(96/192\)
        & 5.507M & 10.890M & 41.54 MiB \\
        \midrule

        \multirow{2}{*}{MHD}
        & FNO
        & 3D & \(28/7\) & \(12^3\) & 4 & \(64/128\)
        & 16.570M & 33.085M & 126.21 MiB \\
        & TFNO
        & 3D & \(28/7\) & \(12^3\) & 4 & \(64/128\)
        & 16.604M & 33.154M & 126.47 MiB \\
        \bottomrule
    \end{tabular}%
    }
\end{table*}

\subsubsection{Structured-Mesh Transolver}
\label{app:transolver_architecture}

Transolver replaces spectral convolution with physics-attention over
learned slice tokens. Let \(p_i\in[0,1]^d\) denote the normalized
coordinate of grid point \(i\), and let \(f_i\) contain its physical
input features. The initial representation is
\begin{equation}
    h_i^{(0)}
    =
    P_{\mathrm{in}}\!\left([p_i,f_i]\right).
    \label{eq:transolver_input}
\end{equation}
We set \texttt{unified\_pos=False}, so normalized Cartesian coordinates
are supplied explicitly instead of using distances to an internal
reference grid.

For each attention head \(r\), a Transolver block computes a soft
assignment from \(N\) grid points to \(G\) learned physics slices:
\begin{equation}
    S_{r,i,g}
    =
    \operatorname{softmax}_{g}
    \left(
        \frac{A_r q_{r,i}}{\tau_r}
    \right),
    \qquad
    z_{r,g}
    =
    \frac{
        \sum_{i=1}^{N}S_{r,i,g}v_{r,i}
    }{
        \sum_{i=1}^{N}S_{r,i,g}+\epsilon
    },
    \label{eq:transolver_slicing}
\end{equation}
where \(z_{r,g}\) is a physics-aware slice token. On structured meshes,
\(q_{r,i}\) and \(v_{r,i}\) are obtained using \(3\times3\)
convolutions in 2D and \(3\times3\times3\) convolutions in 3D.

Self-attention is then applied among the \(G\) slice tokens:
\begin{equation}
    \overline{Z}_r
    =
    \operatorname{softmax}
    \left(
        \frac{
            Q_r(Z_r)K_r(Z_r)^\top
        }{
            \sqrt{d_h}
        }
    \right)
    V_r(Z_r),
    \label{eq:transolver_attention}
\end{equation}
and the processed tokens are mapped back to the original grid:
\begin{equation}
    \overline h_{r,i}
    =
    \sum_{g=1}^{G}
    S_{r,i,g}\overline z_{r,g}.
    \label{eq:transolver_deslicing}
\end{equation}
Each block uses pre-layer normalization, residual physics-attention, and
a residual GELU MLP. Attention is performed over \(G\ll N\) tokens
rather than directly over all grid points, giving slice-attention cost
\(\mathcal O(NG+G^2)\) per head. These slices are learned soft
aggregates and should not be confused with spatial training patches.

We use the structured 2D architecture for ERA5, TR-2D, and Active
Matter, and the structured 3D architecture for MHD. For the dynamical
benchmarks, Transolver learns the same fixed-step autoregressive map as
Equation~\eqref{eq:base_autoregressive}; no explicit physical-time
embedding is used. During rollout, each predicted state is inserted
into the input history for the following transition.

For ERA5, the low-resolution input is first bicubically lifted by
\(16\times\). Training uses random \(128\times128\) high-resolution
patches with their corresponding \(8\times8\) low-resolution inputs,
whereas evaluation processes the complete \(720\times1440\) field using
the same learned parameters. All structured Transolvers use four
blocks, four heads, MLP ratio one, GELU activations, and zero dropout.
ERA5 and MHD additionally use block-level activation checkpointing
during training; this changes training memory and computation but not
the learned model or inference procedure.

\begin{table*}[t]
    \centering
    \caption{
        Epoch-100 structured-mesh Transolver base surrogates.
        ``Slices'' denotes learned physics slices per attention head,
        and ``checkpoint'' indicates training-time activation
        checkpointing. All parameters are real-valued. ERA5 is trained
        on \(128^2\) target-space patches and evaluated on complete
        \(720\times1440\) fields.
    }
    \label{tab:transolver_base_architecture}

    \scriptsize
    \setlength{\tabcolsep}{4pt}
    \renewcommand{\arraystretch}{1.08}

    \resizebox{\textwidth}{!}{%
    \begin{tabular}{@{}lcccccccccc@{}}
        \toprule
        Dataset
        & Dimension
        & Grid
        & Input/output
        & Width
        & Blocks
        & Heads
        & Slices
        & Checkpoint
        & Parameters
        & State \\
        \midrule

        ERA5
        & 2D
        & \(128^2\) train; \(720\times1440\) test
        & \(3/3\)
        & 64 & 4 & 4 & 8 & Yes
        & 0.359M & 1.37 MiB \\

        TR-2D
        & 2D
        & \(128\times384\)
        & \(16/4\)
        & 128 & 4 & 4 & 16 & No
        & 1.434M & 5.47 MiB \\

        Active Matter
        & 2D
        & \(256^2\)
        & \(44/11\)
        & 96 & 4 & 4 & 16 & No
        & 0.815M & 3.11 MiB \\

        MHD
        & 3D
        & \(64^3\)
        & \(28/7\)
        & 64 & 4 & 4 & 8 & Yes
        & 0.953M & 3.63 MiB \\
        \bottomrule
    \end{tabular}%
    }
\end{table*}

\paragraph{Training.}
All base surrogates are trained for \(100\) epochs with AdamW, initial
learning rate \(5\times10^{-4}\), minimum learning rate
\(5\times10^{-6}\), cosine decay, and weight decay \(10^{-6}\). The
epoch-100 checkpoint is retained and subsequently frozen. Differences
in batch size reflect the memory requirements of the individual
architectures and spatial resolutions.

\subsection{Evaluation Protocol}
\label{app:evaluation}

\paragraph{Normalization and evaluation units.}
We write $y$ for the reference field and $u^{(k)}$ for the estimate
$u_k$, placing $k$ in a superscript to leave the subscripts for sample,
channel and grid indices. A superscript $\mathrm{phys}$ denotes values
in physical units.
For each physical variable, we use statistics computed exclusively from
the training split:
\begin{equation}
    y_{b,c,p}
    =
    \frac{y^{\mathrm{phys}}_{b,c,p}-\mu^{\mathrm{train}}_c}
         {\sigma^{\mathrm{train}}_c},
    \qquad
    u^{(k)}_{b,c,p}
    =
    \frac{u^{(k),\mathrm{phys}}_{b,c,p}-\mu^{\mathrm{train}}_c}
         {\sigma^{\mathrm{train}}_c},
    \label{eq:evaluation_standardization}
\end{equation}
where \(b=1,\ldots,N\), \(c=1,\ldots,C\), and \(p\in\mathcal P\) index
the sample, physical variable, and spatial location on the grid $\mathcal P$,
respectively. For datasets using
scale-only normalization, the offset is set to zero. The same
statistics are applied to validation and test data.

For TR-2D, Active Matter, and MHD, each one-step test window contains
four input frames and the immediately following target. Wave-Layer uses
the current wave field and static wave-speed field to predict the next
frame. We evaluate all complete test windows: \(873\) for TR-2D,
\(2002\) for Active Matter, \(960\) for MHD, and \(10{,}240\) for
Wave-Layer. ERA5 evaluation uses all full-resolution test
fields. Refinement step \(k=0\) denotes the frozen surrogate prediction,
whereas \(k\geq1\) denotes \(k\) applications of the shared corrector.
Refinement steps are distinct from physical-time rollout steps.

\paragraph{Normalized-state MSE.}
For the dynamical benchmarks, we report the mean squared error in the
training-normalized state space:
\begin{equation}
    \operatorname{NMSE}^{(k)}
    =
    \frac{1}{NC|\mathcal P|}
    \sum_{b=1}^{N}
    \sum_{c=1}^{C}
    \sum_{p\in\mathcal P}
    \left(
        u^{(k)}_{b,c,p}
        -
        y_{b,c,p}
    \right)^2.
    \label{eq:normalized_state_mse}
\end{equation}
Here, ``normalized'' refers to the channel-wise normalization in
Equation~\eqref{eq:evaluation_standardization}; the error is not
additionally divided by the target energy.

\paragraph{The Well field-wise VRMSE.}
Our primary VRMSE follows the public implementation of The
Well~\citep{ohana_well_2025}. For each sample and physical variable, let
\begin{equation}
    \overline{y}_{b,c}
    =
    \frac{1}{|\mathcal P|}
    \sum_{p\in\mathcal P}y_{b,c,p},
    \qquad
    s_{b,c}^{2}
    =
    \frac{1}{|\mathcal P|-1}
    \sum_{p\in\mathcal P}
    \left(
        y_{b,c,p}
        -
        \overline{y}_{b,c}
    \right)^2 .
\end{equation}
The field-wise variance-scaled root mean squared error is
\begin{equation}
    \operatorname{VRMSE}^{(k)}_{b,c}
    =
    \left[
    \frac{
        |\mathcal P|^{-1}
        \sum_{p\in\mathcal P}
        \left(
            u^{(k)}_{b,c,p}
            -
            y_{b,c,p}
        \right)^2
    }{
        s_{b,c}^{2}+\epsilon
    }
    \right]^{1/2},
    \qquad
    \epsilon=10^{-7}.
    \label{eq:fieldwise_vrmse}
\end{equation}
We then average all finite sample--field values:
\begin{equation}
    \operatorname{VRMSE}^{(k)}_{\mathrm{field}}
    =
    \frac{1}{|\mathcal I_k|}
    \sum_{(b,c)\in\mathcal I_k}
    \operatorname{VRMSE}^{(k)}_{b,c},
    \label{eq:fieldwise_vrmse_aggregate}
\end{equation}
where
\(
\mathcal I_k
=
\{(b,c):\operatorname{VRMSE}^{(k)}_{b,c}
\text{ is finite}\}
\).
This aggregation assigns equal weight to every physical variable. Unless
otherwise stated, \(\operatorname{VRMSE}\) in the main text refers to
Equation~\eqref{eq:fieldwise_vrmse_aggregate}.

\paragraph{Joint-channel VRMSE.}
The equation displayed in the IRNO appendix instead pools all output
channels and spatial locations inside a single ratio
\citep{liu_iterative_2026}. We additionally evaluate this interpretation:
\begin{equation}
    \operatorname{VRMSE}^{(k)}_{\mathrm{joint},b}
    =
    \left[
    \frac{
        (C|\mathcal P|)^{-1}
        \sum_{c=1}^{C}\sum_{p\in\mathcal P}
        \left(
            u^{(k)}_{b,c,p}
            -
            y_{b,c,p}
        \right)^2
    }{
        (C|\mathcal P|)^{-1}
        \sum_{c=1}^{C}\sum_{p\in\mathcal P}
        \left(
            y_{b,c,p}
            -
            \overline{y}_{b,c}
        \right)^2
        +\epsilon
    }
    \right]^{1/2},
    \label{eq:joint_vrmse}
\end{equation}
followed by
\begin{equation}
    \operatorname{VRMSE}^{(k)}_{\mathrm{joint}}
    =
    \frac{1}{N}
    \sum_{b=1}^{N}
    \operatorname{VRMSE}^{(k)}_{\mathrm{joint},b}.
\end{equation}
Unlike the field-wise score, this metric pools field errors and target
variances before forming the ratio. It therefore does not weight all
physical variables equally and is reported only as a protocol
diagnostic.

\paragraph{ERA5 RFNE.}
For ERA5 \(16\times\) super-resolution, we follow the public SuperBench
aggregation~\citep{ren_superbench_2023}. The relative Frobenius norm error
is computed for every sample and channel:
\begin{equation}
    \operatorname{RFNE}^{(k)}_{b,c}
    =
    \frac{
        \left\|
        u^{(k)}_{b,c}
        -
        y_{b,c}
        \right\|_{F}
    }{
        \max\!\left(
            \left\|y_{b,c}\right\|_{F},
            \epsilon_{\mathrm r}
        \right)
    },
    \qquad
    \operatorname{RFNE}^{(k)}
    =
    \frac{1}{NC}
    \sum_{b=1}^{N}\sum_{c=1}^{C}
    \operatorname{RFNE}^{(k)}_{b,c},
    \label{eq:superbench_rfne}
\end{equation}
where \(\epsilon_{\mathrm r}=10^{-12}\). Thus, the three standardized
ERA5 variables contribute equally. We separately retain the
joint-channel RFNE displayed in the IRNO appendix as a diagnostic.

\paragraph{ERA5 ACC.}
Following SuperBench, ACC is reported for the $10$-m kinetic-energy channel.
Using the first $N_{\mathrm A}$ selected test fields, we estimate the target
and prediction mean fields:
\begin{equation}
    m_c^y(p)
    =
    \frac{1}{N_{\mathrm A}}
    \sum_{b=1}^{N_{\mathrm A}}
    y_{b,c,p},
    \qquad
    m_c^{(k)}(p)
    =
    \frac{1}{N_{\mathrm A}}
    \sum_{b=1}^{N_{\mathrm A}}
    u^{(k)}_{b,c,p}.
\end{equation}
The corresponding anomalies are
\begin{equation}
    y'_{b,c}
    =
    y_{b,c}-m_c^y,
    \qquad
    u^{(k)\prime}_{b,c}
    =
    u^{(k)}_{b,c}
    -
    m_c^{(k)} .
\end{equation}
Their anomaly correlation is
\begin{equation}
    \operatorname{ACC}^{(k)}_{b,c}
    =
    \frac{
        \left\langle
            u^{(k)\prime}_{b,c},
            y'_{b,c}
        \right\rangle
    }{
        \max\!\left(
        \left\|u^{(k)\prime}_{b,c}\right\|_F
        \left\|y'_{b,c}\right\|_F,
        \epsilon_{\mathrm r}
        \right)
    }.
    \label{eq:superbench_acc}
\end{equation}
The reported ACC is the average of
Equation~\eqref{eq:superbench_acc} over the selected kinetic-energy fields.
For auditing, we additionally evaluate the convention written in the IRNO
appendix, which removes each sample's spatial mean and pools all channels
within a single correlation coefficient. This differs from the SuperBench ACC
that IRNO states it follows; we therefore use the SuperBench definition for
our primary evaluation and retain the appendix convention only as a protocol
diagnostic.

\paragraph{Relative improvement.}
For a lower-is-better metric \(M\), we report
\begin{equation}
    \operatorname{Gain}^{(k)}_{\downarrow}
    =
    100
    \frac{M^{(0)}-M^{(k)}}{M^{(0)}}.
    \label{eq:lower_metric_gain}
\end{equation}
For ACC, which is higher-is-better, we report the relative increase
\begin{equation}
    \operatorname{Gain}^{(k)}_{\uparrow}
    =
    100
    \frac{
        \operatorname{ACC}^{(k)}
        -
        \operatorname{ACC}^{(0)}
    }{
        \operatorname{ACC}^{(0)}
    }.
    \label{eq:acc_relative_gain}
\end{equation}
This is a relative percentage improvement, not an absolute
percentage-point difference.

\begin{table*}[t]
\centering
\caption{
VRMSE protocol audit for FNO-based IRNO on Active Matter.
Published IRNO values are quoted from \citet{liu_iterative_2026}; our
GroupNorm width-32 reproduction is evaluated at \(K=6\) using both
field-wise and joint-channel aggregation. The published and reproduced
rows use different trained checkpoints and are therefore not direct
checkpoint-level comparisons.
}
\label{tab:vrmse_protocol_comparison}

\scriptsize

\setlength{\tabcolsep}{7pt}
\renewcommand{\arraystretch}{1.08}

\begin{tabular}{@{}lllccc@{}}
\toprule
Dataset
& Source
& VRMSE protocol
& Base (\(K=0\))
& Refined (\(K=6\))
& Reduction (\%) \\
\midrule

\multirow{3}{*}{Active Matter}
& IRNO paper
& Reported
& 0.1017
& 0.0501
& 50.73 \\
& Our reproduction
& The Well field-wise
& 0.1990
& 0.1508
& 24.20 \\
& Our reproduction
& Joint-channel diagnostic
& 0.07526
& 0.03422
& 54.53 \\
\bottomrule
\end{tabular}
\end{table*}

Table~\ref{tab:vrmse_protocol_comparison} demonstrates that VRMSE
aggregation materially affects both its scale and measured reduction.
For Active Matter, equal field-wise averaging gives a \(24.20\%\)
reduction, whereas joint aggregation gives \(54.53\%\). This difference
arises because the joint score pools field errors and variances before
forming the ratio, while the public-code score weights every field
equally.

\subsection{FOCO Corrector Architecture and Training Details}
\label{app:foco_implementation}

\paragraph{Corrector architecture.}
FOCO parameterizes the shared residual correction using a compact
dimension-matched U-Net:
\begin{equation}
    G_\theta(a,u)
    =
    \mathrm{UNet}_\theta([a,u];0),
    \qquad
    D_\theta(a,u)
    =
    u+G_\theta(a,u),
    \label{eq:foco_unet}
\end{equation}
where $[\cdot,\cdot]$ denotes channel-wise concatenation. The second
argument of $\mathrm{UNet}_\theta$ is the timestep input retained from the
diffusion-style U-Net implementation~\citep{ho_denoising_2020, lipman_flow_2022}; it is fixed to zero in every call.
Therefore, the interpolation fraction $t$, refinement index $k$, and
test-time step size $\eta_k$ are not provided to the network. The same
iteration-invariant corrector is reused at every refinement step. The choice of a lightweight U-Net follows IRNO~\citep{liu_iterative_2026},
which also adopts a U-Net corrector and motivates this design by its
(i) smoothness for stable iterative refinement, (ii) multi-scale expressiveness
for capturing spectral corrections, and (iii) computational efficiency when
the same weights are shared across refinement steps.

All correctors use base width $32$, SiLU activations, scale--shift residual
blocks, zero dropout, convolutional downsampling, nearest-neighbor upsampling
followed by convolution, and skip connections between matching resolutions.
The encoder configuration uses one residual block per resolution. The
bottleneck consists of two residual blocks separated by a single-head
self-attention block; no attention is used at the remaining resolutions.
Two-dimensional convolutions are used for ERA5, TR-2D, Active Matter, and
Wave-Layer, while MHD uses their three-dimensional counterparts.

The final correction convolution is initialized to zero, without the Xavier
initialization used in separate ablations. Consequently,
$G_\theta(a,u)=0$ at initialization and the composite endpoint map initially
reduces to the identity, $D_\theta(a,u)=u$.

ERA5 uses affine channel-wise RMS normalization,
\begin{equation}
    \operatorname{RMSNorm}(h)_{b,c,\mathbf{s}}
    =
    \gamma_c
    \frac{h_{b,c,\mathbf{s}}}
    {
        \sqrt{
            C^{-1}\sum_{j=1}^{C}h_{b,j,\mathbf{s}}^2+\epsilon
        }
    },
    \qquad
    \epsilon=10^{-5},
    \label{eq:foco_channel_rms}
\end{equation}
where normalization is applied across channels independently at every spatial
location $\mathbf{s}$. The remaining benchmarks use affine GroupNorm with
$32$ groups. These feature-normalization layers are distinct from the
per-variable normalization applied to the physical data.

\begin{table*}[t]
    \centering
    \caption{
        FOCO corrector and training configurations used for the main
        FNO-based experiments. Condition/state denotes the numbers of
        conditioning and current-solution channels. Training units are
        patches for ERA5 and complete one-step windows otherwise.
    }
    \label{tab:foco_corrector_configuration}
    \resizebox{\textwidth}{!}{%
    \begin{tabular}{lccccccccc}
        \toprule
        Dataset
        & Dim.
        & Condition/state
        & Training domain
        & Channel multipliers
        & Norm.
        & Parameters
        & Units/epoch
        & Epochs
        & Batch \\
        \midrule
        ERA5
        & 2D
        & $3/3$
        & $128^2$ patches
        & $(1,1,2,2,2)$
        & Channel RMS
        & $1.699$M
        & $23{,}360$
        & $100$
        & $64$\\

        TR-2D
        & 2D
        & $16/4$
        & $128\times384$
        & $(1,1,2,2,2)$
        & GroupNorm
        & $1.705$M
        & $6{,}984$
        & $100$
        & $32$\\

        Active Matter
        & 2D
        & $44/11$
        & $256^2$
        & $(1,1,2,2,2)$
        & GroupNorm
        & $1.717$M
        & $13{,}475$
        & $100$
        & $32$\\

        MHD
        & 3D
        & $28/7$
        & $64^3$
        & $(1,1,1,2)$
        & GroupNorm
        & $2.422$M
        & $7{,}392$
        & $20$
        & $1$\\

        Wave-Layer
        & 2D
        & $2/1$
        & $128^2$
        & $(1,1,2,2,2)$
        & GroupNorm
        & $1.700$M
        & $180{,}000$
        & $20$
        & $64$\\
        \bottomrule
    \end{tabular}%
    }
\end{table*}

For TR-2D, Active Matter, and MHD, the conditioning input concatenates four
preceding solution frames. Wave-Layer uses the static wave-speed field and the
current solution, while ERA5 uses the bicubically lifted low-resolution field.
The two-dimensional models have feature widths
$(32,32,64,64,64)$, whereas the MHD model uses
$(32,32,32,64)$. ERA5 is trained on aligned $128^2$ patches but evaluated
convolutionally on complete $720\times1440$ fields. Its frozen base prediction
is computed on the complete field before the conditioning, prediction, and
target are cropped together. The remaining correctors are trained on complete
spatial fields without patching.

\paragraph{Optimization details.}
We train the corrector from scratch in FP32 using AdamW with initial learning
rate $5\times10^{-4}$, minimum learning rate $5\times10^{-6}$, weight decay
$10^{-5}$, and global gradient-norm clipping at $1$. The learning rate follows
a cosine schedule. Activation checkpointing is enabled for all correctors. The reported results use the final checkpoint rather
than validation-based checkpoint selection.

The architecture and objective are unchanged in the cross-operator
experiments; only the frozen FNO, TFNO, or Transolver used to generate
$u_0$ is changed. The original FNO-based TR-2D checkpoint is the only main
model whose cosine scheduler is advanced once per epoch. Its later TFNO- and
Transolver-based counterparts, as well as the other benchmarks, advance the
scheduler after every optimizer update.

\subsection{IRNO Training Details}
\label{app:irno_training}

For the capacity-matched IRNO baseline, we closely follow the configuration of
the released IRNO code. We use the same frozen surrogate, width-32 U-Net
corrector, data normalization, and core optimizer settings as \alg{}.
Benchmark-specific training domains and refinement budgets follow the
corresponding IRNO configurations. We denote IRNO's residual network by
$G_\theta^{\mathrm{IRNO}}$. Starting from $u_0=B_\phi(a)$, IRNO differentiates through a six-step
recurrent trajectory,
\begin{equation}
    u_{k+1}
    =
    u_k+\alpha G_\theta^{\mathrm{IRNO}}(a,u_k),
    \qquad k=0,\ldots,K_{\mathrm{tr}}-1,
    \qquad K_{\mathrm{tr}}=6,
\end{equation}
and minimizes
\begin{equation}
    \mathcal L_{\mathrm{IRNO}}
    =
    \frac{1}{K_{\mathrm{tr}}}
    \sum_{k=1}^{K_{\mathrm{tr}}}
    \left[
        \operatorname{MSE}(u_k,y)
        +
        \beta_{\mathrm{spec}}
        \mathcal L_{\mathrm{spec}}^{(k)}(u_k,y)
    \right]
    +
    \beta_{\mathrm{fp}}
    \operatorname{MSE}\!\left(G_\theta^{\mathrm{IRNO}}(a,y),0\right).
    \label{eq:irno_training_objective}
\end{equation}
Here $\mathcal L_{\mathrm{spec}}^{(k)}$ is a progressively weighted MSE
between the Fourier magnitudes of $u_k$ and $y$, with the frequency exponent
increasing from $1$ to $2$ across the unroll. We use
$\beta_{\mathrm{spec}}=1$ and ramp $\beta_{\mathrm{fp}}$ to $0.01$ over the
first five epochs. The fixed-point term encourages the target to remain
unchanged under correction. Following our IRNO reproduction, both training and inference use the constant
step size $\alpha=0.25$:
\begin{equation}
    u_{k+1}
    =
    u_k+0.25\,G_\theta^{\mathrm{IRNO}}(a,u_k).
\end{equation}
We report prefixes up to $K=6$; spectral and fixed-point losses are used only
during training. 

\section{Training-Efficiency Profiling}
\label{app:training_efficiency}

\paragraph{Controlled setup.}
We compare \alg{} with a capacity- and batch-matched IRNO reproduction on
TR-2D, Active Matter, and MHD.  Within each benchmark, both methods use the
same frozen FNO, complete training split, batch size, data pipeline, and
width-32 GroupNorm U-Net.  Both correctors use activation checkpointing and
are optimized with FP32 tensors, AdamW, an initial learning rate of
$5\times10^{-4}$, a minimum learning rate of $5\times10^{-6}$, weight decay
$10^{-5}$, and gradient-norm clipping at $1$.  Table~
\ref{tab:efficiency_configuration} summarizes the matched configurations.  The
parameter counts refer to the trainable corrector; the frozen FNO is common to
each pair, and its forward pass is included in all measurements.

\begin{table*}[t]
    \centering
    \caption{
        Capacity- and batch-matched profiling configurations.  Both methods
        process the same complete training split using an identical frozen FNO
        and corrector architecture within each benchmark.  ``Condition/state''
        gives the input channels supplied to the corrector and the channels in
        the solution estimate, respectively.
    }
    \label{tab:efficiency_configuration}
    \small
    \setlength{\tabcolsep}{7pt}
    \renewcommand{\arraystretch}{1.08}
    \begin{tabular}{@{}lccrrrr@{}}
        \toprule
        Dataset & Spatial grid & Condition/state & Windows
        & Batch & Batches/epoch & Corrector params. \\
        \midrule
        TR-2D
        & $128\times384$ & $16/4$ & 6,984 & 32 & 219 & 1.705M \\
        Active Matter
        & $256\times256$ & $44/11$ & 13,475 & 32 & 422 & 1.717M \\
        MHD
        & $64^3$ & $28/7$ & 7,392 & 1 & 7,392 & 2.422M \\
        \bottomrule
    \end{tabular}
\end{table*}

MHD uses batch size one because each sample is a complete $64^3$
three-dimensional field.  TR-2D and Active Matter use batch size 32, matching
their corresponding FOCO and IRNO training configurations.

\paragraph{Computational workload.}
FOCO evaluates the corrector at the base prediction, at a detached
self-generated intermediate state, and at one stochastically selected detached
successor.  The three losses are backpropagated sequentially; each computation
graph is released after its backward pass, and the accumulated gradients are
used for one optimizer update.  Every differentiable path therefore contains
only one corrector application.

The matched IRNO objective unrolls six recurrent refinement steps and evaluates
one additional target fixed-point branch.  Its longest differentiable path
contains six corrector applications, and each recurrent step contributes a
spatial loss and a progressive spectral loss.  Table~
\ref{tab:efficiency_workload} summarizes the resulting workloads.  The counts
exclude the frozen FNO forward, which is common to both methods.

\begin{table*}[t]
    \centering
    \caption{
        Algorithmic workload per training epoch.  ``Grad. depth'' is the
        maximum number of recurrent corrector applications on one
        differentiable path.  FFT calls are batched transforms evaluated by
        the spectral losses at each optimizer step.
    }
    \label{tab:efficiency_workload}
    \small
    \setlength{\tabcolsep}{6pt}
    \renewcommand{\arraystretch}{1.08}
    \begin{tabular}{@{}llrrrrr@{}}
        \toprule
        Dataset & Method & Calls/sample & Calls/epoch
        & Grad. depth & Spectral terms & FFTs/step \\
        \midrule
        TR-2D
        & IRNO   & 7 & 48,888 & 6 & 6 & 12 \\
        & \alg{} & 3 & 20,952 & 1 & 0 & 0 \\
        \midrule
        Active Matter
        & IRNO   & 7 & 94,325 & 6 & 6 & 12 \\
        & \alg{} & 3 & 40,425 & 1 & 0 & 0 \\
        \midrule
        MHD
        & IRNO   & 7 & 51,744 & 6 & 6 & 12 \\
        & \alg{} & 3 & 22,176 & 1 & 0 & 0 \\
        \bottomrule
    \end{tabular}
\end{table*}

These are logical workload counts rather than exact FLOPs: activation
checkpointing recomputes some forward operations during backpropagation, and
IRNO additionally evaluates FFT-based spectral losses.  Nevertheless, FOCO
reduces the number of logical corrector evaluations by
\begin{equation}
    100\left(1-\frac{3}{7}\right)=57.14\%.
\end{equation}

\paragraph{Measurement protocol.}
Each method was launched in a fresh process, and each comparison pair was run
on the same NVIDIA RTX 6000 Ada Generation GPU with 47.4 GiB of device memory.
All runs used PyTorch 2.4.0, CUDA 12.4, and cuDNN 9.1.  Matrix-multiplication
TF32 was disabled, whereas cuDNN TF32 was enabled.  TR-2D and Active Matter
were warmed up for one complete epoch, corresponding to 219 and 422 batches,
respectively.  Because one complete MHD epoch contains 7,392 volumetric
batches, MHD was warmed up for 10 batches.

After warm-up, we measured three complete epochs.  CUDA was synchronized around
each timer, and peak-memory statistics were reset before each measured epoch.
Timing includes data loading, frozen-FNO inference, corrector forward and
backward computation, and optimization, but excludes model initialization and
checkpoint serialization.  We report the median epoch time and the sample
standard deviation across the three epochs.

Peak allocated memory is measured with
\texttt{torch.cuda.max\_memory\_allocated}.  It includes tensors managed by
PyTorch, such as parameters, activations, gradients, and optimizer states, but
excludes the CUDA context and allocations outside the PyTorch allocator.  We
also report peak reserved memory, which depends on the PyTorch caching
allocator.

\begin{table*}[t]
    \centering
    \caption{
        Detailed training-efficiency measurements on NVIDIA RTX 6000 Ada
        Generation GPUs.  Epoch time is the median $\pm$ sample standard
        deviation over three complete epochs.  Memory entries are median
        epoch-wise peaks.
    }
    \label{tab:training_efficiency_detailed}
    \small
    \setlength{\tabcolsep}{7pt}
    \renewcommand{\arraystretch}{1.08}
    \begin{tabular}{@{}lclrrrr@{}}
        \toprule
        Dataset & Batch & Method & Time/epoch (s) & Windows/s
        & Allocated (GiB) & Reserved (GiB) \\
        \midrule
        TR-2D
        & 32 & IRNO   & $323.52\pm0.19$ & 21.59 & 20.99 & 23.33 \\
        & 32 & \alg{} & $161.91\pm0.07$ & 43.13 & 6.48  & 10.12 \\
        \midrule
        Active Matter
        & 32 & IRNO   & $868.89\pm1.04$ & 15.51 & 30.93 & 32.96 \\
        & 32 & \alg{} & $412.66\pm0.40$ & 32.65 & 7.31  & 10.38 \\
        \midrule
        MHD
        & 1 & IRNO   & $2024.64\pm7.40$ & 3.65 & 2.98 & 3.13 \\
        & 1 & \alg{} & $943.96\pm21.56$ & 7.83 & 1.01 & 1.15 \\
        \bottomrule
    \end{tabular}
\end{table*}

Let $T_{\mathrm I}$ and $T_{\mathrm F}$ denote the median IRNO and FOCO
epoch times, respectively, and let $M_{\mathrm I}$ and $M_{\mathrm F}$ denote
their peak allocated memories.  We report
\begin{align}
    \operatorname{Speedup}
    &=\frac{T_{\mathrm I}}{T_{\mathrm F}},\\
    \operatorname{TimeReduction}
    &=100\left(1-\frac{T_{\mathrm F}}{T_{\mathrm I}}\right),\\
    \operatorname{MemoryReduction}
    &=100\left(1-\frac{M_{\mathrm F}}{M_{\mathrm I}}\right).
\end{align}
FOCO achieves per-epoch speedups of $2.00\times$, $2.11\times$, and
$2.14\times$ on TR-2D, Active Matter, and MHD, respectively, while reducing
peak allocated memory by $69.15\%$, $76.36\%$, and $66.15\%$.  The consistently
higher throughput follows from both the smaller number of corrector evaluations
and the elimination of recurrent backpropagation through a six-step trajectory.

\paragraph{Scope and limitations.}
This comparison quantifies per-epoch training efficiency rather than total
wall-clock time to reach a prescribed accuracy.  It uses a capacity-matched
IRNO reproduction and should not be interpreted as a hardware profile of the
larger architecture used in the original IRNO paper.  Moreover, reductions
should be compared within each benchmark because spatial resolution and batch
size differ across datasets.

\section{Ablation Study}\label{app:ablation}

We examine how the sampling distribution for $t$, the construction of
intermediate states, residual prediction, and supervision at self-generated
states affect refinement. We also discuss single-shot residual regression
in prior work.
Unless stated otherwise, all comparisons use the same frozen FNO surrogate,
width-32 corrector, data split, and evaluation protocol.
\subsection{Distribution of the refinement fraction.}
The Uniform variant samples
\begin{equation}
    t\sim\operatorname{Unif}[0,1],
\end{equation}
whereas our default Logit-Normal variant uses
\begin{equation}
    t=\operatorname{sigmoid}(z),
    \qquad
    z\sim\mathcal N(0.8,0.8^2).
\end{equation}
The positive location parameter biases training toward more advanced partial
corrections. Table~\ref{tab:time_distribution_ablation} compares the two
distributions while keeping the remaining training and evaluation settings
fixed.

\begin{table*}[t]
    \centering
    \caption{
        Ablation of the partial-refinement distribution.
        Uniform denotes $t\sim\operatorname{Unif}[0,1]$, while Logit-Normal denotes
        $t=\operatorname{sigmoid}(z)$ with
        $z\sim\mathcal N(0.8,0.8^2)$.
        The best result at each refinement budget is shown in bold.
        LN gain measures the relative improvement of Logit-Normal over Uniform
        at $K=2$, with a positive value indicating improvement.
    }
    \label{tab:time_distribution_ablation}
    \small
    \setlength{\tabcolsep}{5pt}
    \renewcommand{\arraystretch}{1.08}
    \resizebox{\textwidth}{!}{%
    \begin{tabular}{@{}llcccccc@{}}
        \toprule
        \multirow{2}{*}{Dataset}
        & \multirow{2}{*}{Metric}
        & \multicolumn{2}{c}{$K=1$}
        & \multicolumn{2}{c}{$K=2$}
        & \multirow{2}{*}{LN gain at $K=2$} \\
        \cmidrule(lr){3-4}
        \cmidrule(lr){5-6}
        & & Uniform & Logit-Normal
        & Uniform & Logit-Normal & \\
        \midrule

        \multirow{2}{*}{ERA5}
        & RFNE $\downarrow$
        & 0.1484 & \textbf{0.1476}
        & 0.1480 & \textbf{0.1470}
        & $+0.65\%$ \\
        & ACC $\uparrow$
        & 0.9277 & \textbf{0.9282}
        & 0.9280 & \textbf{0.9287}
        & $+0.07\%$ \\
        \midrule

        \multirow{2}{*}{TR-2D}
        & NMSE $\downarrow$
        & \textbf{0.06584} & 0.06592
        & 0.06530 & \textbf{0.06524}
        & $+0.09\%$ \\
        & VRMSE $\downarrow$
        & 0.2235 & \textbf{0.2231}
        & 0.2202 & \textbf{0.2191}
        & $+0.51\%$ \\
        \midrule

        \multirow{2}{*}{Active Matter}
        & NMSE $\downarrow$
        & 0.002047 & \textbf{0.002045}
        & 0.001648 & \textbf{0.001643}
        & $+0.28\%$ \\
        & VRMSE $\downarrow$
        & \textbf{0.1514} & 0.1515
        & \textbf{0.1496} & 0.1497
        & $-0.06\%$ \\
        \midrule

        \multirow{2}{*}{MHD}
        & NMSE $\downarrow$
        & \textbf{0.02199} & 0.02256
        & 0.01867 & \textbf{0.01851}
        & $+0.88\%$ \\
        & VRMSE $\downarrow$
        & \textbf{0.1469} & 0.1499
        & 0.1372 & \textbf{0.1363}
        & $+0.65\%$ \\
        \bottomrule
    \end{tabular}%
    }
\end{table*}

At the trained horizon $K=2$, Logit-Normal sampling improves seven of the
eight dataset--metric comparisons. The largest improvements are obtained on
MHD, where NMSE and VRMSE decrease by $0.88\%$ and $0.65\%$, respectively.
The only exception is Active Matter VRMSE, for which Uniform sampling is
better by $0.06\%$. Results at $K=1$ are more mixed, particularly on MHD,
indicating that the preferred state distribution depends partly on the
deployment budget. Since Logit-Normal sampling provides the stronger overall
two-step performance, we use it as the default in the main experiments.

\subsection{Self-generated states versus linear interpolation.}
We next isolate the effect of FOCO's self-generated training states by comparing
them with an oracle linear-interpolation baseline on TR-2D. The baseline uses
the ground-truth target to construct
\begin{equation}
    u_t^{\mathrm{linear}}
    =
    (1-t)u_0+t y,
    \qquad
    t\sim\operatorname{Unif}[0,1],
    \label{eq:linear_interpolation_state}
\end{equation}
whereas FOCO constructs
\begin{equation}
    u_t^{\mathrm{on}}
    = (1-t) u_0 + t \operatorname{sg}(\hat u_0)=
    u_0+t\,\operatorname{sg}
    \left(D_\theta(a,u_0)-u_0\right).
    \label{eq:on_policy_interpolation_state}
\end{equation}
For this ablation, we use $t\sim\operatorname{Unif}[0,1]$ in both cases to remove the
effect of the sampling distribution $p(t)$. The linear baseline follows an
oracle direction from the base prediction toward the ground truth, whereas
FOCO interpolates along the corrector's own predicted direction. Consequently,
the self-generated states retain model-induced errors that are also present
during iterative inference.

\begin{table*}[t]
    \centering
    \caption{
        Self-generated on-policy states versus linear interpolation on TR-2D.
        Gains are relative error reductions from the shared frozen FNO prediction.
        The best result at each refinement budget is shown in bold.
    }
    \label{tab:on_policy_linear_ablation}
    \small
    \setlength{\tabcolsep}{6pt}
    \renewcommand{\arraystretch}{1.08}
    \begin{tabular}{@{}lcccccc@{}}
        \toprule
        Training-state construction
        & $K$
        & NMSE $\downarrow$
        & Gain (\%) $\uparrow$
        & VRMSE $\downarrow$
        & Gain (\%) $\uparrow$\\
        \midrule

        Frozen FNO
        & 0
        & 0.07623 & --
        & 0.2989 & -- \\
        \midrule

        Linear interpolation
        & 2
        & 0.06708 & 12.00
        & 0.2351 & 21.34 \\

        Self-generated on-policy
        & 2
        & \textbf{0.06530} & \textbf{14.34}
        & \textbf{0.2202} & \textbf{26.33} \\

        \bottomrule
    \end{tabular}
\end{table*}

Self-generated states yield lower error at $K=2$, but the difference becomes
more pronounced at larger refinement budgets. Under the budget-aware ODE schedule,
the linear-interpolation model quickly deteriorates as refinement proceeds and
fails to exhibit stable convergence, whereas the self-generated model remains
effective under repeated correction. We attribute this behavior to a
train--inference state-distribution mismatch: linear interpolation exposes the
corrector only to states lying on the linear segment between $u_0$ and $y$,
but such states are generally not encountered during inference. In contrast,
FOCO trains on states generated by its own correction direction, which better
matches the intermediate distributions induced by iterative deployment.
These results support self-generated state construction as an important
component for stable test-time refinement.

\subsection{Residual correction versus direct solution prediction.}
We ask whether \alg's improvement arises from solution-space refinement
or whether the corrector could simply serve as an alternative (more expressive) PDE surrogate.
To isolate the role of residual refinement, we keep the corrector architecture
and inputs unchanged but remove the residual parameterization. Instead of
\begin{equation}
    D_\theta(a,u)
    =
    u+G_\theta(a,u),
\end{equation}
we train the same network to directly predict the clean solution,
\begin{equation}
    D_\theta^{\mathrm{direct}}(a,u)
    =
    G_\theta(a,u),
\end{equation}
using the same endpoint supervision. Thus, the only change is whether the
network predicts a correction to the current solution or reconstructs the
entire solution field itself.

On TR-2D, direct solution prediction performs poorly and can even be slightly worse
than the original frozen PDE surrogate, whereas residual refinement yields
substantial error reduction. This result supports the interpretation that
FOCO is not simply replacing the base surrogate with a second predictor.
Instead, the frozen surrogate provides the dominant solution structure, while
the much smaller corrector learns the remaining solution-space error. For
example, the TR-2D FNO contains approximately $19$M parameters, compared with
only $1.7$M parameters in the corrector.

A plausible explanation is that predicting the full PDE solution requires the
small corrector to reproduce the entire solution distribution, including its
large-scale variability across inputs. Residual learning poses a substantially
more localized problem: conditioned on an already accurate surrogate
prediction, the corrector only needs to model the remaining error structure.
The failure of direct prediction therefore motivates the residual
parameterization used throughout \alg.

\newpage
\subsection{Supervision beyond the initial prediction.}
\label{app:refinement_supervision}

How does supervision at self-generated states affect repeated correction?
For this ablation, we write the three losses in Eq.~(\ref{eq:foco_loss})
as $L_0=\ell(\hat u_0,y)$, $L_t=\ell(\hat u_t,y)$, and
$L_z=\ell(\hat u_{\mathrm{s}},y)=\mathcal L_{\mathrm{roll}}$.
All four variants retain $L_0$, which supervises the first correction of
the frozen FNO prediction. Standard \alg uses $\tfrac12 L_0+\tfrac12 L_t+L_z$.

We remove either partial-state supervision ($L_t$) or successor supervision
($L_z$), keeping the other coefficients fixed. Without $L_t$, we always
use $V=v_0=\operatorname{sg}(\hat u_0)$. Removing $L_z$ eliminates direct
supervision of the second full correction $D_\theta(a,\hat u_0)$.
For the one-step residual baseline, motivated by \citet{liu_iterative_2026},
we train the same corrector on $L_0$ alone. We train all four variants
for 100 epochs with the same seed (5544) and evaluate each at all five
budgets.

\begin{table*}[!htbp]
    \centering
    \caption{Repeated correction from the same frozen FNO prediction.
    We hold $a$ fixed and use full updates ($\eta_k=1$) at every step.
    Bold marks the lowest error among the four methods at each $K$.}
    \label{tab:foco_refinement_supervision}
    \small
    \setlength{\tabcolsep}{4pt}
    \renewcommand{\arraystretch}{1.08}
    \begin{tabular}{@{}llrrrrr@{}}
        \toprule
        Dataset / metric & Training objective & $K=1$ & $K=2$ & $K=4$ & $K=8$ & $K=16$ \\
        \midrule
        ERA5 / RFNE $\downarrow$ & Standard \alg & \textbf{0.1476} & \textbf{0.1469} & \textbf{0.1470} & \textbf{0.1472} & \textbf{0.1475} \\
        & One-step residual & 0.1478 & 0.1523 & 0.1553 & 0.1599 & 0.1661 \\
        & Without $L_t$ & 0.1484 & 0.1479 & 0.1480 & 0.1482 & 0.1486 \\
        & Without $L_z$ & 0.1481 & 0.1483 & 0.1486 & 0.1490 & 0.1498 \\
        \midrule
        TR-2D / VRMSE $\downarrow$ & Standard \alg & 0.2231 & \textbf{0.2191} & \textbf{0.2192} & \textbf{0.2231} & \textbf{0.2343} \\
        & One-step residual & 0.2244 & 0.2362 & 0.2812 & 0.3733 & 0.5368 \\
        & Without $L_t$ & 0.2238 & 0.2209 & 0.2218 & 0.2296 & 0.2501 \\
        & Without $L_z$ & \textbf{0.2229} & 0.2216 & 0.2294 & 0.2517 & 0.2976 \\
        \bottomrule
    \end{tabular}
\end{table*}

At $K=1$, the four methods differ by less than $1\%$ on each task
(Table~\ref{tab:foco_refinement_supervision}). At every tested $K\geq 2$,
standard \alg has the lowest error among these variants on both tasks.
At these budgets, removing $L_z$ increases error more than removing $L_t$,
particularly on TR-2D.
At $K=16$, \alg reduces ERA5 RFNE by $11.22\%$ and TR-2D VRMSE by
$56.35\%$ relative to the one-step residual baseline.

\subsection{Relation to naive single-shot residual regression.}

A natural alternative to iterative refinement is to train a corrector only at
the frozen surrogate prediction,
\begin{equation}
    G_\theta^{\mathrm{single}}(a,u_0)
    \approx y-u_0,
    \qquad
    \hat u_0^{\mathrm{single}}
    =
    u_0+G_\theta^{\mathrm{single}}(a,u_0),
\end{equation}
and apply it once at inference. This reduces correction to standard
single-shot residual regression, without exposing the model to states produced
by its own updates.

This alternative is studied directly by IRNO~\citep{liu_iterative_2026}.
Its cost--performance analysis compares iterative refinement with large
single-pass monolithic residual-correction models based on U-Net, FNO, and
SRCNN architectures. On ERA5, IRNO obtains a consistently stronger
accuracy--compute frontier; for example, at approximately matched inference
cost, five IRNO refinement steps outperform a $15\times$ U-Net residual
corrector in both ACC and RFNE. These results show that the benefit of
iterative refinement cannot be explained simply by allocating more capacity
or computation to a one-shot residual model.

Our experiments address the next question: how should such an iterative
corrector be trained? Under matched frozen surrogates and corrector
architectures, \alg generally outperforms our IRNO reproduction while requiring
substantially less training computation. Together, these results support two
complementary conclusions: iterative correction is more effective than
monolithic single-shot residual regression, while FOCO's self-generated,
detached-state training provides a more efficient way to learn the iterative
correction map.

\clearpage
\newpage
\section{Additional Results}
\label{app:additional_results}
\subsection{Autoregressive results}
\label{app:autoreg}

\begin{table*}[h]
\centering
\caption{
Autoregressive long-rollout performance of FOCO across physical systems
measured using code VRMSE. At every temporal transition, FOCO applies two
correction steps to the prediction of the frozen surrogate. Code VRMSE is
computed independently for each sample and physical field and then averaged.
Here $h$ denotes the physical forecast horizon.
Relative gain is calculated with respect to the corresponding uncorrected
base rollout. Lower VRMSE is better.
}
\label{tab:long_rollout_vrmse}

\scriptsize
\setlength{\tabcolsep}{4.0pt}
\renewcommand{\arraystretch}{1.08}

\resizebox{\textwidth}{!}{%
\begin{tabular}{@{}llcccccccc@{}}
\toprule
\multirow{2}{*}{Dataset}
& \multirow{2}{*}{Method}
& \multicolumn{8}{c}{Rollout horizon} \\
\cmidrule(lr){3-10}
&
& $h=1$
& $h=2$
& $h=3$
& $h=4$
& $h=5$
& $h=6$
& $h=7$
& $h=20$ \\
\midrule

\multirow{3}{*}{TR-2D}
& Base
& 0.2989
& 0.3759
& 0.4420
& 0.5015
& 0.5547
& 0.6035
& 0.6482
& -- \\
& FOCO
& 0.2191
& 0.2910
& 0.3475
& 0.3981
& 0.4435
& 0.4874
& 0.5265
& -- \\
& Gain (\%)
& 26.69\%
& 22.58\%
& 21.37\%
& 20.60\%
& 20.05\%
& 19.25\%
& 18.77\%
& -- \\
\midrule

\multirow{3}{*}{Active Matter}
& Base
& 0.1990
& 0.3551
& 0.4856
& 0.6065
& 0.7298
& 0.8604
& 0.9977
& -- \\
& FOCO
& 0.1497
& 0.2766
& 0.3839
& 0.4791
& 0.5700
& 0.6610
& 0.7555
& -- \\
& Gain (\%)
& 24.76\%
& 22.10\%
& 20.94\%
& 21.01\%
& 21.90\%
& 23.17\%
& 24.28\%
& -- \\
\midrule

\multirow{3}{*}{MHD}
& Base
& 0.2951
& 0.4609
& 0.5852
& 0.7067
& 0.8391
& 0.9851
& 1.144
& -- \\
& FOCO
& 0.1363
& 0.2367
& 0.3439
& 0.4594
& 0.5749
& 0.6851
& 0.7883
& -- \\
& Gain (\%)
& 53.81\%
& 48.65\%
& 41.24\%
& 35.00\%
& 31.49\%
& 30.46\%
& 31.09\%
& -- \\
\midrule

\multirow{3}{*}{Wave Layer}
& Base
& 0.07530
& 0.1110
& 0.1370
& 0.1595
& 0.1801
& 0.1998
& 0.2187
& 0.3855 \\
& FOCO
& 0.01870
& 0.02942
& 0.03787
& 0.04528
& 0.05211
& 0.05862
& 0.06482
& 0.1320 \\
& Gain (\%)
& 75.17\%
& 73.51\%
& 72.36\%
& 71.60\%
& 71.07\%
& 70.66\%
& 70.36\%
& 65.77\% \\

\bottomrule
\end{tabular}%
}
\end{table*}

\paragraph{Comparison with IRNO on TR-2D and MHD.}
We use the checkpoints from Table~\ref{tab:reg_result_nonGP}.
Both methods use epoch~100 on TR-2D. On MHD, we use epoch~50 for IRNO
and epoch~20 for \alg. Both methods start from the same four observed
frames, correct each frozen FNO forecast twice, and feed their own
predictions back into the history. On these two systems, \alg achieves
lower NMSE and VRMSE than IRNO at every horizon in Table~\ref{tab:irno_rollout}.

\begin{table*}[ht]
\centering
\caption{Autoregressive rollouts at $K=2$ corrections per physical step.
We report terminal errors at forecast horizon $h$ and repeat the \alg{}
results from Tables~\ref{tab:long_rollout_nmse} and~\ref{tab:long_rollout_vrmse}
for comparison. Bold indicates the lower error for each metric and horizon.}
\label{tab:irno_rollout}
\small
\setlength{\tabcolsep}{3pt}
\renewcommand{\arraystretch}{1.08}
\resizebox{\textwidth}{!}{%
\begin{tabular}{@{}lllrrrrrrr@{}}
\toprule
Dataset & Metric & Method & $h=1$ & $h=2$ & $h=3$ & $h=4$ & $h=5$ & $h=6$ & $h=7$ \\
\midrule
\multirow{4}{*}{TR-2D}
& \multirow{2}{*}{NMSE} & IRNO & 0.06627 & 0.09932 & 0.1293 & 0.1587 & 0.1883 & 0.2160 & 0.2432 \\
& & FOCO & \textbf{0.06525} & \textbf{0.09769} & \textbf{0.1265} & \textbf{0.1549} & \textbf{0.1827} & \textbf{0.2109} & \textbf{0.2361} \\
\cmidrule(lr){2-10}
& \multirow{2}{*}{VRMSE} & IRNO & 0.2246 & 0.2975 & 0.3558 & 0.4075 & 0.4546 & 0.4977 & 0.5373 \\
& & FOCO & \textbf{0.2191} & \textbf{0.2910} & \textbf{0.3475} & \textbf{0.3981} & \textbf{0.4435} & \textbf{0.4874} & \textbf{0.5265} \\
\midrule
\multirow{4}{*}{MHD}
& \multirow{2}{*}{NMSE} & IRNO & 0.03159 & 0.1209 & 0.2629 & 0.4553 & 0.7155 & 1.089 & 1.637 \\
& & FOCO & \textbf{0.01851} & \textbf{0.05856} & \textbf{0.1252} & \textbf{0.2260} & \textbf{0.3622} & \textbf{0.5323} & \textbf{0.7360} \\
\cmidrule(lr){2-10}
& \multirow{2}{*}{VRMSE} & IRNO & 0.1892 & 0.3632 & 0.5234 & 0.6692 & 0.8006 & 0.9222 & 1.039 \\
& & FOCO & \textbf{0.1363} & \textbf{0.2367} & \textbf{0.3439} & \textbf{0.4594} & \textbf{0.5749} & \textbf{0.6851} & \textbf{0.7883} \\
\bottomrule
\end{tabular}%
}
\end{table*}

\subsection{FNO-Based ERA5 Refinement Trajectories}
\label{app:era5_fno_trajectories}

Table~\ref{tab:era5_fno_sb_trajectory} expands the FNO-based ERA5 comparison in
Table~\ref{tab:ERA5_main} to the complete evaluated refinement trajectories. Therelative changes are measured against the shared
frozen FNO prediction at $K=0$, using the definitions in
Section~\ref{app:evaluation}. Our IRNO reproduction and \alg{} model both use 1.699M-parameter RMS width-32 U-Net correctors trained with the same frozen
FNO.

\begin{table*}[h]
    \centering
    \caption{Complete FNO-based refinement trajectories on ERA5 $16\times$
    super-resolution under the SuperBench protocol. RFNE reduction and ACC
    increase are relative to the shared frozen FNO at $K=0$. Best values are shown in bold.}
    \label{tab:era5_fno_sb_trajectory}
    \small
    \setlength{\tabcolsep}{8pt}
    \renewcommand{\arraystretch}{1.08}
    \begin{tabular}{@{}lccccc@{}}
        \toprule
        Method & $K$ & RFNE $\downarrow$ & RFNE reduction (\%) $\uparrow$
        & ACC $\uparrow$ & ACC increase (\%) $\uparrow$ \\
        \midrule
        Frozen FNO & 0 & 0.2584 & -- & 0.8539 & -- \\
        \midrule
        IRNO & 1 & 0.1850 & 28.38 & 0.9113 & 6.72 \\
        IRNO & 2 & 0.1718 & 33.50 & 0.9171 & 7.39 \\
        IRNO & 3 & 0.1673 & 35.26 & 0.9187 & 7.58 \\
        IRNO & 4 & 0.1650 & 36.14 & 0.9195 & 7.68 \\
        IRNO & 5 & 0.1636 & 36.68 & 0.9201 & 7.74 \\
        IRNO & 6 & 0.1626 & 37.05 & 0.9205 & 7.79 \\
        \midrule
        \alg{} & 1 & 0.1476 & 42.88 & 0.9282 & 8.69 \\
        \alg{} & 2 & \textbf{0.1470} & \textbf{43.10}
        & \textbf{0.9287} & \textbf{8.76} \\
        \bottomrule
    \end{tabular}
\end{table*}

IRNO improves monotonically through six applications, reaching a $37.05\%$
RFNE reduction at $K=6$. A single \alg{} update already yields a larger
$42.88\%$ reduction and a higher ACC ($0.9282$ versus $0.9205$). Relative to
six-step IRNO, one-step \alg{} has $9.26\%$ lower RFNE and $0.77$ percentage
points higher ACC. The smaller change from $K=1$ to $K=2$ further shows that
most of the ERA5 correction is realized in the first \alg{} update.

For completeness, Table~\ref{tab:era5_irno_diagnostic_trajectory} evaluates the
same IRNO and \alg{} predictions using the diagnostic conventions displayed in
the IRNO appendix. Joint-channel RFNE pools all channels and spatial locations
within each sample, while joint spatial-anomaly ACC removes each sample's
spatial mean and pools the channels within one correlation coefficient. These
values differ from the SuperBench metrics by construction and are reported for
protocol auditing rather than cross-table comparison.

Under the appendix conventions, one \alg{} update reduces joint-channel RFNE
by $41.57\%$, compared with $36.75\%$ after six IRNO updates. It also gives a
higher joint spatial-anomaly ACC ($0.9849$ versus $0.9823$); the second \alg{}
update provides only a small additional improvement.

\begin{table*}[t]
    \centering
    \caption{FNO-based refinement trajectories on ERA5 $16\times$ under the
    diagnostic IRNO-appendix conventions. RFNE reduction is relative to the
    shared frozen FNO at $K=0$. Best values are shown in bold.}
    \label{tab:era5_irno_diagnostic_trajectory}
    \scriptsize
    \setlength{\tabcolsep}{12pt}
    \renewcommand{\arraystretch}{1.08}
    \begin{tabular}{@{}lcccc@{}}
        \toprule
        Method & $K$ & Joint-channel RFNE $\downarrow$
        & RFNE reduction (\%) $\uparrow$
        & Joint spatial-anomaly ACC $\uparrow$ \\
        \midrule
        Frozen FNO & 0 & 0.2958 & -- & 0.9553 \\
        \midrule
        IRNO & 1 & 0.2088 & 29.39 & 0.9780 \\
        IRNO & 2 & 0.1955 & 33.90 & 0.9807 \\
        IRNO & 3 & 0.1914 & 35.30 & 0.9815 \\
        IRNO & 4 & 0.1893 & 36.00 & 0.9819 \\
        IRNO & 5 & 0.1880 & 36.44 & 0.9821 \\
        IRNO & 6 & 0.1871 & 36.75 & 0.9823 \\
        \midrule
        \alg{} & 1 & 0.1728 & 41.57 & 0.9849 \\
        \alg{} & 2 & \textbf{0.1722} & \textbf{41.79}
        & \textbf{0.9850} \\
        \bottomrule
    \end{tabular}
\end{table*}

\subsection{FNO-Based TR-2D Refinement Trajectories}
\label{app:tr2d_fno_trajectories}

Tables~\ref{tab:tr2d_fno_trajectory} and
\ref{tab:tr2d_fno_per_field} expand the FNO-based TR-2D comparison in
Table~\ref{tab:reg_result_nonGP}. Both methods use the same frozen epoch-100
FNO and the same 1.705M-parameter GroupNorm width-32 corrector architecture.
We evaluate all 873 one-step windows from the official test split as complete
$128\times384$ fields. NMSE is the mean squared error in the training-normalized
state space, and the primary VRMSE uses the field-wise aggregation implemented
by The Well. Joint-channel VRMSE is included only as a protocol diagnostic.

\begin{table*}[t]

    \centering
    \caption{FNO-based refinement trajectories on TR-2D. Reductions are
    measured relative to the shared frozen FNO at $K=0$. IRNO uses a fixed
    step size of $0.25$. \alg{} uses two full updates, followed by a damped
    update of $0.5$ at $K=3$. ${}^{\dagger}$ denotes a refinement step beyond
    the two-step \alg{} training horizon. Joint VRMSE is a secondary diagnostic;
    the other two metrics are used for primary comparisons. Best values are
    shown in bold.}
    \label{tab:tr2d_fno_trajectory}
    \scriptsize
    \setlength{\tabcolsep}{7pt}
    \renewcommand{\arraystretch}{1.08}
    \begin{tabular}{@{}lcccccc@{}}
        \toprule
        Method & $K$
        & NMSE $\downarrow$
        & NMSE reduction (\%) $\uparrow$
        & VRMSE $\downarrow$
        & VRMSE reduction (\%) $\uparrow$
        & Joint VRMSE $\downarrow$ \\
        \midrule
        Frozen FNO & 0 & 0.07623 & --    & 0.2989 & --    & 0.2034 \\
        \midrule
        IRNO & 1 & 0.06711 & 11.97 & 0.2305 & 22.89 & 0.1614 \\
        IRNO & 2 & 0.06627 & 13.07 & 0.2246 & 24.87 & 0.1580 \\
        IRNO & 3 & 0.06611 & 13.27 & 0.2240 & 25.05 & 0.1577 \\
        IRNO & 4 & 0.06599 & 13.43 & 0.2237 & 25.14 & 0.1575 \\
        IRNO & 5 & 0.06588 & 13.57 & 0.2236 & 25.20 & 0.1573 \\
        IRNO & 6 & 0.06579 & 13.70 & 0.2235 & 25.21 & 0.1572 \\
        \midrule
        \alg{} & 1 & 0.06592 & 13.52 & 0.2231 & 25.36 & 0.1579 \\
        \alg{} & 2 & 0.06524 & 14.41 & 0.2191 & 26.69 & 0.1557 \\
        \alg{} & $3^{\dagger}$
        & \textbf{0.06517}
        & \textbf{14.51}
        & \textbf{0.2189}
        & \textbf{26.77}
        & \textbf{0.1555} \\
        \bottomrule
    \end{tabular}
\end{table*}

At the matched two-step budget, \alg{} achieves larger reductions than IRNO
in both NMSE ($14.41\%$ versus $13.07\%$) and VRMSE ($26.69\%$ versus
$24.87\%$). Two \alg{} updates also outperform six IRNO updates, yielding
$0.82\%$ lower NMSE and $1.97\%$ lower VRMSE with one third as many test-time
corrector applications. The additional damped update gives only a small further
improvement, indicating that performance is already close to saturation at
$K=2$.

\begin{table*}[t]
    \centering
    \caption{Per-field standardized VRMSE values underlying the public-code
    aggregation in Table~\ref{tab:tr2d_fno_trajectory}. The four variables are
    density $\rho$, pressure $p$, and velocity components $v_x$ and $v_y$.
    Lower is better.}
    \label{tab:tr2d_fno_per_field}
    \small
    \setlength{\tabcolsep}{12pt}
    \renewcommand{\arraystretch}{1.08}
    \begin{tabular}{@{}lccccc@{}}
        \toprule
        Method & $K$
        & Density $\rho$
        & Pressure $p$
        & Velocity $v_x$
        & Velocity $v_y$ \\
        \midrule
        Frozen FNO & 0 & 0.1229 & 0.6018 & 0.1898 & 0.2812 \\
        \midrule
        IRNO & 1 & 0.07552 & 0.4862 & 0.1525 & 0.2078 \\
        IRNO & 2 & 0.07250 & 0.4762 & 0.1489 & 0.2007 \\
        IRNO & 3 & 0.07227 & 0.4753 & 0.1485 & 0.2002 \\
        IRNO & 4 & 0.07210 & 0.4748 & 0.1482 & 0.1998 \\
        IRNO & 5 & 0.07198 & 0.4747 & 0.1480 & 0.1996 \\
        IRNO & 6 & 0.07188 & 0.4749 & 0.1479 & 0.1995 \\
        \midrule
        \alg{} & 1 & 0.07258 & 0.4695 & 0.1492 & 0.2011 \\
        \alg{} & 2 & 0.07064 & 0.4620 & 0.1471 & 0.1968 \\
        \alg{} & $3^{\dagger}$
        & \textbf{0.07046}
        & \textbf{0.4617}
        & \textbf{0.1468}
        & \textbf{0.1965} \\
        \bottomrule
    \end{tabular}
\end{table*}

The field-wise breakdown shows that the two-step \alg{} advantage over
six-step IRNO is shared across density, pressure, and both velocity components,
rather than being driven by a single physical variable.

\subsection{FNO-Based MHD Refinement Trajectories}
\label{app:mhd_fno_trajectories}

\begin{table*}[t]
    \centering
    \caption{FNO-based refinement trajectories on MHD-64. Reductions are
    measured relative to the shared frozen FNO at $K=0$. IRNO uses six trained
    updates with fixed step size $0.25$. \alg{} uses two full trained updates;
    ${}^{\dagger}$ marks one additional inference step with step size $0.5$.
    Best values are shown in bold.}
    \label{tab:mhd_fno_trajectory}
    \small
    \setlength{\tabcolsep}{9pt}
    \renewcommand{\arraystretch}{1.08}
    \begin{tabular}{@{}lccccc@{}}
        \toprule
        Method & $K$
        & NMSE $\downarrow$
        & NMSE reduction (\%) $\uparrow$
        & VRMSE $\downarrow$
        & VRMSE reduction (\%) $\uparrow$ \\
        \midrule
        Frozen FNO & 0 & 0.08645 & --    & 0.2951 & -- \\
        \midrule
        IRNO & 1 & 0.03913 & 54.74 & 0.2172 & 26.40 \\
        IRNO & 2 & 0.03159 & 63.46 & 0.1892 & 35.90 \\
        IRNO & 3 & 0.02947 & 65.91 & 0.1822 & 38.26 \\
        IRNO & 4 & 0.02835 & 67.21 & 0.1792 & 39.29 \\
        IRNO & 5 & 0.02760 & 68.07 & 0.1777 & 39.80 \\
        IRNO & 6 & 0.02707 & 68.69 & 0.1770 & 40.01 \\
        \midrule
        \alg{} & 1 & 0.02256 & 73.91 & 0.1499 & 49.19 \\
        \alg{} & 2 & 0.01851 & 78.59 & 0.1363 & 53.81 \\
        \alg{} & $3^{\dagger}$ & \textbf{0.01800} & \textbf{79.19}
        & \textbf{0.1361} & \textbf{53.88} \\
        \bottomrule
    \end{tabular}
\end{table*}

Tables~\ref{tab:mhd_fno_trajectory} and~\ref{tab:mhd_fno_per_field}
expand the FNO-based MHD comparison in Table~\ref{tab:reg_result_nonGP}. At the matched two-step budget, \alg{} reduces NMSE and VRMSE by $78.59\%$
and $53.81\%$, compared with $63.46\%$ and $35.90\%$ for IRNO. Two \alg{}
updates also outperform six IRNO updates by $31.63\%$ in NMSE and $23.01\%$
in VRMSE while using one third as many test-time corrector applications.
The additional damped update improves NMSE from $0.01851$ to $0.01800$ and
VRMSE from $0.1363$ to $0.1361$. The smaller increment from $K=2$ to $K=3$
indicates that most of the improvement is already obtained within the trained
two-step horizon.

\begin{table*}[t]
    \centering
    \caption{Per-field standardized VRMSE values underlying the public-code
    aggregation on MHD-64. The variables are density $\rho$, magnetic-field
    components $B_x,B_y,B_z$, and velocity components $v_x,v_y,v_z$.
    ${}^{\dagger}$ marks an inference step beyond the two-step \alg{} training
    horizon. Lower is better.}
    \label{tab:mhd_fno_per_field}
    \small
    \setlength{\tabcolsep}{5pt}
    \renewcommand{\arraystretch}{1.08}
    \begin{tabular}{@{}lcccccccc@{}}
        \toprule
        Method & $K$ & $\rho$ & $B_x$ & $B_y$ & $B_z$ & $v_x$ & $v_y$ & $v_z$ \\
        \midrule
        Frozen FNO & 0 & 0.42133 & 0.35185 & 0.30855 & 0.30840 & 0.20833 & 0.23312 & 0.23426 \\
        \midrule
        IRNO & 1 & 0.40298 & 0.24616 & 0.19531 & 0.18829 & 0.15459 & 0.16724 & 0.16591 \\
        IRNO & 2 & 0.33075 & 0.21593 & 0.16966 & 0.16363 & 0.14019 & 0.15250 & 0.15156 \\
        IRNO & 3 & 0.31869 & 0.20626 & 0.16219 & 0.15667 & 0.13645 & 0.14805 & 0.14719 \\
        IRNO & 4 & 0.31629 & 0.20093 & 0.15824 & 0.15307 & 0.13479 & 0.14582 & 0.14498 \\
        IRNO & 5 & 0.31789 & 0.19736 & 0.15564 & 0.15072 & 0.13398 & 0.14448 & 0.14365 \\
        IRNO & 6 & 0.32135 & 0.19491 & 0.15381 & 0.14909 & 0.13368 & 0.14365 & 0.14284 \\
        \midrule
        \alg{} & 1 & 0.25808 & 0.16625 & 0.13296 & 0.13241 & 0.11236 & 0.12336 & 0.12422 \\
        \alg{} & 2 & 0.22184 & \textbf{0.15264} & \textbf{0.12163}
        & \textbf{0.12087} & \textbf{0.10552} & \textbf{0.11559}
        & \textbf{0.11609} \\
        \alg{} & $3^{\dagger}$ & \textbf{0.21948} & 0.15279 & 0.12164
        & 0.12089 & 0.10588 & 0.11580 & 0.11635 \\
        \bottomrule
    \end{tabular}
\end{table*}

The per-field results show that two-step \alg{} improves on six-step IRNO for
all seven physical variables. The slight aggregate VRMSE improvement at
$K=3$ is driven by density; the other six field-wise errors are already lowest
at $K=2$, consistent with the early saturation observed above.

\subsection{TFNO-Based ERA5 Refinement Trajectories}
\label{app:era5_tfno_trajectories}

Table~\ref{tab:era5_tfno_sb_trajectory} complements the FNO-based results in
Table~\ref{tab:era5_fno_sb_trajectory} by using a frozen  TFNO as the
base surrogate and training each corrector around its predictions. 

\begin{table*}[t]
    \centering
    \caption{TFNO-based refinement trajectories on ERA5 $16\times$
    super-resolution under the SuperBench protocol. RFNE reduction and ACC
    increase are relative to the shared frozen TFNO. IRNO uses six updates with
    fixed step size $0.25$, whereas \alg{} uses two full updates
    $(\eta_0,\eta_1)=(1,1)$. Best values are shown in bold.}
    \label{tab:era5_tfno_sb_trajectory}
    \small
    \setlength{\tabcolsep}{8pt}
    \renewcommand{\arraystretch}{1.08}
    \begin{tabular}{@{}lccccc@{}}
        \toprule
        Method & $K$ & RFNE $\downarrow$ & RFNE reduction (\%) $\uparrow$
        & ACC $\uparrow$ & ACC increase (\%) $\uparrow$ \\
        \midrule
        Frozen TFNO & 0 & 0.2409 & --    & 0.8718 & -- \\
        \midrule
        IRNO & 1 & 0.1902 & 21.04 & 0.9066 & 4.00 \\
        IRNO & 2 & 0.1819 & 24.49 & 0.9115 & 4.56 \\
        IRNO & 3 & 0.1816 & 24.61 & 0.9117 & 4.58 \\
        IRNO & 4 & 0.1813 & 24.75 & 0.9118 & 4.59 \\
        IRNO & 5 & 0.1809 & 24.90 & 0.9119 & 4.61 \\
        IRNO & 6 & 0.1806 & 25.03 & 0.9120 & 4.62 \\
        \midrule
        \alg{} & 1 & 0.1478 & 38.64 & 0.9279 & 6.45 \\
        \alg{} & 2 & \textbf{0.1471} & \textbf{38.94}
        & \textbf{0.9287} & \textbf{6.53} \\
        \bottomrule
    \end{tabular}
\end{table*}

At the matched two-step budget, \alg{} has $19.13\%$ lower RFNE and an ACC
that is $1.71$ percentage points higher than IRNO. A single \alg{} update also
outperforms six IRNO updates, with $18.15\%$ lower RFNE and $1.59$ percentage
points higher ACC. The second \alg{} update provides a smaller additional gain,
again showing that most of the weather correction is obtained in one pass.

Table~\ref{tab:era5_tfno_channel_audit} gives the channel-wise RFNE values
underlying the SuperBench average and separately reports the joint-channel
diagnostics used in the IRNO appendix. Joint RFNE pools channels and spatial
locations within each sample, while joint spatial-anomaly ACC removes each
sample's spatial mean before pooling channels in one correlation coefficient.
These diagnostic values use different aggregation and anomaly conventions from
the primary SuperBench metrics and are not compared numerically across tables. The channel-wise results show that the \alg{} improvement is consistent across
all three weather variables rather than being dominated by a single channel.

\begin{table*}[t]
    \centering
    \caption{Channel-wise SuperBench RFNE inputs and joint-channel diagnostics
    for the TFNO-based ERA5 $16\times$ experiment. KE, T2m, and TCV denote
    10-m kinetic energy, 2-m temperature, and total-column water vapor,
    respectively. Lower RFNE and higher ACC are better.}
    \label{tab:era5_tfno_channel_audit}
    \small
    \setlength{\tabcolsep}{7pt}
    \renewcommand{\arraystretch}{1.08}
    \begin{tabular}{@{}lcccccc@{}}
        \toprule
        Method & $K$ & KE RFNE $\downarrow$ & T2m RFNE $\downarrow$
        & TCV RFNE $\downarrow$ & Joint RFNE $\downarrow$
        & Joint ACC $\uparrow$ \\
        \midrule
        Frozen TFNO & 0 & 0.42790 & 0.10825 & 0.18647 & 0.2756 & 0.9623 \\
        \midrule
        IRNO & 1 & 0.34114 & 0.08508 & 0.14441 & 0.2186 & 0.9767 \\
        IRNO & 2 & 0.32796 & 0.08064 & 0.13708 & 0.2096 & 0.9785 \\
        IRNO & 3 & 0.32761 & 0.08038 & 0.13682 & 0.2093 & 0.9785 \\
        IRNO & 4 & 0.32722 & 0.08008 & 0.13648 & 0.2090 & 0.9786 \\
        IRNO & 5 & 0.32681 & 0.07976 & 0.13608 & 0.2087 & 0.9786 \\
        IRNO & 6 & 0.32652 & 0.07950 & 0.13576 & 0.2084 & 0.9787 \\
        \midrule
        \alg{} & 1 & 0.27495 & 0.05692 & 0.11156 & 0.1737 & 0.9847 \\
        \alg{} & 2 & \textbf{0.27353} & \textbf{0.05664}
        & \textbf{0.11110} & \textbf{0.1728} & \textbf{0.9849} \\
        \bottomrule
    \end{tabular}
\end{table*}

\subsection{TFNO-Based MHD Refinement Trajectories}
\label{app:mhd_tfno_trajectories}

Tables~\ref{tab:mhd_tfno_trajectory} and~\ref{tab:mhd_tfno_per_field}
report refinement performance with a frozen  TFNO surrogate. Both
methods use the same 2.422M-parameter width-32 corrector architecture.

\begin{table*}[t]
    \centering
    \caption{TFNO-based refinement trajectories on MHD-64. Reductions are
    measured relative to the shared frozen TFNO at $K=0$. IRNO uses six
    trained updates with fixed step size $0.25$, whereas \alg{} uses two full
    trained updates $(\eta_0,\eta_1)=(1,1)$. Best values are shown in bold.}
    \label{tab:mhd_tfno_trajectory}
    \small
    \setlength{\tabcolsep}{9pt}
    \renewcommand{\arraystretch}{1.08}
    \begin{tabular}{@{}lccccc@{}}
        \toprule
        Method & $K$
        & NMSE $\downarrow$
        & NMSE reduction (\%) $\uparrow$
        & VRMSE $\downarrow$
        & VRMSE reduction (\%) $\uparrow$ \\
        \midrule
        Frozen TFNO & 0 & 0.06633 & --    & 0.2695 & -- \\
        \midrule
        IRNO & 1 & 0.06279 & 5.33  & 0.2619 & 2.84 \\
        IRNO & 2 & 0.05977 & 9.89  & 0.2558 & 5.11 \\
        IRNO & 3 & 0.05719 & 13.78 & 0.2510 & 6.90 \\
        IRNO & 4 & 0.05500 & 17.08 & 0.2473 & 8.25 \\
        IRNO & 5 & 0.05315 & 19.87 & 0.2446 & 9.25 \\
        IRNO & 6 & 0.05158 & 22.23 & 0.2427 & 9.95 \\
        \midrule
        \alg{} & 1 & 0.01740 & 73.77 & 0.1457 & 45.93 \\
        \alg{} & 2 & \textbf{0.01505} & \textbf{77.32}
        & \textbf{0.1343} & \textbf{50.16} \\
        \bottomrule
    \end{tabular}
\end{table*}

At the matched two-step budget, \alg{} has $74.83\%$ lower NMSE and
$47.47\%$ lower VRMSE than IRNO. A single \alg{} update also substantially
outperforms six IRNO updates, with $66.27\%$ lower NMSE and $39.95\%$ lower
VRMSE. With two updates, these differences increase to $70.83\%$ and
$44.65\%$, respectively, despite using one third as many test-time corrector
applications as six-step IRNO.

\begin{table*}[t]
    \centering
    \caption{Endpoint per-field standardized VRMSE for the TFNO-based MHD-64
    experiment. We compare the frozen TFNO, six-step IRNO, and two-step
    \alg{}. The variables are density $\rho$, magnetic-field components
    $B_x,B_y,B_z$, and velocity components $v_x,v_y,v_z$. Lower is better.}
    \label{tab:mhd_tfno_per_field}
    \small
    \setlength{\tabcolsep}{5pt}
    \renewcommand{\arraystretch}{1.08}
    \begin{tabular}{@{}lcccccccc@{}}
        \toprule
        Method & $K$ & $\rho$ & $B_x$ & $B_y$ & $B_z$ & $v_x$ & $v_y$ & $v_z$ \\
        \midrule
        Frozen TFNO & 0 & 0.35536 & 0.32929 & 0.28343 & 0.28302 & 0.19599 & 0.21955 & 0.22017 \\
        IRNO & 6 & 0.36070 & 0.28801 & 0.24467 & 0.24317 & 0.17575 & 0.19302 & 0.19369 \\
        \alg{} & 2 & \textbf{0.20009} & \textbf{0.15576} & \textbf{0.12211}
        & \textbf{0.12181} & \textbf{0.10689} & \textbf{0.11644}
        & \textbf{0.11730} \\
        \bottomrule
    \end{tabular}
\end{table*}

The per-field comparison shows that the two-step \alg{} advantage is present
for all seven physical variables. In contrast, six-step IRNO slightly worsens
the density VRMSE relative to the frozen TFNO while improving the magnetic and
velocity components.

\subsection{Transolver-Based FOCO Refinement}
\label{app:transolver_foco_results}

We further evaluate \alg{} with frozen structured-mesh Transolver surrogates.
For each benchmark, the corrector is trained from scratch around the predictions
of the corresponding Transolver; no FNO or TFNO predictions are used during
corrector training. ERA5 uses the RMS-normalized width-32 corrector, whereas
TR-2D, Active Matter, and MHD use GroupNorm width-32 correctors. Each result
starts from one frozen-surrogate prediction and applies iterative correction
on the complete test field; the dynamical benchmarks use teacher-forced
one-step windows. The first two updates are the full trained-horizon updates
$(\eta_0,\eta_1)=(1,1)$. For MHD, we additionally report one extrapolative
third update with $\eta_2=0.5$.

\paragraph{ERA5 super-resolution.}
Table~\ref{tab:era5_transolver_foco_trajectory} reports the primary
SuperBench metrics over  full-resolution test fields.

\begin{table*}[t]
    \centering
    \caption{Transolver-based \alg{} refinement on ERA5 $16\times$
    super-resolution under the SuperBench protocol. RFNE reduction and ACC
    increase are relative to the frozen Transolver. Best values are shown in
    bold.}
    \label{tab:era5_transolver_foco_trajectory}
    \small
    \setlength{\tabcolsep}{8pt}
    \renewcommand{\arraystretch}{1.08}
    \begin{tabular}{@{}lccccc@{}}
        \toprule
        Method & $K$ & RFNE $\downarrow$ & RFNE reduction (\%) $\uparrow$
        & ACC $\uparrow$ & ACC increase (\%) $\uparrow$ \\
        \midrule
        Frozen Transolver & 0 & 0.2192 & -- & 0.8804 & -- \\
        \midrule
        \alg{} & 1 & 0.1486 & 32.22 & 0.9275 & 5.34 \\
        \alg{} & 2 & \textbf{0.1478} & \textbf{32.56}
        & \textbf{0.9282} & \textbf{5.42} \\
        \bottomrule
    \end{tabular}
\end{table*}

One \alg{} update produces most of the improvement, reducing RFNE by
$32.22\%$ and increasing ACC by $5.34\%$. The second update yields a smaller
additional gain, reaching an RFNE of $0.1478$ and an ACC of $0.9282$.

\begin{table*}[t]
    \centering
    \caption{Channel-wise RFNE and joint-channel diagnostics for the
    Transolver-based ERA5 experiment. KE, T2m, and TCV denote 10-m kinetic
    energy, 2-m temperature, and total-column water vapor, respectively. The
    joint quantities use the IRNO-appendix convention and are reported only as
    protocol diagnostics.}
    \label{tab:era5_transolver_foco_channel}
    \small
    \setlength{\tabcolsep}{7pt}
    \renewcommand{\arraystretch}{1.08}
    \begin{tabular}{@{}lcccccc@{}}
        \toprule
        Method & $K$ & KE RFNE $\downarrow$ & T2m RFNE $\downarrow$
        & TCV RFNE $\downarrow$ & Joint RFNE $\downarrow$
        & Joint ACC $\uparrow$ \\
        \midrule
        Frozen Transolver & 0 & 0.40728 & 0.09345 & 0.15691 & 0.2566 & 0.9664 \\
        \alg{} & 1 & 0.27637 & 0.05742 & 0.11198 & 0.1746 & 0.9845 \\
        \alg{} & 2 & \textbf{0.27490} & \textbf{0.05710}
        & \textbf{0.11153} & \textbf{0.1737} & \textbf{0.9847} \\
        \bottomrule
    \end{tabular}
\end{table*}

The channel-wise results show consistent improvement in all three weather
variables. The joint-channel quantities differ from the primary SuperBench
metrics in both channel aggregation and anomaly convention and should not be
compared numerically across protocols.

\paragraph{Dynamical systems.}
Table~\ref{tab:dynamics_transolver_foco_trajectory} summarizes the aggregate
results on all 873 TR-2D, 2,002 Active Matter, and 960 MHD test windows. NMSE
is the mean squared error in the training-normalized state space, while VRMSE
uses the public The Well per-sample, per-field aggregation.

\begin{table*}[t]
    \centering
    \caption{Transolver-based \alg{} refinement on TR-2D, Active Matter, and
    MHD. Reductions are measured relative to the corresponding frozen
    Transolver. The dagger denotes an additional update beyond the two-step
    training horizon. Best values within each benchmark are shown in bold.}
    \label{tab:dynamics_transolver_foco_trajectory}
    \scriptsize
    \setlength{\tabcolsep}{6pt}
    \renewcommand{\arraystretch}{1.08}
    \begin{tabular}{@{}llccccc@{}}
        \toprule
        Dataset & Method & $K$ & NMSE $\downarrow$
        & NMSE reduction (\%) $\uparrow$ & VRMSE $\downarrow$
        & VRMSE reduction (\%) $\uparrow$ \\
        \midrule
        TR-2D & Frozen Transolver & 0 & 0.1015 & -- & 0.3491 & -- \\
        TR-2D & \alg{} & 1 & 0.05134 & 49.41 & 0.2159 & 38.14 \\
        TR-2D & \alg{} & 2 & \textbf{0.04972} & \textbf{51.01}
        & \textbf{0.2136} & \textbf{38.82} \\
        \midrule
        Active Matter & Frozen Transolver & 0 & 0.01555 & -- & 0.1737 & -- \\
        Active Matter & \alg{} & 1 & 0.001948 & 87.47 & 0.1099 & 36.71 \\
        Active Matter & \alg{} & 2 & \textbf{0.001780} & \textbf{88.55}
        & \textbf{0.1017} & \textbf{41.46} \\
        \midrule
        MHD & Frozen Transolver & 0 & 0.01892 & -- & 0.1503 & -- \\
        MHD & \alg{} & 1 & 0.01469 & 22.37 & 0.1307 & 13.09 \\
        MHD & \alg{} & 2 & \textbf{0.01376} & \textbf{27.28}
        & \textbf{0.1266} & \textbf{15.81} \\
        MHD & \alg{} $^{\dagger}$ & 3 & 0.01404 & 25.79 & 0.1283 & 14.63 \\
        \bottomrule
    \end{tabular}
\end{table*}

Two \alg{} updates reduce NMSE by $51.01\%$, $88.55\%$, and $27.28\%$ on
TR-2D, Active Matter, and MHD, respectively, while reducing VRMSE by
$38.82\%$, $41.46\%$, and $15.81\%$. The extrapolative third MHD update
slightly degrades both metrics relative to $K=2$, indicating that additional
test-time refinement is not necessarily monotone beyond the trained horizon.

\begin{table*}[t]
    \centering
    \caption{Per-field standardized VRMSE for Transolver-based \alg{} on
    TR-2D. Joint VRMSE is a secondary diagnostic that pools fields within each
    sample and is not used as the primary method-ranking metric.}
    \label{tab:tr2d_transolver_foco_per_field}

    \setlength{\tabcolsep}{8pt}
    \renewcommand{\arraystretch}{1.08}
    \begin{tabular}{@{}lcccccc@{}}
        \toprule
        Method & $K$ & Density & Pressure & $v_x$ & $v_y$
        & Joint VRMSE \\
        \midrule
        Frozen Transolver & 0 & 0.13023 & 0.72411 & 0.20714 & 0.33483 & 0.23213 \\
        \alg{} & 1 & 0.06843 & 0.46214 & 0.13479 & 0.19840 & 0.14427 \\
        \alg{} & 2 & \textbf{0.06697} & \textbf{0.45877}
        & \textbf{0.13294} & \textbf{0.19560} & \textbf{0.14229} \\
        \bottomrule
    \end{tabular}
\end{table*}

\begin{table*}[t]
    \centering
    \caption{Per-field standardized VRMSE for Transolver-based \alg{} on
    Active Matter. Lower is better.}
    \label{tab:active_matter_transolver_foco_per_field}
    \small
    \setlength{\tabcolsep}{8pt}
    \renewcommand{\arraystretch}{1.08}
    \textit{Scalar and velocity fields}\par\smallskip
    \begin{tabular}{@{}lcccc@{}}
        \toprule
        Method & $K$ & Concentration & $v_x$ & $v_y$ \\
        \midrule
        Frozen Transolver & 0 & 0.84933 & 0.11877 & 0.09473 \\
        \alg{} & 1 & 0.68165 & 0.07582 & 0.05103 \\
        \alg{} & 2 & \textbf{0.59840} & \textbf{0.07549} & \textbf{0.05049} \\
        \bottomrule
    \end{tabular}

    \vspace{0.7em}
    \textit{Tensor fields}\par\smallskip
    \setlength{\tabcolsep}{5pt}
    \begin{tabular}{@{}lccccccccc@{}}
        \toprule
        Method & $K$ & $D_{xx}$ & $D_{xy}$ & $D_{yx}$ & $D_{yy}$
        & $E_{xx}$ & $E_{xy}$ & $E_{yx}$ & $E_{yy}$ \\
        \midrule
        Frozen Transolver & 0 & 0.06445 & 0.06328 & 0.06327 & 0.06452
        & 0.15257 & 0.14363 & 0.14363 & 0.15256 \\
        \alg{} & 1 & 0.03448 & 0.03319 & 0.03319 & 0.03455
        & 0.06990 & 0.06284 & 0.06284 & 0.06988 \\
        \alg{} & 2 & \textbf{0.03433} & \textbf{0.03307} & \textbf{0.03307}
        & \textbf{0.03441} & \textbf{0.06881} & \textbf{0.06088}
        & \textbf{0.06088} & \textbf{0.06879} \\
        \bottomrule
    \end{tabular}
\end{table*}

\begin{table*}[t]
    \centering
    \caption{Per-field standardized VRMSE for Transolver-based \alg{} on
    MHD. The variables are density $\rho$, magnetic-field components
    $B_x,B_y,B_z$, and velocity components $v_x,v_y,v_z$. The dagger denotes
    an update beyond the training horizon. Lower is better.}
    \label{tab:mhd_transolver_foco_per_field}

    \setlength{\tabcolsep}{5pt}
    \renewcommand{\arraystretch}{1.08}
    \begin{tabular}{@{}lcccccccc@{}}
        \toprule
        Method & $K$ & $\rho$ & $B_x$ & $B_y$ & $B_z$ & $v_x$ & $v_y$ & $v_z$ \\
        \midrule
        Frozen Transolver & 0 & 0.20546 & 0.17697 & 0.14049 & 0.13853
        & 0.12448 & 0.13157 & 0.13480 \\
        \alg{} & 1 & 0.18178 & 0.15175 & 0.12110 & 0.12087
        & 0.10608 & 0.11593 & 0.11708 \\
        \alg{} & 2 & \textbf{0.17917} & \textbf{0.14610}
        & \textbf{0.11656} & \textbf{0.11655} & \textbf{0.10214}
        & \textbf{0.11225} & \textbf{0.11319} \\
        \alg{} $^{\dagger}$ & 3 & 0.18276 & 0.14786 & 0.11802 & 0.11790
        & 0.10356 & 0.11359 & 0.11465 \\
        \bottomrule
    \end{tabular}
\end{table*}

The field-level results confirm that the aggregate gains are not produced by a
single variable. Two-step \alg{} improves every reported field on TR-2D,
Active Matter, and MHD. On MHD, the slight aggregate degradation at $K=3$ is
also visible across all seven fields, making $K=2$ the best reported
Transolver-based refinement budget.

\subsection{Complete Cross-Operator Transfer Results}
\label{app:cross_operator_transfer_complete}

We evaluate whether a corrector trained around one frozen surrogate can refine
another surrogate without retraining. Rows identify the surrogate used to
generate the corrector's training states, while columns identify the frozen
surrogate used at evaluation. Diagonal entries are matched-surrogate controls
and off-diagonal entries are zero-shot transfers. All operators within a
benchmark share the task, variables, normalization, and spatial discretization.
ERA5 uses one full correction; TR-2D, Active Matter, and MHD use two full
corrections, $(\eta_0,\eta_1)=(1,1)$.

Each table combines the frozen baselines, refined metrics, and relative
improvements. A refined entry reports the absolute metric followed by its
relative improvement in parentheses. For a lower-is-better metric $E$ and
evaluation surrogate $j$,
\begin{equation}
    \Delta_E^{i,j}
    =100\frac{E_j^{(0)}-E_{i,j}^{(K)}}{E_j^{(0)}},
\end{equation}
whereas the relative ACC increase reverses the numerator. Each percentage
therefore uses the frozen surrogate in the same evaluation column as its
baseline.

\paragraph{ERA5 super-resolution.}
We evaluate full-resolution test fields under the SuperBench protocol;
kinetic-energy ACC uses the first 120 fields.

\begin{table*}[t]
    \centering
    \caption{One-step ERA5 $16\times$ cross-operator transfer. Refined entries
    report absolute performance followed by relative improvement in
    parentheses (RFNE reduction or ACC increase). Bold entries are
    matched-surrogate controls.}
    \label{tab:era5_cross_operator}
    \scriptsize
    \setlength{\tabcolsep}{6pt}
    \renewcommand{\arraystretch}{1.06}
    \begin{tabular}{@{}llccc@{}}
        \toprule
        & & \multicolumn{3}{c}{Evaluation surrogate} \\
        \cmidrule(lr){3-5}
        Metric & Corrector trained on & FNO & TFNO & Transolver \\
        \midrule
        RFNE $\downarrow$
          & Frozen base & 0.25836 & 0.24087 & 0.21921 \\
          & FNO        & \textbf{0.14757 (42.88\%)} & 0.14762 (38.72\%) & 0.14767 (32.64\%) \\
          & TFNO       & 0.14797 (42.73\%) & \textbf{0.14781 (38.64\%)} & 0.14785 (32.55\%) \\
          & Transolver & 0.15066 (41.69\%) & 0.14952 (37.93\%) & \textbf{0.14859 (32.22\%)} \\
        \midrule
        ACC $\uparrow$
          & Frozen base & 0.85394 & 0.87175 & 0.88040 \\
          & FNO        & \textbf{0.92817 (8.69\%)} & 0.92816 (6.47\%) & 0.92813 (5.42\%) \\
          & TFNO       & 0.92789 (8.66\%) & \textbf{0.92794 (6.45\%)} & 0.92794 (5.40\%) \\
          & Transolver & 0.92665 (8.52\%) & 0.92723 (6.36\%) & \textbf{0.92745 (5.34\%)} \\
        \bottomrule
    \end{tabular}
\end{table*}

Every off-diagonal transfer improves both metrics: RFNE reductions range from
$32.55\%$ to $42.73\%$, and relative ACC increases range from $5.40\%$ to
$8.66\%$. Corrected predictions cluster near RFNE $0.148$ and ACC $0.928$
despite the different frozen baselines.

\paragraph{TR-2D.}
We evaluate all 873 complete $128\times384$ test windows. NMSE is the global
mean squared error in the training-standardized state space, and VRMSE is the
public The Well per-sample, per-field score.

\begin{table*}[t]
    \centering
    \caption{Two-step TR-2D cross-operator transfer. Refined entries report
    absolute performance followed by relative error reduction in parentheses.
    Bold entries are matched-surrogate controls.}
    \label{tab:tr2d_cross_operator}
    \scriptsize
    \setlength{\tabcolsep}{6pt}
    \renewcommand{\arraystretch}{1.06}
    \begin{tabular}{@{}llccc@{}}
        \toprule
        & & \multicolumn{3}{c}{Evaluation surrogate} \\
        \cmidrule(lr){3-5}
        Metric & Corrector trained on & FNO & TFNO & Transolver \\
        \midrule
        NMSE $\downarrow$
          & Frozen base & 0.07623 & 0.06396 & 0.10149 \\
          & FNO        & \textbf{0.06524 (14.41\%)} & 0.05594 (12.53\%) & 0.08397 (17.26\%) \\
          & TFNO       & 0.06342 (16.80\%) & \textbf{0.05515 (13.77\%)} & 0.08046 (20.72\%) \\
          & Transolver & 0.04815 (36.84\%) & 0.04554 (28.79\%) & \textbf{0.04972 (51.01\%)} \\
        \midrule
        VRMSE $\downarrow$
          & Frozen base & 0.2989 & 0.2777 & 0.3491 \\
          & FNO        & \textbf{0.21913 (26.69\%)} & 0.20759 (25.26\%) & 0.25310 (27.49\%) \\
          & TFNO       & 0.22236 (25.61\%) & \textbf{0.20993 (24.41\%)} & 0.25550 (26.81\%) \\
          & Transolver & 0.21920 (26.67\%) & 0.21396 (22.96\%) & \textbf{0.21357 (38.82\%)} \\
        \bottomrule
    \end{tabular}
\end{table*}

All six off-diagonal pairings improve both metrics. Zero-shot reductions span
$12.53$--$36.84\%$ for NMSE and $22.96$--$27.49\%$ for VRMSE. The different
row rankings reflect the distinct aggregation conventions of NMSE and VRMSE.

\paragraph{Active Matter.}
We use the same two-step protocol on all 2,002 complete $256\times256$ test
windows.

\begin{table*}[t]
    \centering
    \caption{Two-step Active Matter cross-operator transfer. Refined entries
    report absolute performance followed by relative error reduction in
    parentheses. Bold entries are matched-surrogate controls.}
    \label{tab:active_cross_operator}
    \scriptsize
    \setlength{\tabcolsep}{6pt}
    \renewcommand{\arraystretch}{1.06}
    \begin{tabular}{@{}llccc@{}}
        \toprule
        & & \multicolumn{3}{c}{Evaluation surrogate} \\
        \cmidrule(lr){3-5}
        Metric & Corrector trained on & FNO & TFNO & Transolver \\
        \midrule
        NMSE $\downarrow$
          & Frozen base & 0.008459 & 0.007472 & 0.01555 \\
          & FNO        & \textbf{0.001643 (80.57\%)} & 0.001451 (80.58\%) & 0.005828 (62.53\%) \\
          & TFNO       & 0.001838 (78.27\%) & \textbf{0.001478 (80.22\%)} & 0.006052 (61.09\%) \\
          & Transolver & 0.003783 (55.28\%) & 0.003182 (57.41\%) & \textbf{0.001780 (88.55\%)} \\
        \midrule
        VRMSE $\downarrow$
          & Frozen base & 0.1990 & 0.2165 & 0.1737 \\
          & FNO        & \textbf{0.14969 (24.76\%)} & 0.15800 (27.04\%) & 0.14531 (16.35\%) \\
          & TFNO       & 0.15694 (21.12\%) & \textbf{0.15561 (28.14\%)} & 0.15238 (12.27\%) \\
          & Transolver & 0.13466 (32.32\%) & 0.15195 (29.83\%) & \textbf{0.10169 (41.46\%)} \\
        \bottomrule
    \end{tabular}
\end{table*}

All off-diagonal transfers again improve both metrics. Zero-shot reductions
span $55.28$--$80.58\%$ for NMSE and $12.27$--$32.32\%$ for VRMSE.

\paragraph{Three-dimensional MHD.}
We evaluate all 960 teacher-forced one-step test windows as complete $64^3$
volumes without spatial patching. Every refined entry, including the
Transolver-trained row, uses exactly two full correction steps; no
extrapolative third-step result is included.

\begin{table*}[t]
    \centering
    \caption{Two-step three-dimensional MHD cross-operator transfer. Refined
    entries report absolute performance followed by relative error reduction
    in parentheses. Bold entries are matched-surrogate controls. Only $K=2$
    refinement is reported.}
    \label{tab:mhd_cross_operator}
    \scriptsize
    \setlength{\tabcolsep}{6pt}
    \renewcommand{\arraystretch}{1.06}
    \begin{tabular}{@{}llccc@{}}
        \toprule
        & & \multicolumn{3}{c}{Evaluation surrogate} \\
        \cmidrule(lr){3-5}
        Metric & Corrector trained on & FNO & TFNO & Transolver \\
        \midrule
        NMSE $\downarrow$
          & Frozen base & 0.08645 & 0.06633 & 0.01892 \\
          & FNO        & \textbf{0.01851 (78.59\%)} & 0.01536 (76.85\%) & 0.01467 (22.48\%) \\
          & TFNO       & 0.01604 (81.44\%) & \textbf{0.01505 (77.32\%)} & 0.01610 (14.91\%) \\
          & Transolver & 0.06320 (26.90\%) & 0.04689 (29.31\%) & \textbf{0.01376 (27.28\%)} \\
        \midrule
        VRMSE $\downarrow$
          & Frozen base & 0.2951 & 0.2695 & 0.1503 \\
          & FNO        & \textbf{0.13631 (53.81\%)} & 0.13259 (50.81\%) & 0.13188 (12.27\%) \\
          & TFNO       & 0.13690 (53.61\%) & \textbf{0.13434 (50.16\%)} & 0.13903 (7.51\%) \\
          & Transolver & 0.24399 (17.33\%) & 0.22238 (17.50\%) & \textbf{0.12656 (15.81\%)} \\
        \bottomrule
    \end{tabular}
\end{table*}

All six MHD off-diagonal pairings improve both metrics. Zero-shot reductions
span $14.91$--$81.44\%$ for NMSE and $7.51$--$53.61\%$ for VRMSE. Transfer
is strongest between the two Fourier backbones, while the FNO-trained
corrector also improves the stronger Transolver baseline.

Across all four benchmarks, every one of the 48 off-diagonal
architecture--metric entries improves over its corresponding frozen evaluation
surrogate. Thus, the learned correction remains useful under compatible unseen
surrogate initializations, although transfer strength depends on the training
and evaluation architectures and the metric.

\clearpage
\newpage
\subsection{Spectral Error during Test-Time Refinement}
\label{app:spectral_test_time_scaling}
For $K\ge16$, we cap the final
two updates at $0.25$ to mitigate late-stage over-correction.

\begin{figure*}[h]
    \centering
    \includegraphics[width=0.95\textwidth]{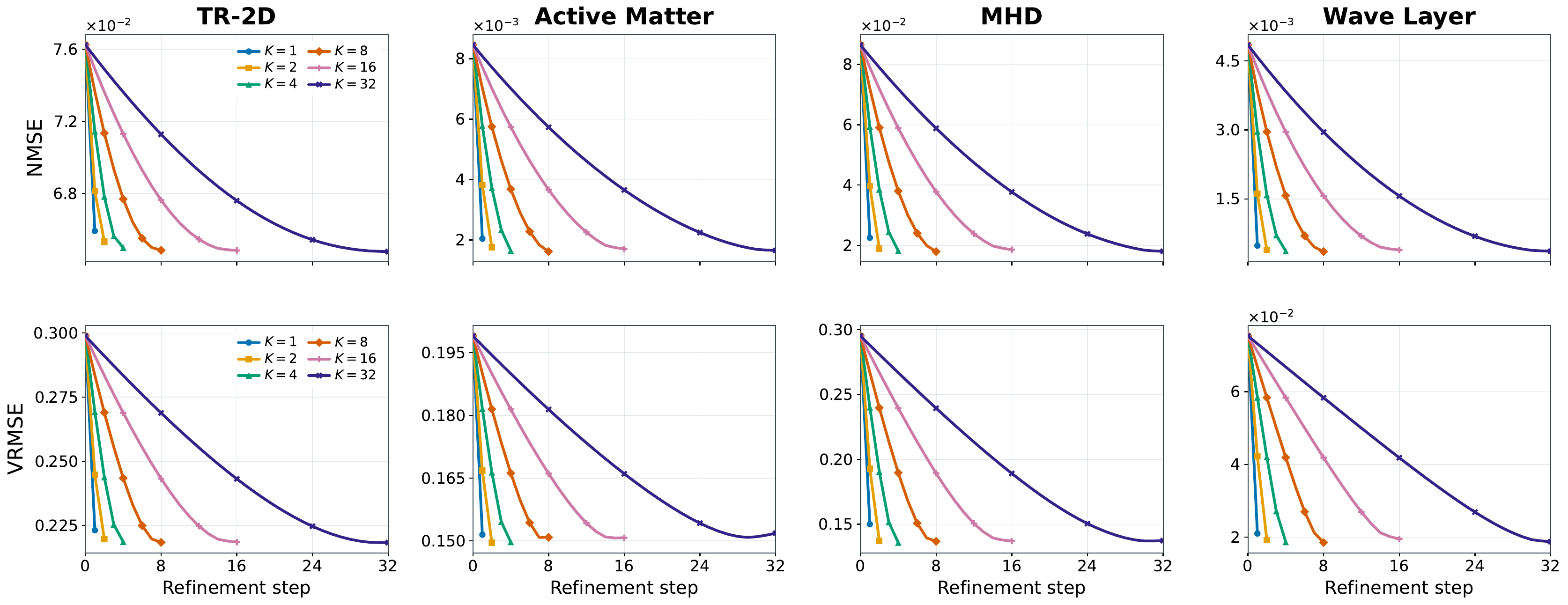}
    \caption{\textbf{FOCO trajectories under different discretizations of refinement time.}
    For each system, we refine the same one-step forecasts using
    $K\in\{1,2,4,8,16,32\}$ corrector evaluations. The horizontal axis
    counts updates $k$, corresponding to rescaled refinement time $s=k/K$.
    For $K=16$ and $K=32$, we cap the final two update weights at $0.25$.
    Lower NMSE and VRMSE indicate better performance.}
    \label{fig:foco_test_time_scaling}
\end{figure*}

We further examine how additional test-time computation changes the error
across spatial frequencies. Following the spectral diagnostic of
IRNO~\citep{liu_iterative_2026}, we record every intermediate state along one
teacher-forced, terminal-capped $K=16$ \alg{} trajectory,
\begin{equation}
    u_i^{(0)}=B_\phi(a_i),
    \qquad
    u_i^{(k+1)}
    =u_i^{(k)}+\eta_kG_\theta(a_i,u_i^{(k)}),
    \qquad k=0,\ldots,15,
    \label{eq:spectral_scaling_update}
\end{equation}
with
\begin{equation}
    \eta_k=
    \begin{cases}
        (16-k)^{-1}, & 0\leq k\leq13,\\[2pt]
        1/4, & k\in\{14,15\}.
    \end{cases}
    \label{eq:spectral_scaling_schedule}
\end{equation}
The cap limits the update weight as $s$ approaches one. A related
safeguard in $x$-prediction bounds the denominator $1-t$ away from zero
when converting a predicted endpoint to a velocity~\citep{li_back_2025}.
Here $k$ counts updates within a single $K=16$ trajectory. A separate
run with budget $K=k$ generally uses different weights from the first step.

\paragraph{Spectral metric.}
For sample $i$, output field $c$, refinement state $k$, and retained Fourier
mode $\xi$, we define the Fourier-magnitude error
\begin{equation}
    e_{i,c}^{(k)}(\xi)
    =
    \left(
        \left|\mathcal F[u_{i,c}^{(k)}](\xi)\right|
        -
        \left|\mathcal F[y_{i,c}](\xi)\right|
    \right)^2.
    \label{eq:spectral_mode_error}
\end{equation}
We use an orthonormal real FFT over all spatial dimensions in the
model-standardized state space, without spatial demeaning. The retained modes
are divided into equal-count low-, mid-, and high-frequency tertiles according
to their radial frequencies. For band $\mathcal B$, the normalized error for
sample $i$ is
\begin{equation}
    r_{i,k}^{(\mathcal B)}
    =
    \frac{
        C^{-1}\sum_{c=1}^{C}\sum_{\xi\in\mathcal B}
        e_{i,c}^{(k)}(\xi)
    }{
        C^{-1}\sum_{c=1}^{C}\sum_{\xi\in\mathcal B}
        e_{i,c}^{(0)}(\xi)+10^{-10}
    },
    \qquad
    R_k^{(\mathcal B)}
    =\operatorname*{median}_{i\in\mathcal D_{\mathrm{test}}}
    r_{i,k}^{(\mathcal B)}.
    \label{eq:spectral_band_ratio}
\end{equation}
Hence, $R_0^{(\mathcal B)}\approx1$, a value below one indicates improvement
over the frozen FNO, and $100(1-R_k^{(\mathcal B)})$ is the relative spectral
error reduction. We use all available one-step test windows: 873 for TR-2D,
2,002 for Active Matter, 960 for MHD, and 10,240 for Wave Layer.

\begin{table*}[t]
    \centering
    \caption{Spectral error after one $K=16$ \alg{}
    trajectory. $R_{16}^{(\mathcal B)}$ is the median sample-normalized
    Fourier-magnitude error in frequency band $\mathcal B$; lower is better.
    ``Red.'' denotes $100(1-R_{16}^{(\mathcal B)})$. NMSE reduction is also
    measured relative to the same frozen FNO prediction. Bold entries mark the
    most strongly reduced spectral band within each benchmark.}
    \label{tab:spectral_k16_summary}
    \small
    \setlength{\tabcolsep}{5.2pt}
    \renewcommand{\arraystretch}{1.08}
    \begin{tabular}{@{}lccccccc@{}}
        \toprule
        Dataset
        & NMSE red.
        & \multicolumn{2}{c}{Low frequency}
        & \multicolumn{2}{c}{Mid frequency}
        & \multicolumn{2}{c}{High frequency} \\
        \cmidrule(lr){3-4}
        \cmidrule(lr){5-6}
        \cmidrule(lr){7-8}
        & (\%) & $R_{16}$ & Red. (\%) & $R_{16}$ & Red. (\%)
          & $R_{16}$ & Red. (\%) \\
        \midrule
        TR-2D
        & 14.94 & \textbf{0.4496} & \textbf{55.04}
        & 0.6943 & 30.57 & 0.7912 & 20.88 \\
        Active Matter
        & 79.84 & 0.2361 & 76.39 & 0.0690 & 93.10
        & \textbf{0.0138} & \textbf{98.62} \\
        MHD
        & 78.48 & \textbf{0.1733} & \textbf{82.67}
        & 0.4302 & 56.98 & 0.5940 & 40.60 \\
        Wave Layer
        & 91.96 & 0.0679 & 93.21 & 0.0108 & 98.92
        & \textbf{0.0043} & \textbf{99.57} \\
        \bottomrule
    \end{tabular}
\end{table*}

\begin{figure*}[t]
    \centering
    \includegraphics[width=0.76\textwidth]
    {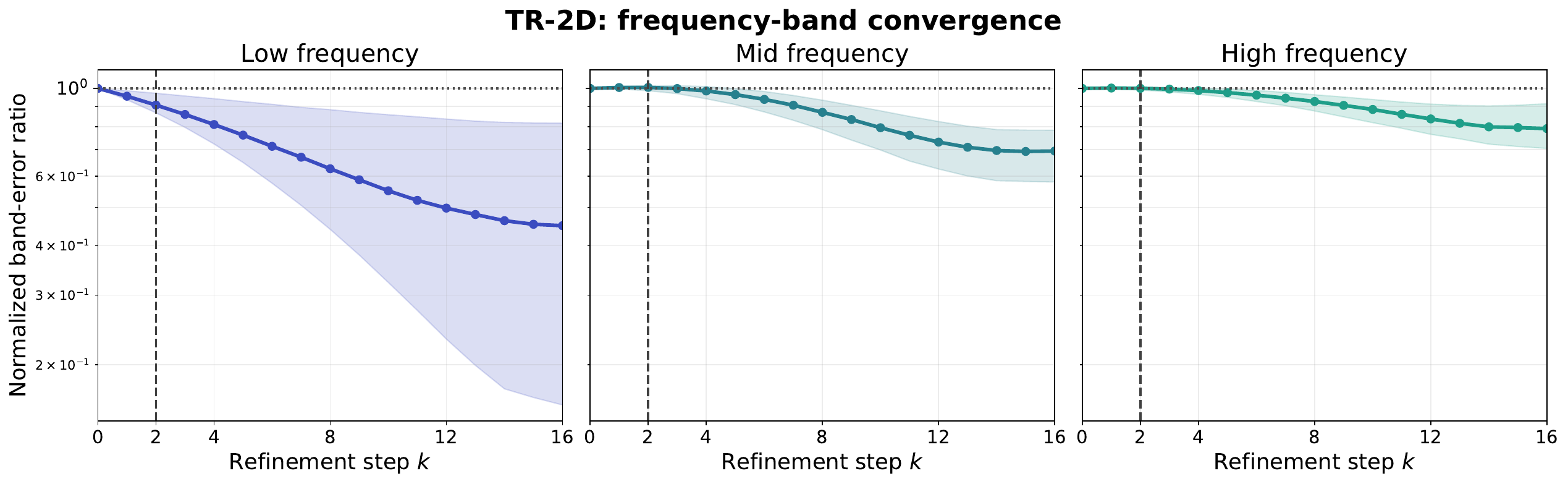}
    \caption{TR-2D frequency-band error along a single terminal-capped $K=16$
    trajectory. Curves and shaded regions show the test-set median and
    interquartile range, respectively, on a logarithmic scale. The horizontal
    reference is the frozen FNO error, and the vertical dashed line at $k=2$
    marks the training refinement horizon.}
    \label{fig:spectral_band_decay_tr2d}
\end{figure*}

\begin{figure*}[t]
    \centering
    \includegraphics[width=0.76\textwidth]
    {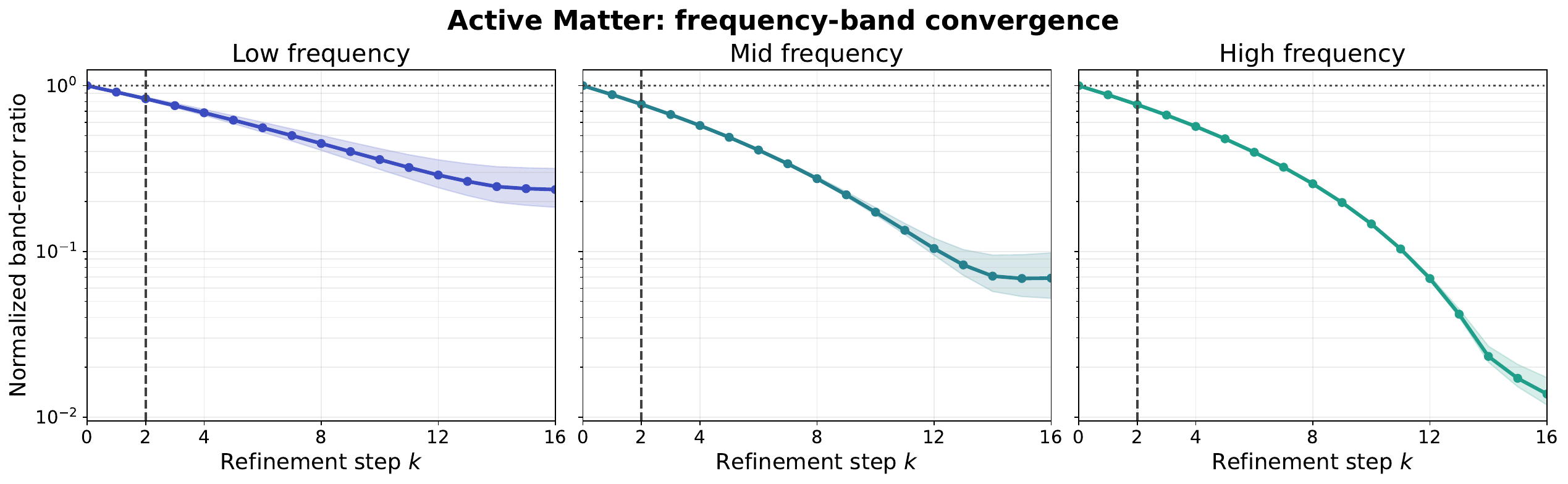}
    \caption{Active Matter frequency-band error along a single
    terminal-capped $K=16$ trajectory. Curves and shaded regions show the
    test-set median and interquartile range, respectively. The horizontal
    reference is the frozen FNO error, and the vertical dashed line at $k=2$
    marks the training refinement horizon.}
    \label{fig:spectral_band_decay_active_matter}
\end{figure*}

\begin{figure*}[t]
    \centering
    \includegraphics[width=0.76\textwidth]
    {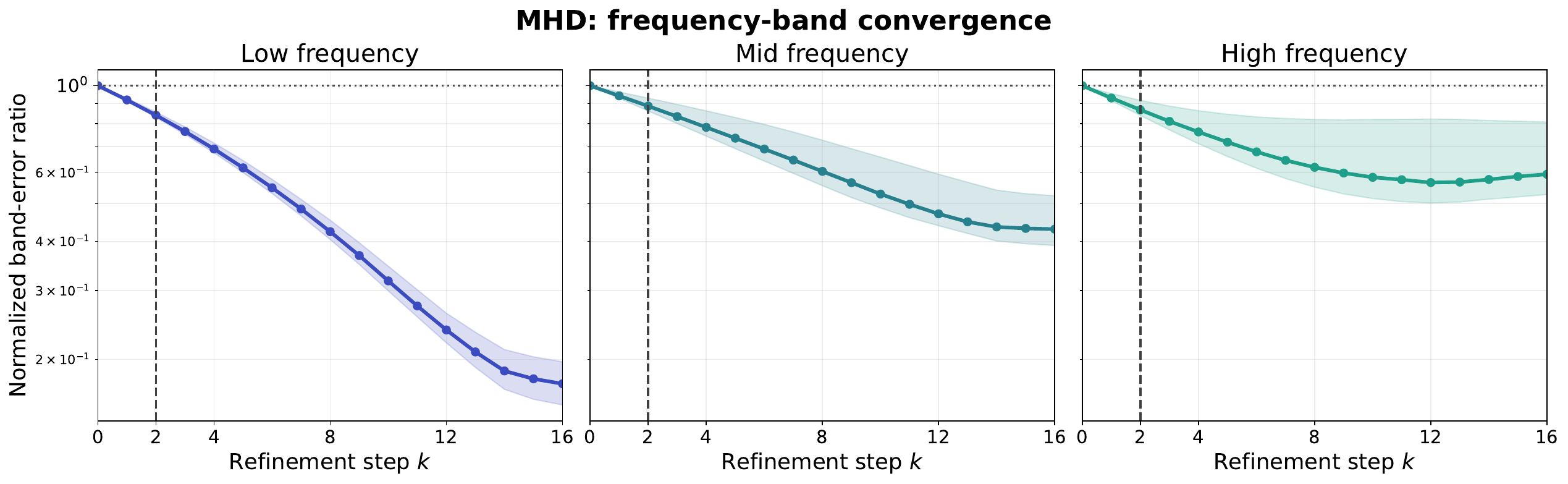}
    \caption{MHD frequency-band error along a single terminal-capped $K=16$
    trajectory. Curves and shaded regions show the test-set median and
    interquartile range, respectively. The horizontal reference is the frozen
    FNO error, and the vertical dashed line at $k=2$ marks the training
    refinement horizon.}
    \label{fig:spectral_band_decay_mhd}
\end{figure*}

\begin{figure*}[t]
    \centering
    \includegraphics[width=0.76\textwidth]
    {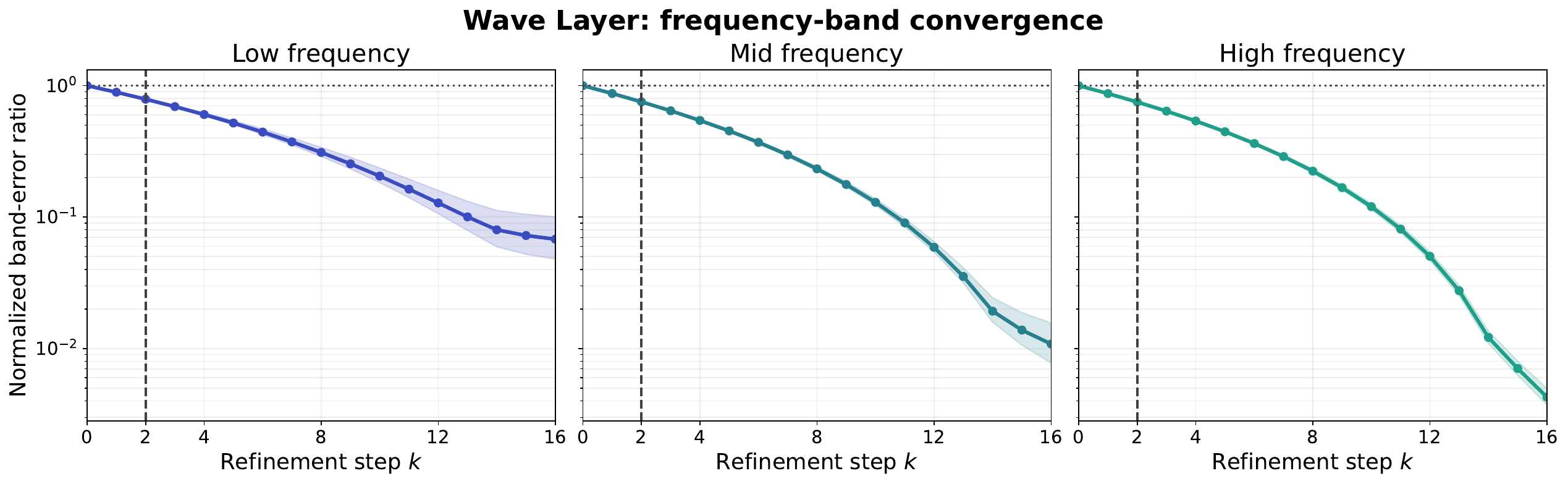}
    \caption{Wave Layer frequency-band error along a single terminal-capped
    $K=16$ trajectory. Curves and shaded regions show the test-set median and
    interquartile range, respectively. The horizontal reference is the frozen
    FNO error, and the vertical dashed line at $k=2$ marks the training
    refinement horizon. In all four figures, $k>2$ evaluates additional
    test-time computation without retraining.}
    \label{fig:spectral_band_decay_wave_layer}
\end{figure*}

Table~\ref{tab:spectral_k16_summary} and
Figures~\ref{fig:spectral_band_decay_tr2d},
\ref{fig:spectral_band_decay_active_matter},
\ref{fig:spectral_band_decay_mhd}, and
\ref{fig:spectral_band_decay_wave_layer} show that the final refinement state
reduces error in every frequency band on all four systems, despite \alg{}
using no explicit spectral loss. Active Matter and Wave Layer exhibit the
strongest high-frequency recovery, with reductions of $98.62\%$ and
$99.57\%$, respectively. In contrast, TR-2D and MHD obtain their largest
reductions in the low-frequency band, at $55.04\%$ and $82.67\%$. TR-2D has
a small transient increase in mid- and high-frequency error during the first
two small updates, after which both fall below the frozen-base level. On MHD,
the high-frequency ratio reaches its minimum at $k=12$ and then rises mildly
from $0.5658$ to $0.5940$ at $k=16$, while remaining $40.60\%$ below the base.
Thus, additional refinement improves the full spectrum, but the ordering and
late-stage saturation of spatial scales are system dependent.

\clearpage
\subsection{ERA5 Interpolation and Temporal Extrapolation Cases}
\label{app:weather_qualitative_cases}

We complement the aggregate ERA5 results with two examples from the
interpolation test year (2009) and one example from the temporal-extrapolation
years (2015). Let $u_0=B_\phi(a)$ and
$u_1=u_0+G_\theta(a,u_0)$ denote the frozen-FNO and one-step \alg{}
predictions. For each case, we visualize the target and both predictions,
together with the required correction $y-u_0$, the correction produced by
\alg{}, $u_1-u_0$, and the remaining residual $y-u_1$. These quantities obey
\begin{equation}
    y-u_0=(u_1-u_0)+(y-u_1).
    \label{eq:weather_residual_decomposition}
\end{equation}
The water-vapor zoom is selected from the target gradient and is therefore
independent of either model. Within each case and physical variable, all
residual maps use the same zero-centered color scale, permitting direct
comparison among the three residual columns. Scales are selected separately
across cases and variables and should not be compared between figures.

\begin{figure*}[p]
    \centering
    \includegraphics[width=0.93\textwidth]
    {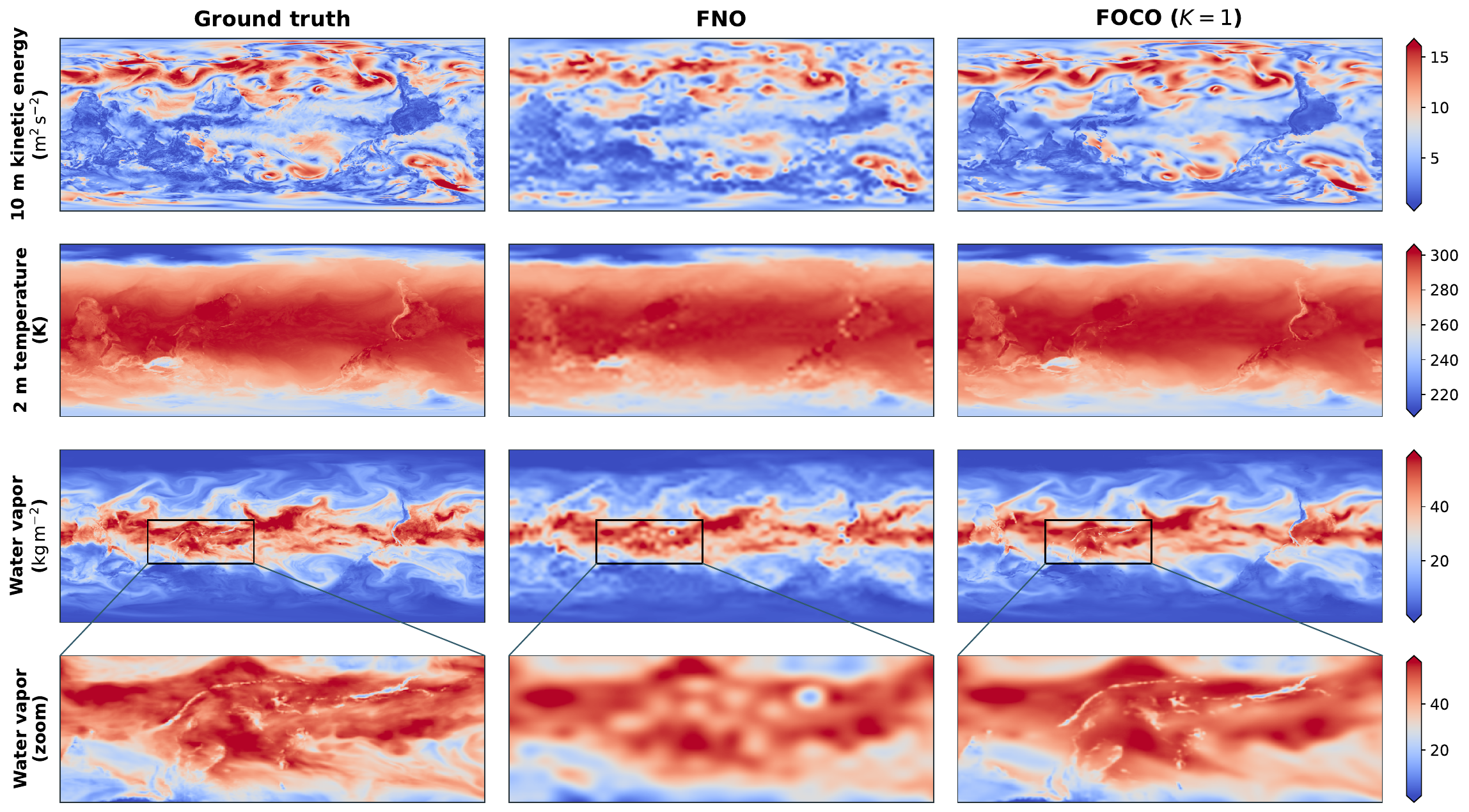}\\[-0.4em]
    \includegraphics[width=0.93\textwidth]
    {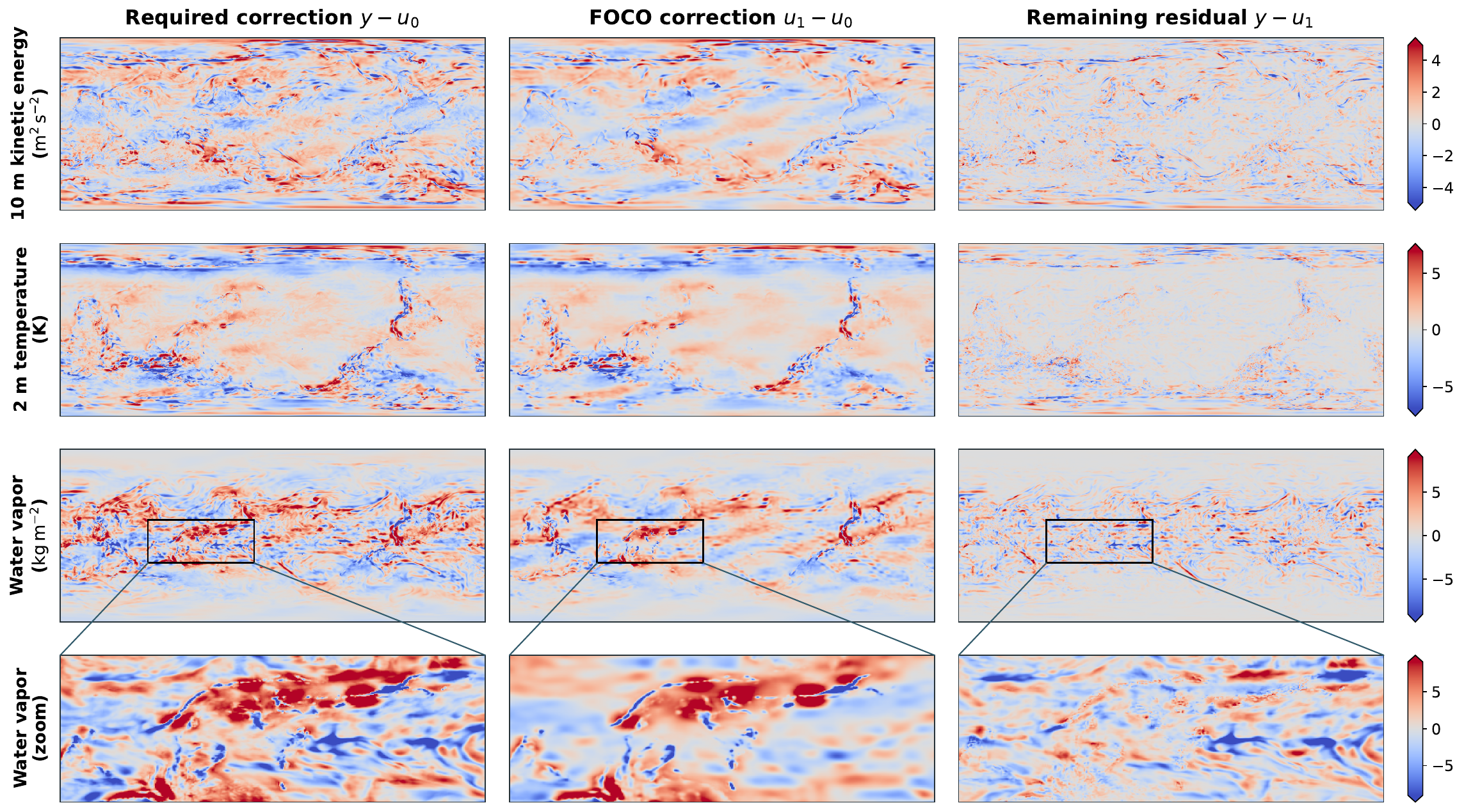}
    \caption{ERA5 $16\times$ one interpolation example from 2009 .
    Top: ground truth, frozen FNO, and one-step \alg{} prediction for the
    three physical variables, including the water-vapor zoom. Bottom:
    required correction, \alg{} correction, and remaining residual.}
    \label{fig:weather_interp_2009_s090}
\end{figure*}



\begin{figure*}[p]
    \centering
    \includegraphics[width=0.93\textwidth]
    {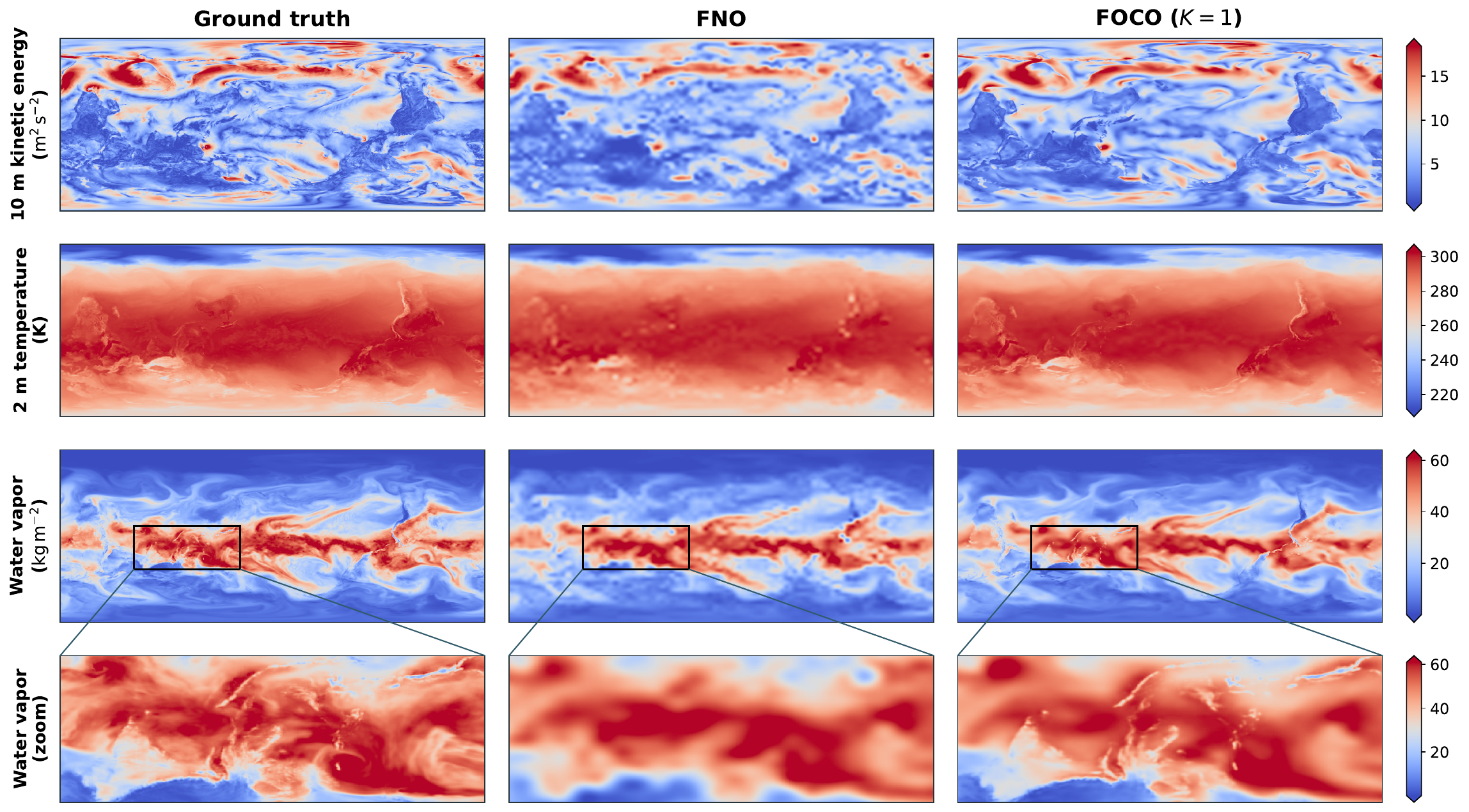}\\[-0.4em]
    \includegraphics[width=0.93\textwidth]
    {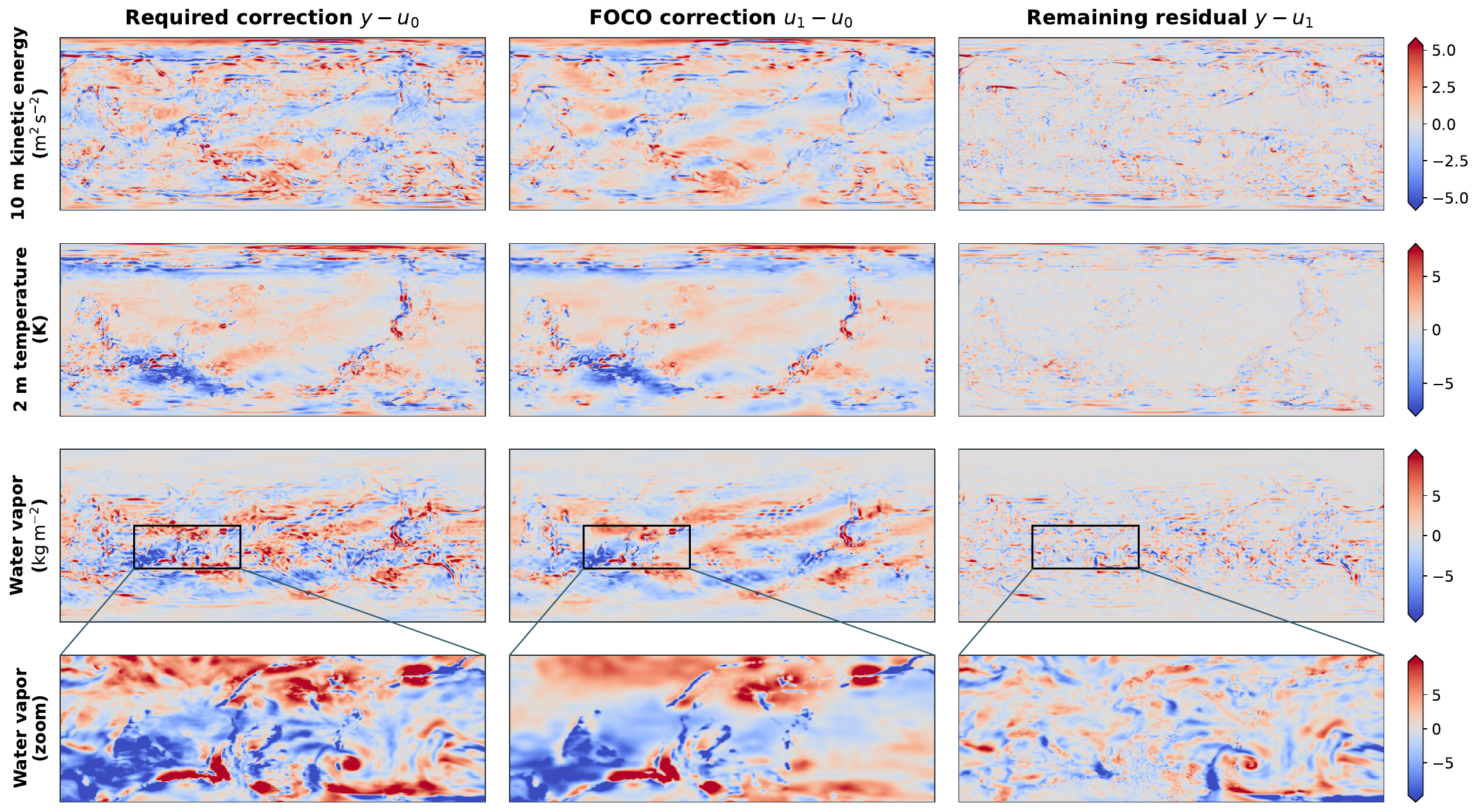}
    \caption{ERA5 $16\times$ temporal-extrapolation example from 2015}
    \label{fig:weather_extrap_2015_s270}
\end{figure*}

Figures~\ref{fig:weather_interp_2009_s090}--
\ref{fig:weather_extrap_2015_s270} show that one \alg{} correction restores
spatial structures smoothed by the frozen FNO, including fine kinetic-energy
and water-vapor features. The predicted update follows the location and sign
of the required correction and leaves a visibly weaker remaining residual.
Across the four cases, one correction reduces physical relative $L_2$ error by
$40.5$--$41.5\%$ for 10-m kinetic energy, $48.6$--$53.3\%$ for 2-m
temperature, and $37.1$--$42.1\%$ for total-column water vapor. The two
extrapolation examples retain improvements comparable to those from the
interpolation year. These selected cases provide qualitative evidence; the
dataset-level comparison is reported in the main results.

\subsection{Active Matter One-Step Refinement}
\label{app:active_matter_visualizations}

We visualize six test trajectories selected \emph{a priori} from their
physical coefficients, spanning $\zeta\in[3,17]$ and
$|\alpha|\in[1,5]$ with $L=10$.  All cases use frames 35--38 to predict
frame 39.  We show orientation anisotropy $D_{xx}-D_{yy}$ and strain-rate
shear $E_{xy}$.  Each row compares the ground truth, frozen FNO, and
two-step \alg{} prediction, followed by their absolute errors.  State and
error limits are shared across methods within each row and case.

\begin{figure*}[p]
    \centering
    \includegraphics[width=0.94\textwidth]
    {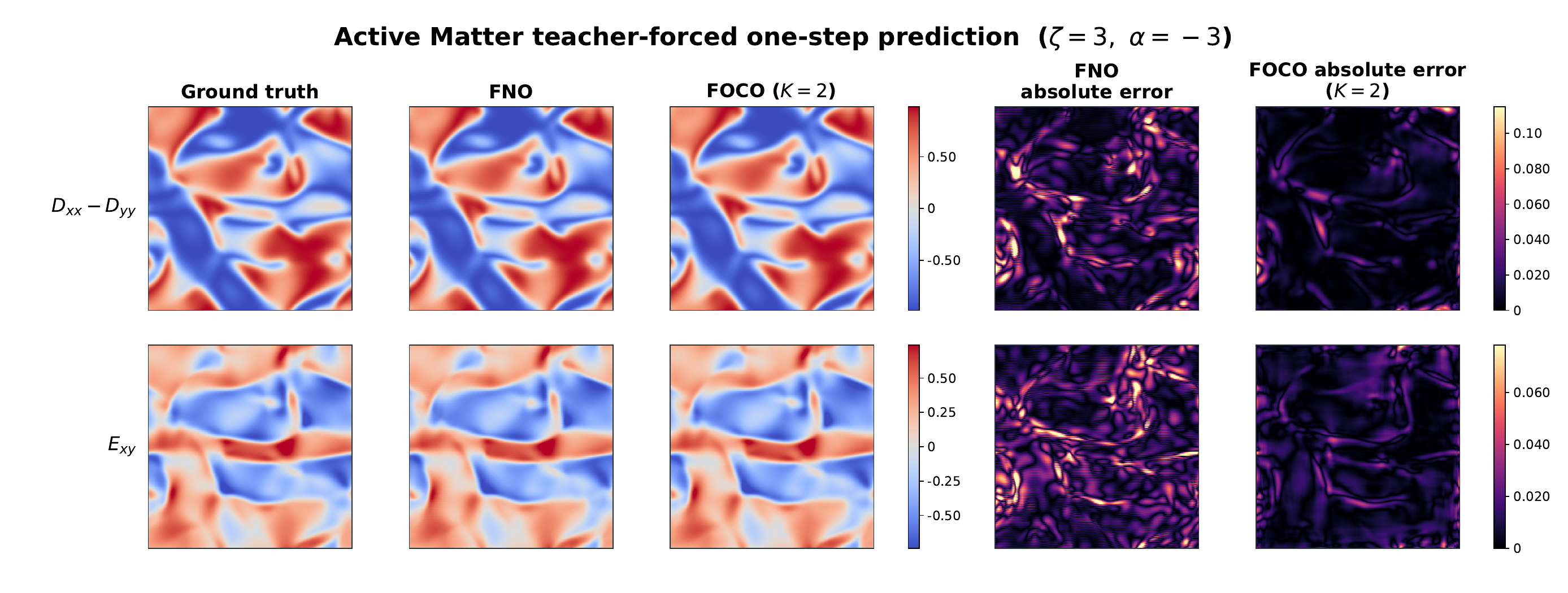}\\[-0.6em]
    \includegraphics[width=0.94\textwidth]
    {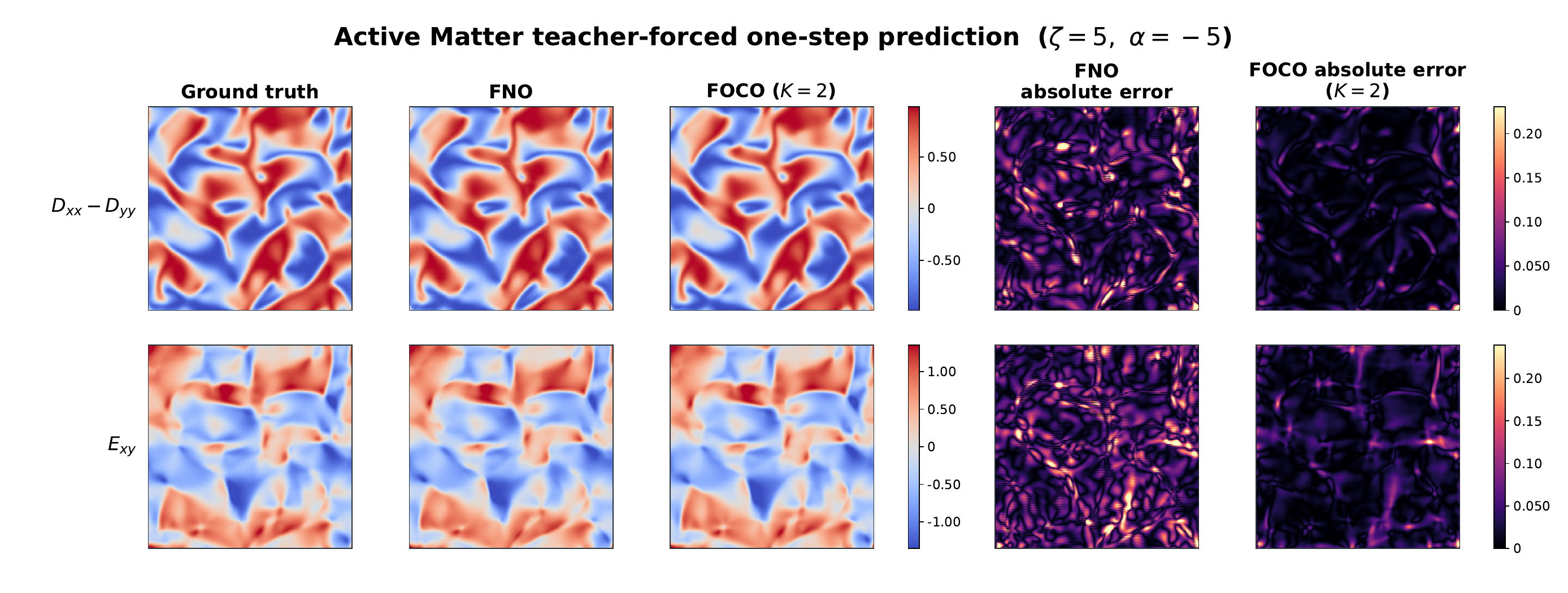}
    \caption{Active Matter one-step refinement for trajectories 15
    (top; $\zeta=3$, $\alpha=-3$) and 21
    (bottom; $\zeta=5$, $\alpha=-5$).}
    \label{fig:active_matter_visual_cases_15_21}
\end{figure*}


\begin{figure*}[p]
    \centering
    \includegraphics[width=0.94\textwidth]
    {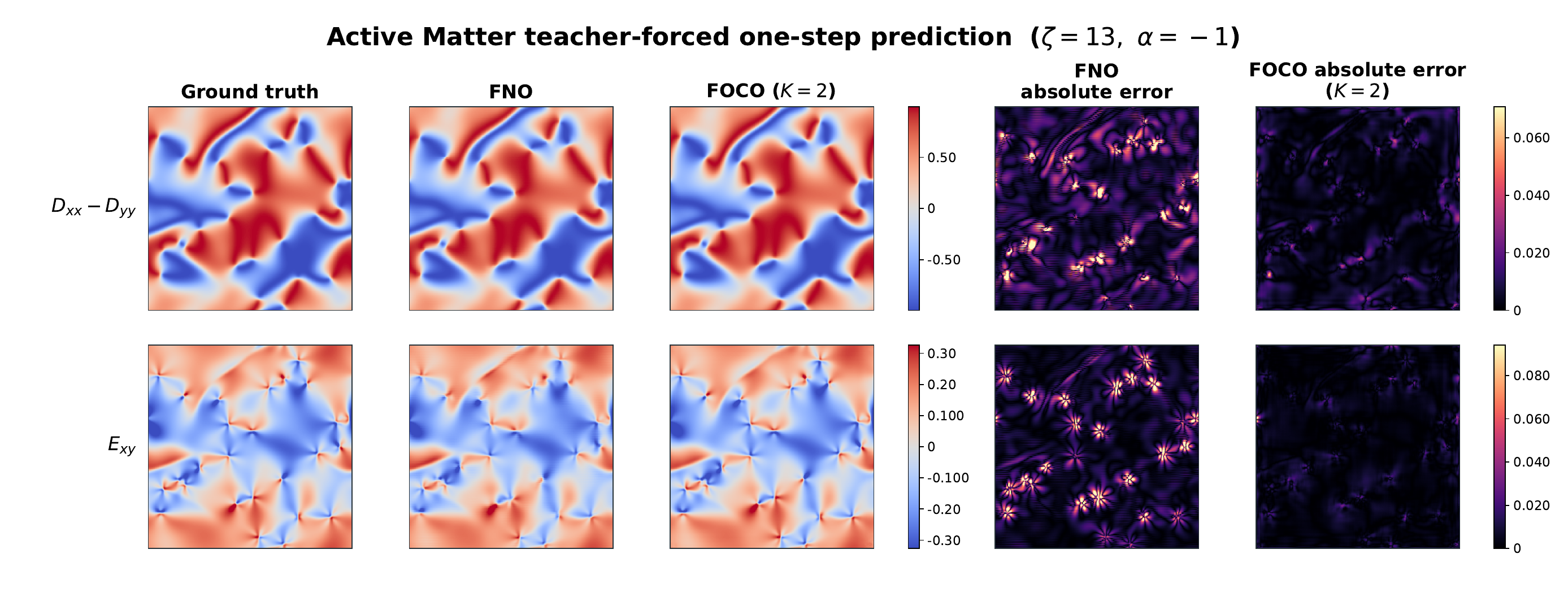}\\[-0.6em]
    \includegraphics[width=0.94\textwidth]
    {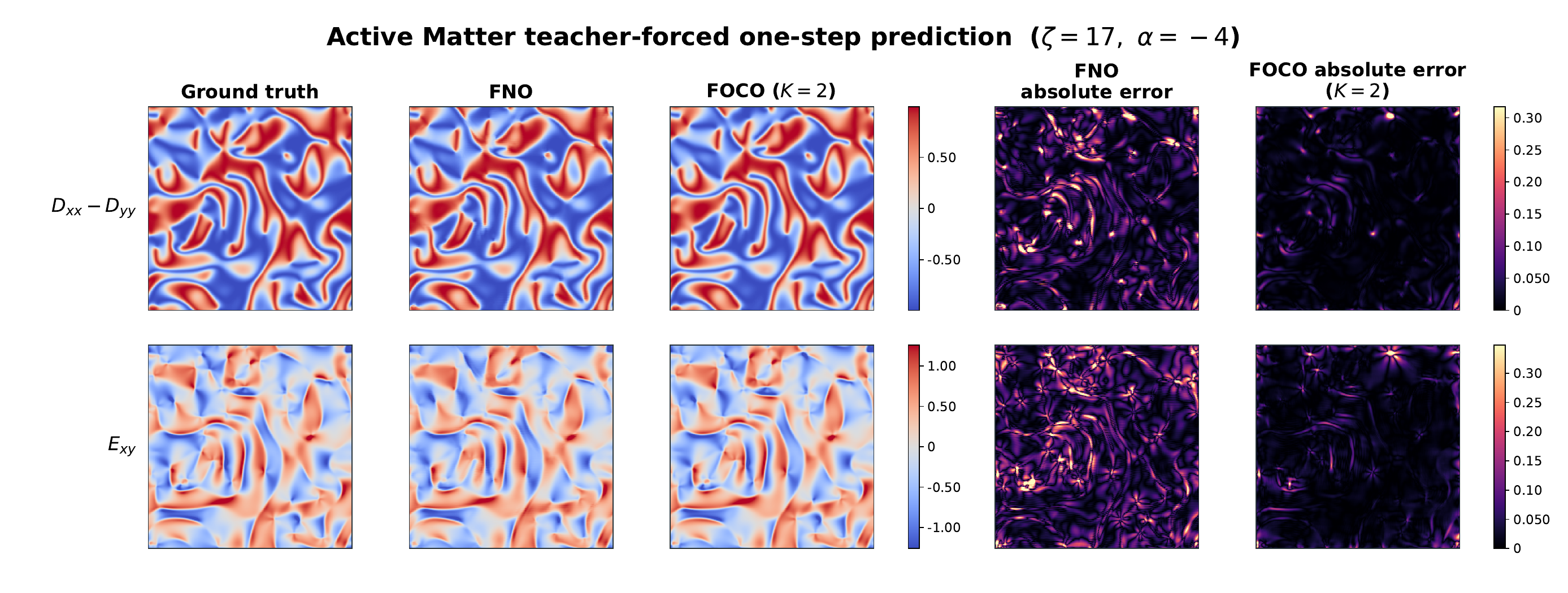}
    \caption{Active Matter one-step refinement for trajectories 8
    (top; $\zeta=13$, $\alpha=-1$) and 14
    (bottom; $\zeta=17$, $\alpha=-4$).}
    \label{fig:active_matter_visual_cases_08_14}
\end{figure*}

Across these coefficient-stratified examples, \alg{} reduces both the
$D_{xx}-D_{yy}$ and $E_{xy}$ errors in all four cases.  The cases were not
selected by sample-level refinement gain.

\subsection{TR-2D Refinement and Autoregressive Rollouts}
\label{app:tr2d_visualizations}

We visualize four TR-2D test trajectories spanning different cooling times,
$t_{\mathrm{cool}}\in\{0.06,0.18,0.56,1.78\}$. The cases are selected
\emph{a priori} using evenly spaced trajectory indices
$\{1,3,5,7\}$, rather than according to refinement performance. All cases
use frames 48--51 as the initial history. The teacher-forced comparison
predicts frame 52, whereas the rollout recursively predicts frames 52--58
without injecting ground-truth states after initialization. At every temporal
transition, \alg{} applies two correction updates ($K=2$); the symbol $h$
denotes temporal forecast horizon.

Within each teacher-forced panel, the target, FNO, and \alg{} predictions
share one color scale for each physical variable, while the two absolute-error
maps share a second scale. The rollout panels show density at
$h\in\{1,3,5,7\}$ and the terminal errors at $h=7$. Display ranges are shared
within each case but selected separately across cases.

\begin{figure*}[p]
    \centering
    \includegraphics[width=0.98\textwidth]
    {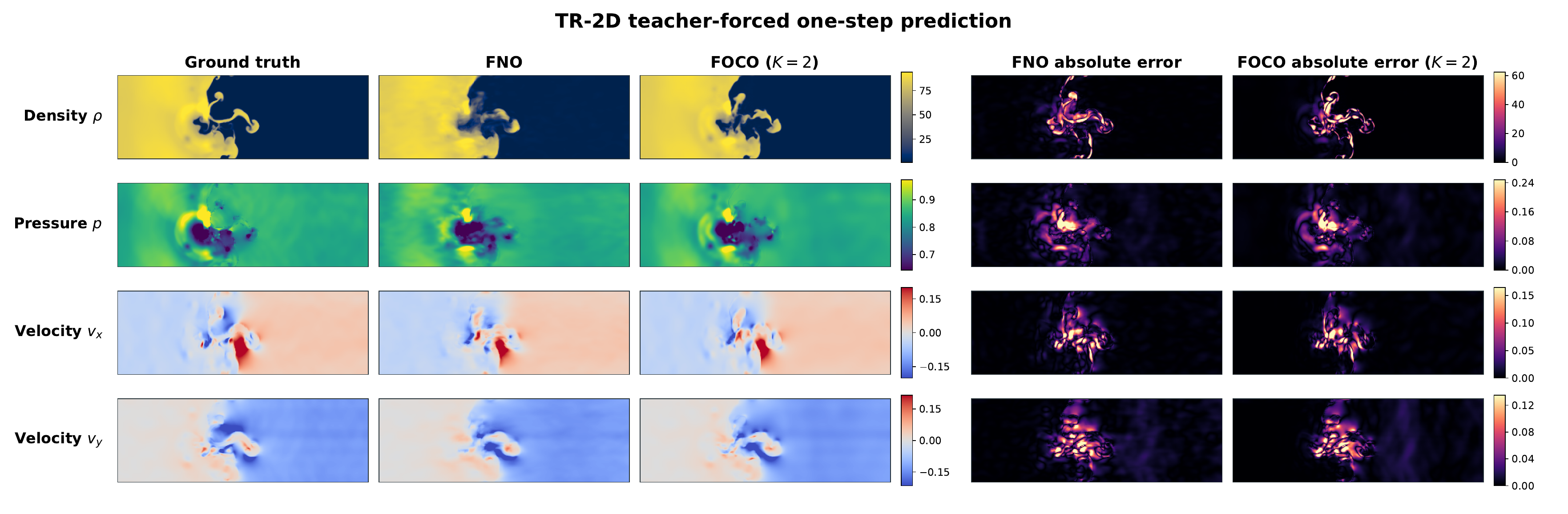}\\[-0.4em]
    \includegraphics[width=0.98\textwidth]
    {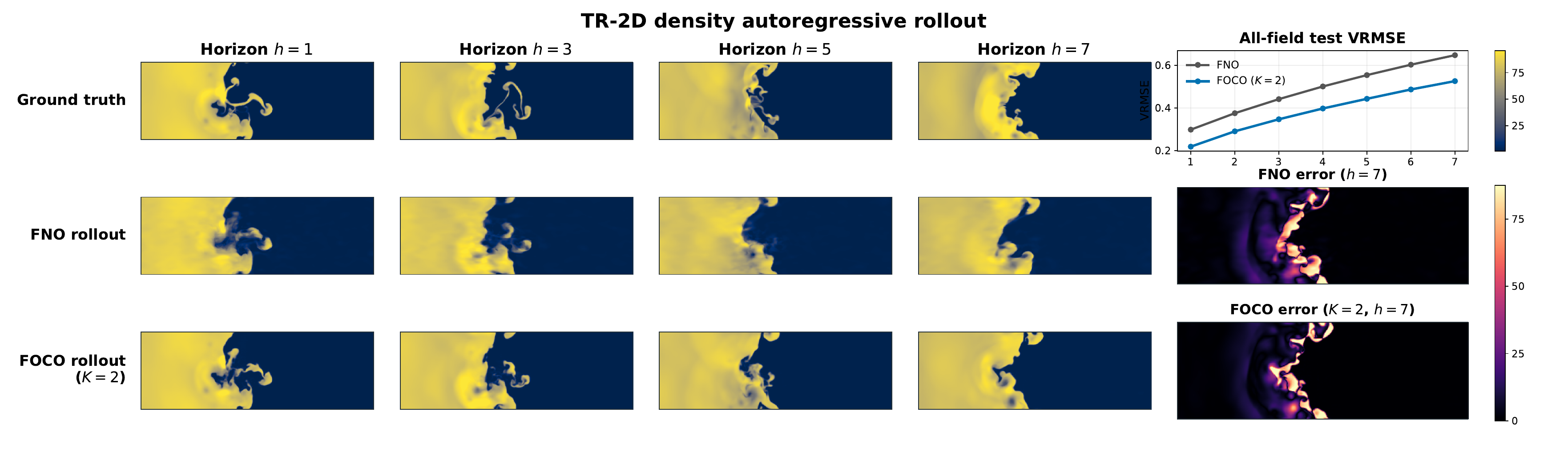}
    \caption{TR-2D test trajectory 1
    ($t_{\mathrm{cool}}=0.06$). Top: one-step teacher-forced prediction for
    density, pressure, and both velocity components. Bottom: recursive density
    rollout through $h=7$. Two \alg{} updates are applied after every FNO
    forecast. The inset reports the dataset-level, all-field rollout VRMSE.}
    \label{fig:tr2d_visual_case_01}
\end{figure*}

\begin{figure*}[p]
    \centering
    \includegraphics[width=0.98\textwidth]
    {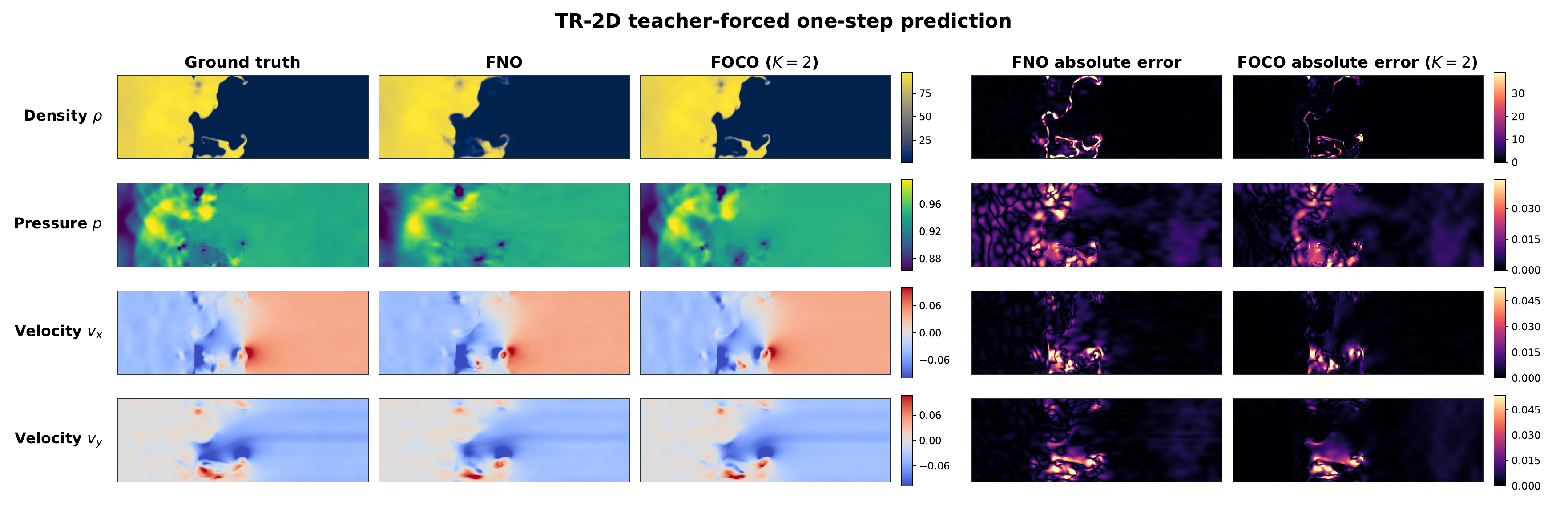}\\[-0.4em]
    \includegraphics[width=0.98\textwidth]
    {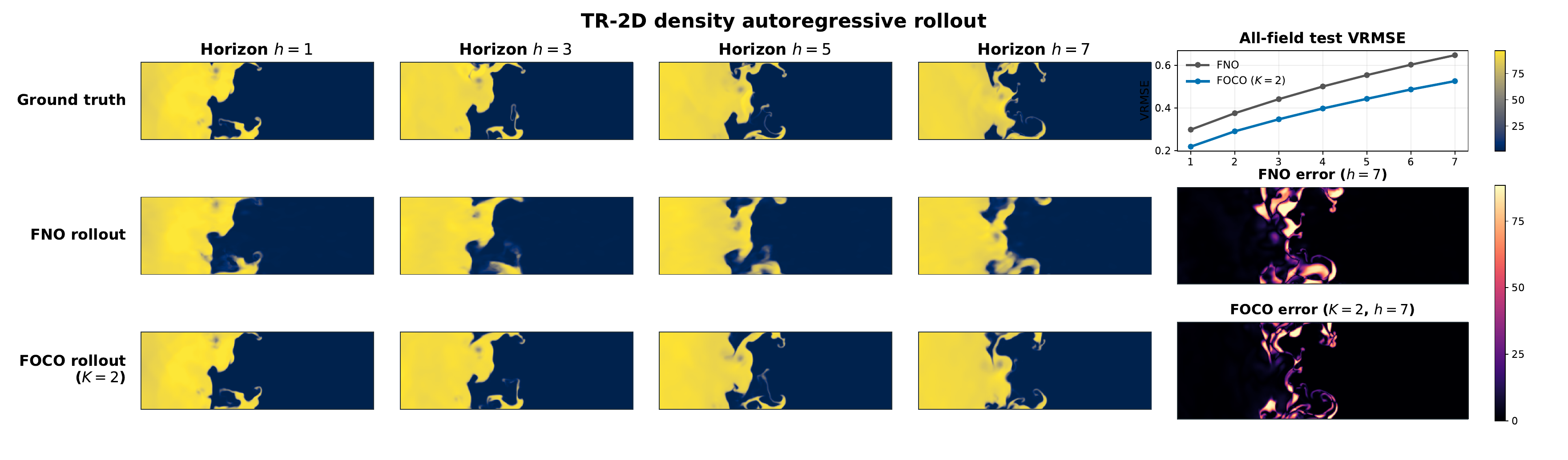}
    \caption{TR-2D test trajectory 3
    ($t_{\mathrm{cool}}=0.18$), using the same teacher-forced and recursive
    rollout protocols as Figure~\ref{fig:tr2d_visual_case_01}.}
    \label{fig:tr2d_visual_case_03}
\end{figure*}

\begin{figure*}[p]
    \centering
    \includegraphics[width=0.98\textwidth]
    {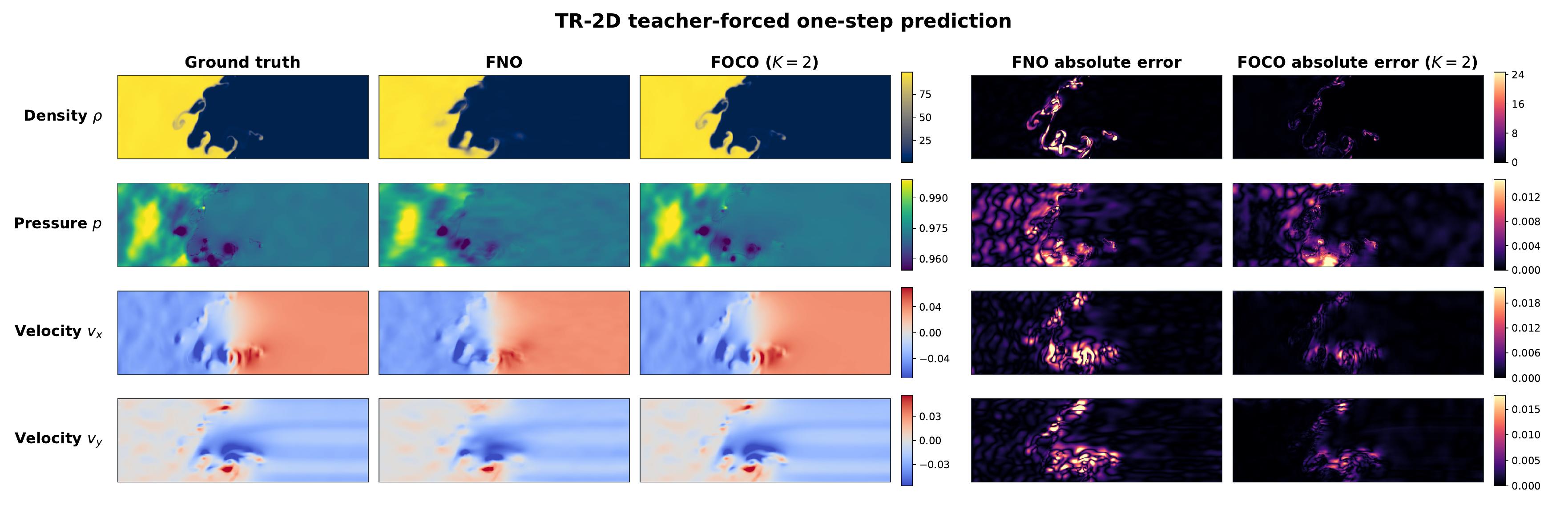}\\[-0.4em]
    \includegraphics[width=0.98\textwidth]
    {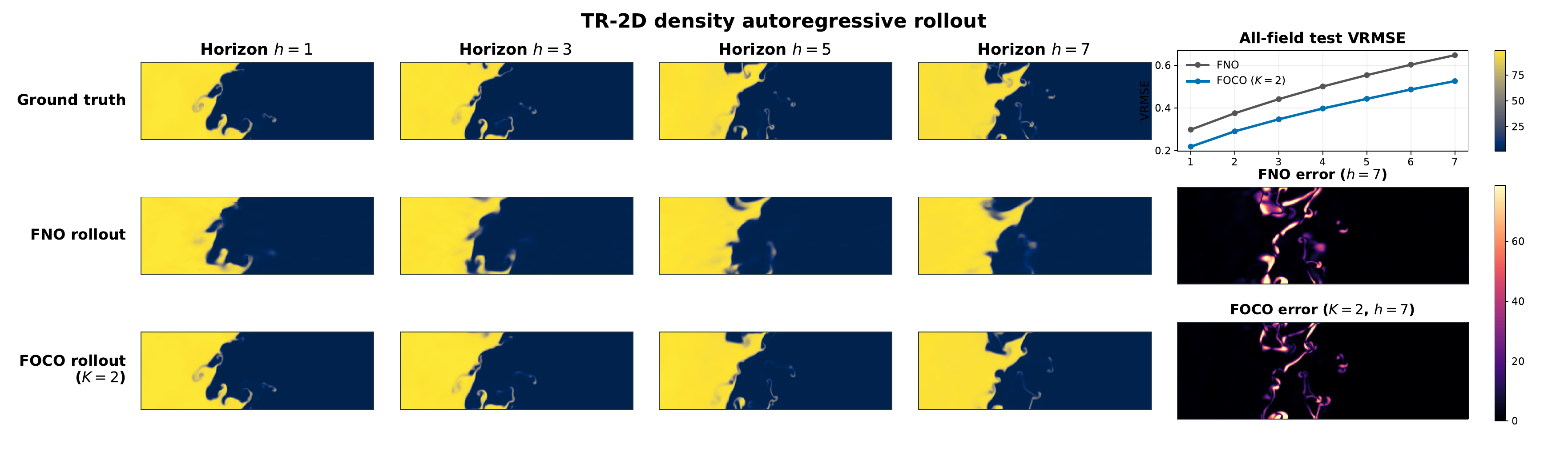}
    \caption{TR-2D test trajectory 5
    ($t_{\mathrm{cool}}=0.56$). \alg{} sharpens the one-step prediction and
    reduces error accumulation over the recursive rollout.}
    \label{fig:tr2d_visual_case_05}
\end{figure*}

\begin{figure*}[p]
    \centering
    \includegraphics[width=0.98\textwidth]
    {Figures/tr2d_trajectory_07_start_048_fno_foco_k2_teacher_forced.pdf}\\[-0.4em]
    \includegraphics[width=0.98\textwidth]
    {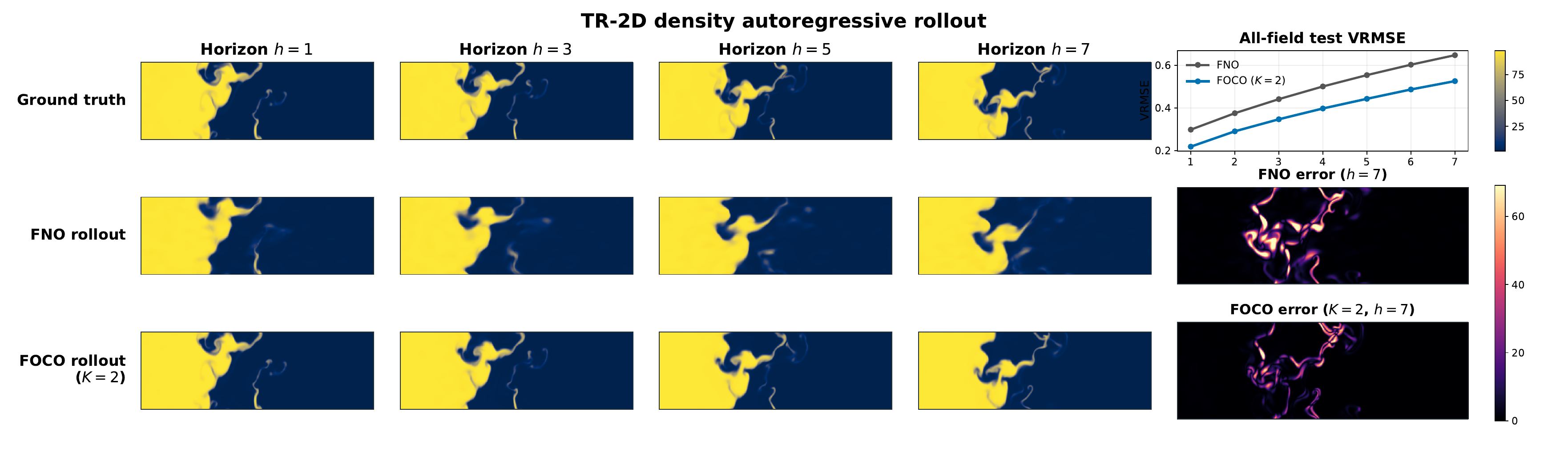}
    \caption{TR-2D test trajectory 7
    ($t_{\mathrm{cool}}=1.78$), evaluated with two \alg{} updates per
    temporal transition and no teacher forcing during rollout.}
    \label{fig:tr2d_visual_case_07}
\end{figure*}

Across these four parameter-stratified cases, two-step \alg{} refinement
reduces the sample-mean one-step VRMSE by
$1.4\%$, $24.3\%$, $43.6\%$, and $51.7\%$, respectively.
At rollout horizon $h=7$, the corresponding reductions are
$15.0\%$, $21.7\%$, $40.1\%$, and $53.4\%$. The first case shows that a
modest one-step change can still reduce accumulated rollout error, while the
remaining cases exhibit increasingly visible recovery of fine spatial
structure. These examples complement the aggregate results and illustrate
that \alg{} remains effective when its corrected outputs are recursively fed
back into the frozen surrogate.

%% file: Flow_Corrector.bib
@misc{ohana_well_2025,
	title = {The {Well}: a {Large}-{Scale} {Collection} of {Diverse} {Physics} {Simulations} for {Machine} {Learning}},
	shorttitle = {The {Well}},
	url = {http://arxiv.org/abs/2412.00568},
	doi = {10.48550/arXiv.2412.00568},
	urldate = {2026-08-19},
	publisher = {arXiv},
	author = {Ohana, Ruben and McCabe, Michael and Meyer, Lucas and Morel, Rudy and Agocs, Fruzsina J. and Beneitez, Miguel and Berger, Marsha and Burkhart, Blakesley and Burns, Keaton and Dalziel, Stuart B. and Fielding, Drummond B. and Fortunato, Daniel and Goldberg, Jared A. and Hirashima, Keiya and Jiang, Yan-Fei and Kerswell, Rich R. and Maddu, Suryanarayana and Miller, Jonah and Mukhopadhyay, Payel and Nixon, Stefan S. and Shen, Jeff and Watteaux, Romain and Blancard, Bruno Régaldo-Saint and Rozet, François and Parker, Liam H. and Cranmer, Miles and Ho, Shirley},
	month = feb,
	year = {2025},
	note = {arXiv:2412.00568 [cs.LG]},
}

@misc{luo_hierarchical_2024,
	title = {Hierarchical {Neural} {Operator} {Transformer} with {Learnable} {Frequency}-aware {Loss} {Prior} for {Arbitrary}-scale {Super}-resolution},
	url = {http://arxiv.org/abs/2405.12202},
	doi = {10.48550/arXiv.2405.12202},
	urldate = {2026-09-07},
	publisher = {arXiv},
	author = {Luo, Xihaier and Qian, Xiaoning and Yoon, Byung-Jun},
	month = may,
	year = {2024},
	note = {arXiv:2405.12202 [cs.CV]},
}

@misc{helbling_flow_2026,
	title = {Flow {Reasoning} {Models}: {Turning} {Flows} {Into} {Efficient} {Recurrent} {Reasoners}},
	shorttitle = {Flow {Reasoning} {Models}},
	url = {http://arxiv.org/abs/2606.29150},
	doi = {10.48550/arXiv.2606.29150},
	urldate = {2026-09-11},
	publisher = {arXiv},
	author = {Helbling, Alec and Bryutkin, Andrey and Martino, Mauro and Chau, Duen Horng and Dehmamy, Nima and Strobelt, Hendrik},
	month = sep,
	year = {2026},
	note = {arXiv:2606.29150 [cs.AI]},
}

@inproceedings{lippe_pde-refiner_2023,
	title = {{PDE}-{Refiner}: {Achieving} {Accurate} {Long} {Rollouts} with {Neural} {PDE} {Solvers}},
	volume = {36},
	url = {https://arxiv.org/abs/2308.05732},
	booktitle = {Advances in {Neural} {Information} {Processing} {Systems}},
	author = {Lippe, Phillip and Veeling, Bastiaan S. and Perdikaris, Paris and Turner, Richard E. and Brandstetter, Johannes},
	year = {2023},
}

@article{song_consistency_2023,
	title = {Consistency models},
	journal = {arXiv preprint arXiv:2303.01469},
	author = {Song, Yang and Dhariwal, Prafulla and Chen, Mark and Sutskever, Ilya},
	year = {2023},
}

@article{lipman_flow_2022,
	title = {Flow matching for generative modeling},
	journal = {arXiv preprint arXiv:2210.02747},
	author = {Lipman, Yaron and Chen, Ricky TQ and Ben-Hamu, Heli and Nickel, Maximilian and Le, Matt},
	year = {2022},
}

@inproceedings{karras_elucidating_2022,
	title = {Elucidating the Design Space of Diffusion-Based Generative Models},
	author = {Karras, Tero and Aittala, Miika and Aila, Timo and Laine, Samuli},
	booktitle = {Advances in Neural Information Processing Systems},
	volume = {35},
	year = {2022},
	url = {https://proceedings.neurips.cc/paper_files/paper/2022/hash/a98846e9d9cc01cfb87eb694d946ce6b-Abstract.html},
}

@inproceedings{liu_iterative_2026,
	title = {Iterative {Refinement} {Neural} {Operators} are {Learned} {Fixed}-{Point} {Solvers}: {A} {Principled} {Approach} to {Spectral} {Bias} {Mitigation}},
	shorttitle = {Iterative {Refinement} {Neural} {Operators} are {Learned} {Fixed}-{Point} {Solvers}},
	url = {https://openreview.net/forum?id=4lAS8tI23u&referrer=%5Bthe%20profile%20of%20Xiaotian%20Liu%5D(%2Fprofile%3Fid%3D~Xiaotian_Liu2)},
	language = {en},
	urldate = {2026-09-13},
	author = {Liu, Xiaotian and Shang, Shuyuan and Wang, Xiaopeng and Ren, Pu and Yang, Yaoqing},
	month = jun,
	year = {2026},
}

@article{khodakarami_mitigating_2025,
	title = {Mitigating spectral bias in neural operators via high-frequency scaling for physical systems},
	issn = {0893-6080},
	journal = {Neural Networks},
	publisher = {Elsevier},
	author = {Khodakarami, Siavash and Oommen, Vivek and Bora, Aniruddha and Karniadakis, George Em},
	year = {2025},
	pages = {108027},
}

@article{combettes_compositions_2015,
	title = {Compositions and convex combinations of averaged nonexpansive operators},
	volume = {425},
	issn = {0022-247X},
	number = {1},
	journal = {Journal of Mathematical Analysis and Applications},
	publisher = {Elsevier},
	author = {Combettes, Patrick L and Yamada, Isao},
	year = {2015},
	pages = {55--70},
}

@inproceedings{li_fourier_2021,
	title = {Fourier {Neural} {Operator} for {Parametric} {Partial} {Differential} {Equations}},
	url = {https://arxiv.org/abs/2010.08895},
	booktitle = {International {Conference} on {Learning} {Representations}},
	author = {Li, Zongyi and Kovachki, Nikola and Azizzadenesheli, Kamyar and Liu, Burigede and Bhattacharya, Kaushik and Stuart, Andrew and Anandkumar, Anima},
	year = {2021},
}

@article{kovachki_neural_2023,
	title = {Neural {Operator}: {Learning} {Maps} {Between} {Function} {Spaces} {With} {Applications} to {PDEs}},
	volume = {24},
	url = {https://jmlr.org/papers/v24/21-1524.html},
	number = {89},
	journal = {Journal of Machine Learning Research},
	author = {Kovachki, Nikola and Li, Zongyi and Liu, Burigede and Azizzadenesheli, Kamyar and Bhattacharya, Kaushik and Stuart, Andrew and Anandkumar, Anima},
	year = {2023},
	pages = {1--97},
}

@inproceedings{abdul_majid_test-time_2026,
	title = {Test-{Time} {Accuracy}-{Cost} {Control} in {Neural} {Simulators} via {Recurrent}-{Depth}},
	url = {https://proceedings.iclr.cc/paper_files/paper/2026/hash/a3b73551d62d7758bdd99fc018b167a9-Abstract-Conference.html},
	booktitle = {International {Conference} on {Learning} {Representations}},
	author = {Abdul Majid, Harris and Sittoni, Pietro and Tudisco, Francesco},
	year = {2026},
}

@article{li_back_2025,
	title = {Back to {Basics}: {Let} {Denoising} {Generative} {Models} {Denoise}},
	url = {https://arxiv.org/abs/2511.13720},
	journal = {arXiv preprint arXiv:2511.13720},
	author = {Li, Tianhong and He, Kaiming},
	year = {2025},
}

@article{mousavi_rigno_2025,
	title = {{RIGNO}: {A} {Graph}-based {Framework} for {Robust} and {Accurate} {Operator} {Learning} for {PDEs} on {Arbitrary} {Domains}},
	url = {https://arxiv.org/abs/2501.19205},
	journal = {arXiv preprint arXiv:2501.19205},
	author = {Mousavi, Sepehr and Wen, Shizheng and Lingsch, Levi and Herde, Maximilian and Raonić, Bogdan and Mishra, Siddhartha},
	year = {2025},
}

@article{wu_transolver_2024,
	title = {Transolver: {A} {Fast} {Transformer} {Solver} for {PDEs} on {General} {Geometries}},
	url = {https://arxiv.org/abs/2402.02366},
	journal = {arXiv preprint arXiv:2402.02366},
	author = {Wu, Haixu and Luo, Huakun and Wang, Haowen and Wang, Jianmin and Long, Mingsheng},
	year = {2024},
}

@article{herde_poseidon_2024,
	title = {Poseidon: {Efficient} {Foundation} {Models} for {PDEs}},
	url = {https://arxiv.org/abs/2405.19101},
	journal = {arXiv preprint arXiv:2405.19101},
	author = {Herde, Maximilian and Raonić, Bogdan and Rohner, Tobias and Käppeli, Roger and Molinaro, Roberto and de Bézenac, Emmanuel and Mishra, Siddhartha},
	year = {2024},
}

@inproceedings{ho_denoising_2020,
	title = {Denoising {Diffusion} {Probabilistic} {Models}},
	volume = {33},
	url = {https://arxiv.org/abs/2006.11239},
	booktitle = {Advances in {Neural} {Information} {Processing} {Systems}},
	author = {Ho, Jonathan and Jain, Ajay and Abbeel, Pieter},
	year = {2020},
}

@inproceedings{liu_flow_2023,
	title = {Flow {Straight} and {Fast}: {Learning} to {Generate} and {Transfer} {Data} with {Rectified} {Flow}},
	url = {https://arxiv.org/abs/2209.03003},
	booktitle = {International {Conference} on {Learning} {Representations}},
	author = {Liu, Xingchao and Gong, Chengyue and Liu, Qiang},
	year = {2023},
}

@article{shi_stochastic_2025,
	title = {Stochastic {Process} {Learning} via {Operator} {Flow} {Matching}},
	url = {https://arxiv.org/abs/2501.04126},
	journal = {arXiv preprint arXiv:2501.04126},
	author = {Shi, Yaozhong and Ross, Zachary E. and Asimaki, Domniki and Azizzadenesheli, Kamyar},
	year = {2025},
}

@article{ren_superbench_2023,
	title = {Superbench: {A} super-resolution benchmark dataset for scientific machine learning},
	journal = {arXiv preprint arXiv:2306.14070},
	author = {Ren, Pu and Erichson, N Benjamin and Guo, Junyi and Subramanian, Shashank and San, Omer and Lukic, Zarija and Mahoney, Michael W},
	year = {2023},
}

@article{chen_data-efficient_2024,
	title = {Data-efficient operator learning via unsupervised pretraining and in-context learning},
	volume = {37},
	journal = {Advances in Neural Information Processing Systems},
	author = {Chen, Wuyang and Song, Jialin and Ren, Pu and Subramanian, Shashank and Morozov, Dmitriy and Mahoney, Michael W},
	year = {2024},
	pages = {6213--6245},
}

@article{hassan_bubbleml_2023,
	title = {Bubbleml: {A} multiphase multiphysics dataset and benchmarks for machine learning},
	volume = {36},
	journal = {Advances in Neural Information Processing Systems},
	author = {Hassan, Sheikh Md Shakeel and Feeney, Arthur and Dhruv, Akash and Kim, Jihoon and Suh, Youngjoon and Ryu, Jaiyoung and Won, Yoonjin and Chandramowlishwaran, Aparna},
	year = {2023},
	pages = {418--449},
}

@article{wen_geometry_2026,
	title = {Geometry aware operator transformer as an efficient and accurate neural surrogate for pdes on arbitrary domains},
	volume = {38},
	journal = {Advances in Neural Information Processing Systems},
	author = {Wen, Shizheng and Kumbhat, Arsh and Lingsch, Levi and Mousavi, Sepehr and Zhao, Yizhou and Chandrashekar, Praveen and Mishra, Siddhartha},
	year = {2026},
	pages = {155423--155501},
}

@misc{kossaifi_multi-grid_2023,
	title = {Multi-{Grid} {Tensorized} {Fourier} {Neural} {Operator} for {High}-{Resolution} {PDEs}},
	url = {http://arxiv.org/abs/2310.00120},
	doi = {10.48550/arXiv.2310.00120},
	urldate = {2026-09-22},
	publisher = {arXiv},
	author = {Kossaifi, Jean and Kovachki, Nikola and Azizzadenesheli, Kamyar and Anandkumar, Anima},
	month = sep,
	year = {2023},
	note = {arXiv:2310.00120 [cs.LG]},
}

@misc{snell_scaling_2024,
	title = {Scaling {LLM} {Test}-{Time} {Compute} {Optimally} can be {More} {Effective} than {Scaling} {Model} {Parameters}},
	url = {http://arxiv.org/abs/2408.03314},
	doi = {10.48550/arXiv.2408.03314},
	urldate = {2026-09-22},
	publisher = {arXiv},
	author = {Snell, Charlie and Lee, Jaehoon and Xu, Kelvin and Kumar, Aviral},
	month = aug,
	year = {2024},
	note = {arXiv:2408.03314 [cs.LG]},
}

@misc{ma_inference-time_2025,
	title = {Inference-{Time} {Scaling} for {Diffusion} {Models} beyond {Scaling} {Denoising} {Steps}},
	url = {http://arxiv.org/abs/2501.09732},
	doi = {10.48550/arXiv.2501.09732},
	urldate = {2026-09-22},
	publisher = {arXiv},
	author = {Ma, Nanye and Tong, Shangyuan and Jia, Haolin and Hu, Hexiang and Su, Yu-Chuan and Zhang, Mingda and Yang, Xuan and Li, Yandong and Jaakkola, Tommi and Jia, Xuhui and Xie, Saining},
	month = jan,
	year = {2025},
	note = {arXiv:2501.09732 [cs.CV]},
}

@book{kelley_iterative_1995,
	title = {Iterative methods for linear and nonlinear equations},
	isbn = {0-89871-352-8},
	publisher = {SIAM},
	author = {Kelley, Carl T},
	year = {1995},
}

@misc{rodriguez_lyanet_2022,
	title = {{LyaNet}: {A} {Lyapunov} {Framework} for {Training} {Neural} {ODEs}},
	shorttitle = {{LyaNet}},
	url = {http://arxiv.org/abs/2202.02526},
	doi = {10.48550/arXiv.2202.02526},
	urldate = {2026-09-23},
	publisher = {arXiv},
	author = {Rodriguez, Ivan Dario Jimenez and Ames, Aaron D. and Yue, Yisong},
	month = feb,
	year = {2022},
	note = {arXiv:2202.02526 [cs.LG]},
}

@misc{chen_neural_2018,
	title = {Neural {Ordinary} {Differential} {Equations}},
	url = {https://arxiv.org/abs/1806.07366v5},
	language = {en},
	urldate = {2026-09-23},
	journal = {arXiv.org},
	author = {Chen, Ricky T. Q. and Rubanova, Yulia and Bettencourt, Jesse and Duvenaud, David},
	month = jun,
	year = {2018},
}

@article{burkhart_catalogue_2020,
	title = {The {Catalogue} for {Astrophysical} {Turbulence} {Simulations} ({CATS})},
	volume = {905},
	issn = {0004-637X, 1538-4357},
	url = {http://arxiv.org/abs/2010.11227},
	doi = {10.3847/1538-4357/abc484},
	number = {1},
	urldate = {2026-09-24},
	journal = {The Astrophysical Journal},
	author = {Burkhart, B. and Appel, S. and Bialy, S. and Cho, J. and Christensen, A. J. and Collins, D. and Federrath, C. and Fielding, D. and Finkbeiner, D. and Hill, A. S. and Ibanez-Mejia, J. C. and Krumholz, M. R. and Lazarian, A. and Li, M. and Mocz, P. and Low, M.-M. Mac and Naiman, J. and Portillo, S. K. N. and Shane, B. and Slepian, Z. and Yuan, Y.},
	month = dec,
	year = {2020},
	note = {arXiv:2010.11227 [astro-ph.GA]},
	pages = {14},
}

@misc{geng_mean_2025,
	title = {Mean {Flows} for {One}-step {Generative} {Modeling}},
	url = {http://arxiv.org/abs/2505.13447},
	doi = {10.48550/arXiv.2505.13447},
	urldate = {2026-12-17},
	publisher = {arXiv},
	author = {Geng, Zhengyang and Deng, Mingyang and Bai, Xingjian and Kolter, J. Zico and He, Kaiming},
	month = may,
	year = {2025},
	note = {arXiv:2505.13447 [cs.LG]},
}

@misc{shi_mesh-informed_2025,
	title = {Mesh-{Informed} {Neural} {Operator} : {A} {Transformer} {Generative} {Approach}},
	shorttitle = {Mesh-{Informed} {Neural} {Operator}},
	url = {http://arxiv.org/abs/2506.16656},
	doi = {10.48550/arXiv.2506.16656},
	urldate = {2026-12-17},
	publisher = {arXiv},
	author = {Shi, Yaozhong and Ross, Zachary E. and Asimaki, Domniki and Azizzadenesheli, Kamyar},
	month = oct,
	year = {2025},
	note = {arXiv:2506.16656 [cs.LG]},
}

@misc{shi_flow_2026,
	title = {Flow {Annealing} {Posterior} {Sampling} for {Function}-{Space} {Regression} and {Inverse} {Problems}},
	url = {http://arxiv.org/abs/2606.22346},
	doi = {10.48550/arXiv.2606.22346},
	urldate = {2026-12-17},
	publisher = {arXiv},
	author = {Shi, Yaozhong and Ross, Zachary E. and Yue, Yisong},
	month = sep,
	year = {2026},
	note = {arXiv:2606.22346 [stat.ML]},
}
